\documentclass[compactauthors]{arxiv/techreport-blue}
\usepackage{ragged2e}
\usepackage{xurl}
\newcommand{\leadtext}[1]{%
  {\fontsize{11.6pt}{13.6pt}\selectfont\bfseries #1}%
  \hspace{1em}\ignorespaces
}
\newcommand{\sectionepigraph}[2]{%
  \begin{tcolorbox}[
    enhanced,
    frame hidden,
    opacityback=0,
    borderline west={1.5pt}{0pt}{brandprimary!45},
    sharp corners,
    boxsep=0pt,
    left=9pt,
    right=0pt,
    top=2pt,
    bottom=2pt,
    before skip=0.25\baselineskip,
    after skip=0.75\baselineskip
  ]
    \setlength{\parskip}{0pt}%
    {\normalsize\itshape\color{black!80} #1\par}%
    \vspace{0.25em}%
    {\raggedleft\footnotesize\normalfont\color{brandgray} --- #2\par}%
  \end{tcolorbox}%
}
\AddToHook{env/thebibliography/begin}{\RaggedRight}
\graphicspath{{arxiv/figures/}}

\makeatletter
\renewcommand\Authfont{\normalfont\bfseries\fontsize{9.6}{13.2}\selectfont\color{black}}
\renewcommand\Affilfont{\normalfont\fontsize{8.5}{11.8}\selectfont\color{black!80}}
\renewcommand{\dr@covertopoffset}{-17.5mm}
\renewcommand{\dr@logobottomskip}{4.4mm}
\renewcommand{\dr@titleruleskip}{4.5mm}
\renewcommand{\dr@authorblockskip}{4.6mm}
\renewcommand{\dr@absboxbeforeskip}{0pt}
\renewcommand{\dr@absboxpadv}{5.0mm}
\renewcommand{\dr@abstitlegap}{2.2mm}
\renewcommand{\dr@absbodyfont}{\fontsize{9.8}{13.6}\selectfont}
\renewcommand{\dr@absruletop}{3.2mm}
\renewcommand{\dr@absrulebot}{2.5mm}
\makeatother

\makeatletter
\renewcommand{\dr@logolist}{%
  \adjustbox{valign=c}{\includegraphics[height=8.5mm]{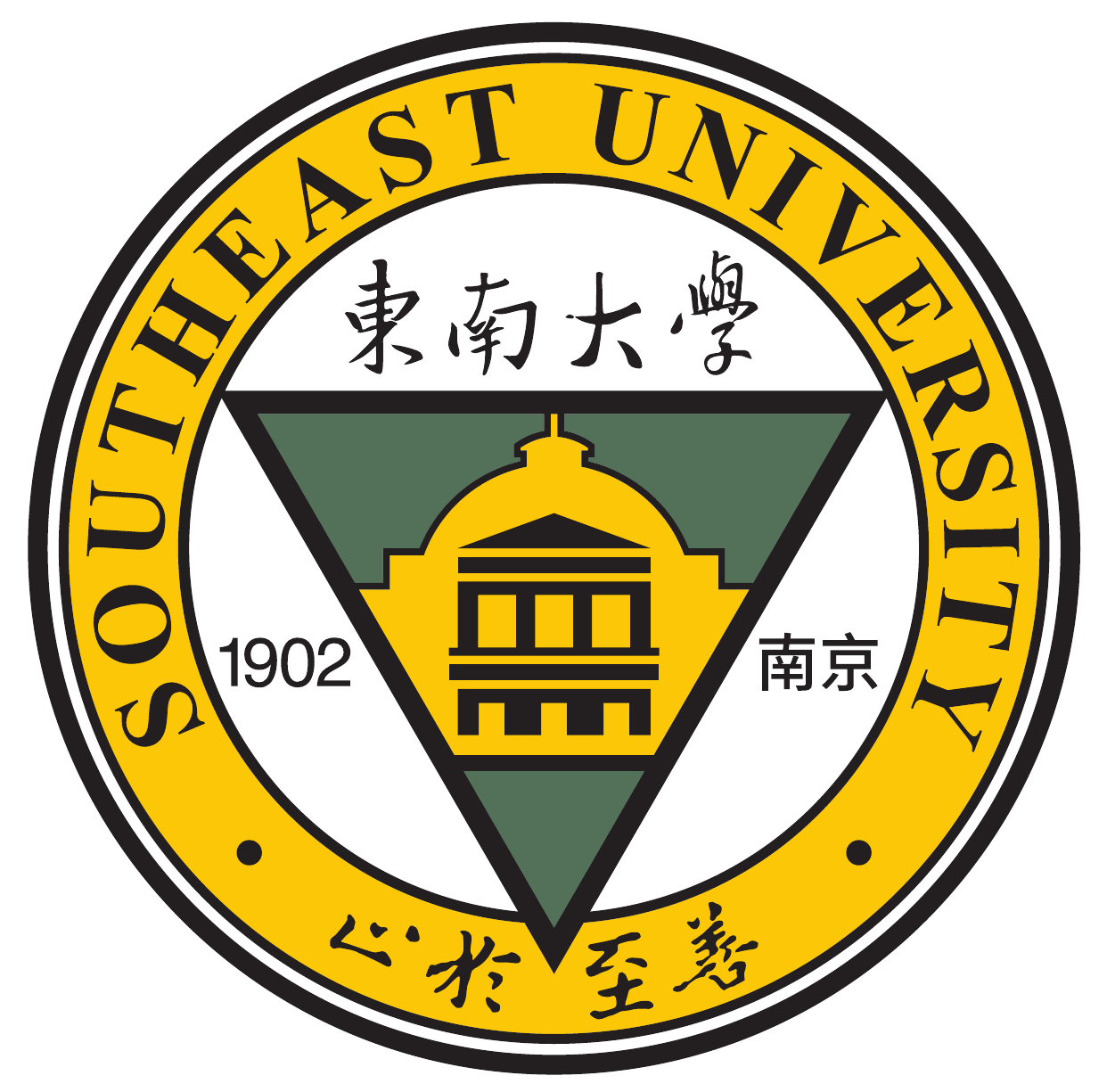}}%
  \hspace{\dr@logosep}%
  \adjustbox{valign=c}{\includegraphics[height=8.5mm]{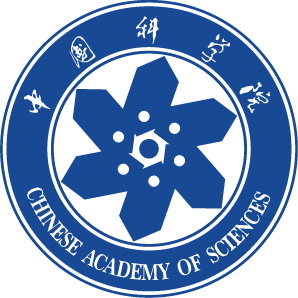}}%
  \hspace{\dr@logosep}%
  \adjustbox{valign=c}{\includegraphics[height=8.5mm]{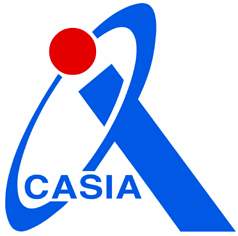}}%
  \hspace{\dr@logosep}%
  \adjustbox{valign=c}{\includegraphics[height=8.5mm]{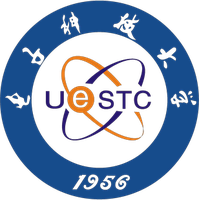}}%
  \hspace{\dr@logosep}%
  \adjustbox{valign=c}{\includegraphics[height=8.5mm]{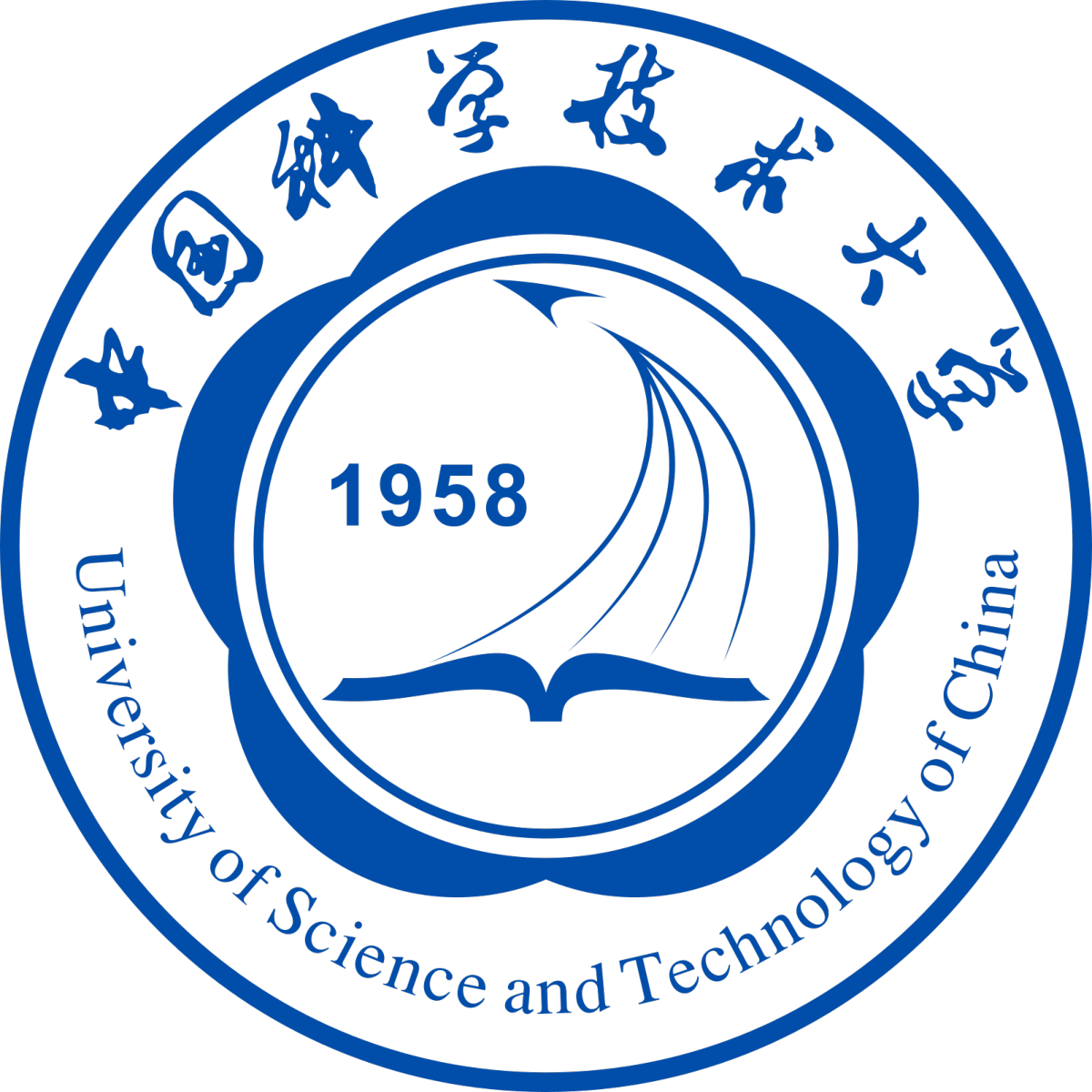}}%
  \hspace{\dr@logosep}%
  \adjustbox{valign=c}{\includegraphics[height=8.5mm]{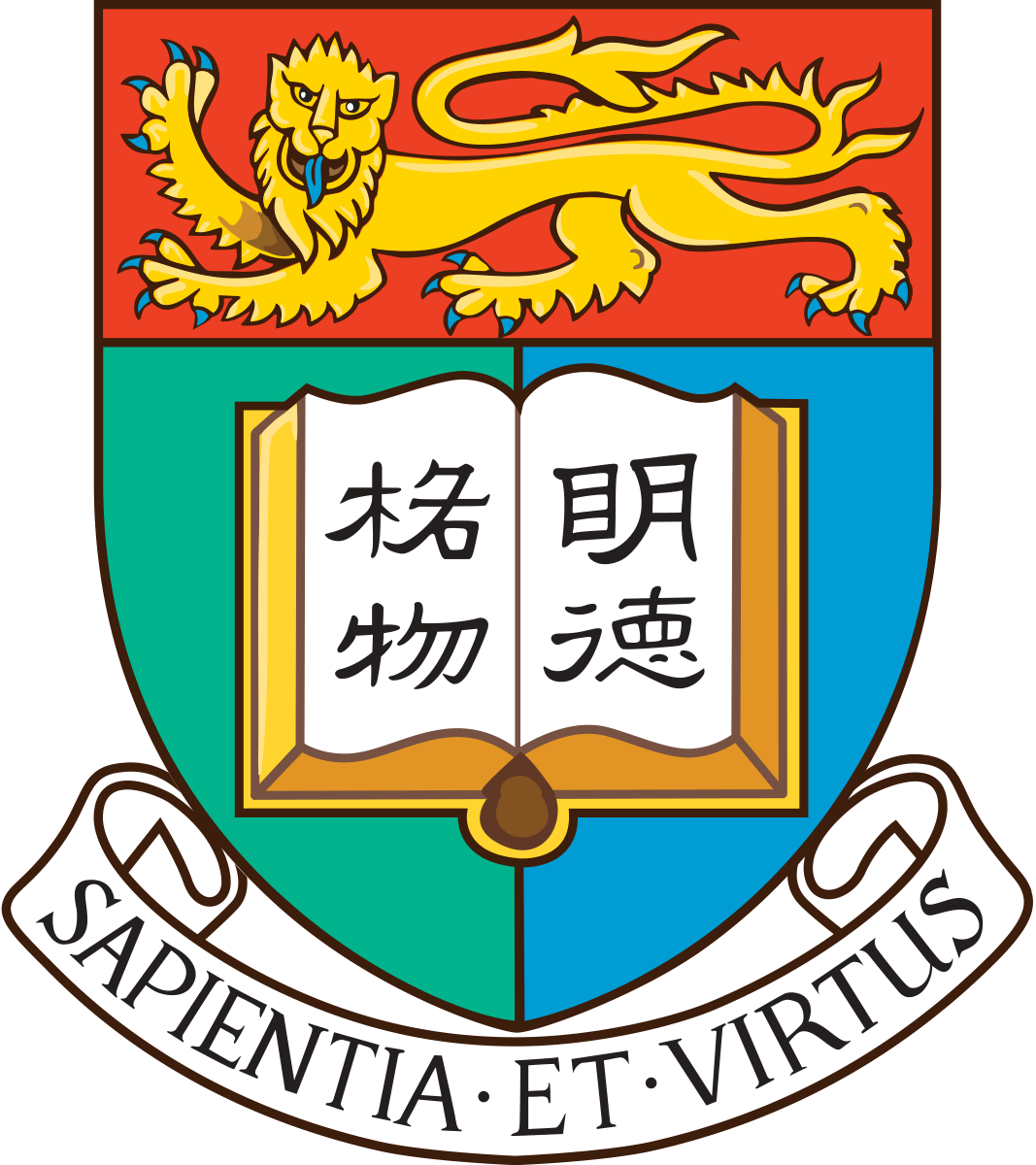}}%
  \hspace{\dr@logosep}%
  \adjustbox{valign=c}{\includegraphics[height=8.5mm]{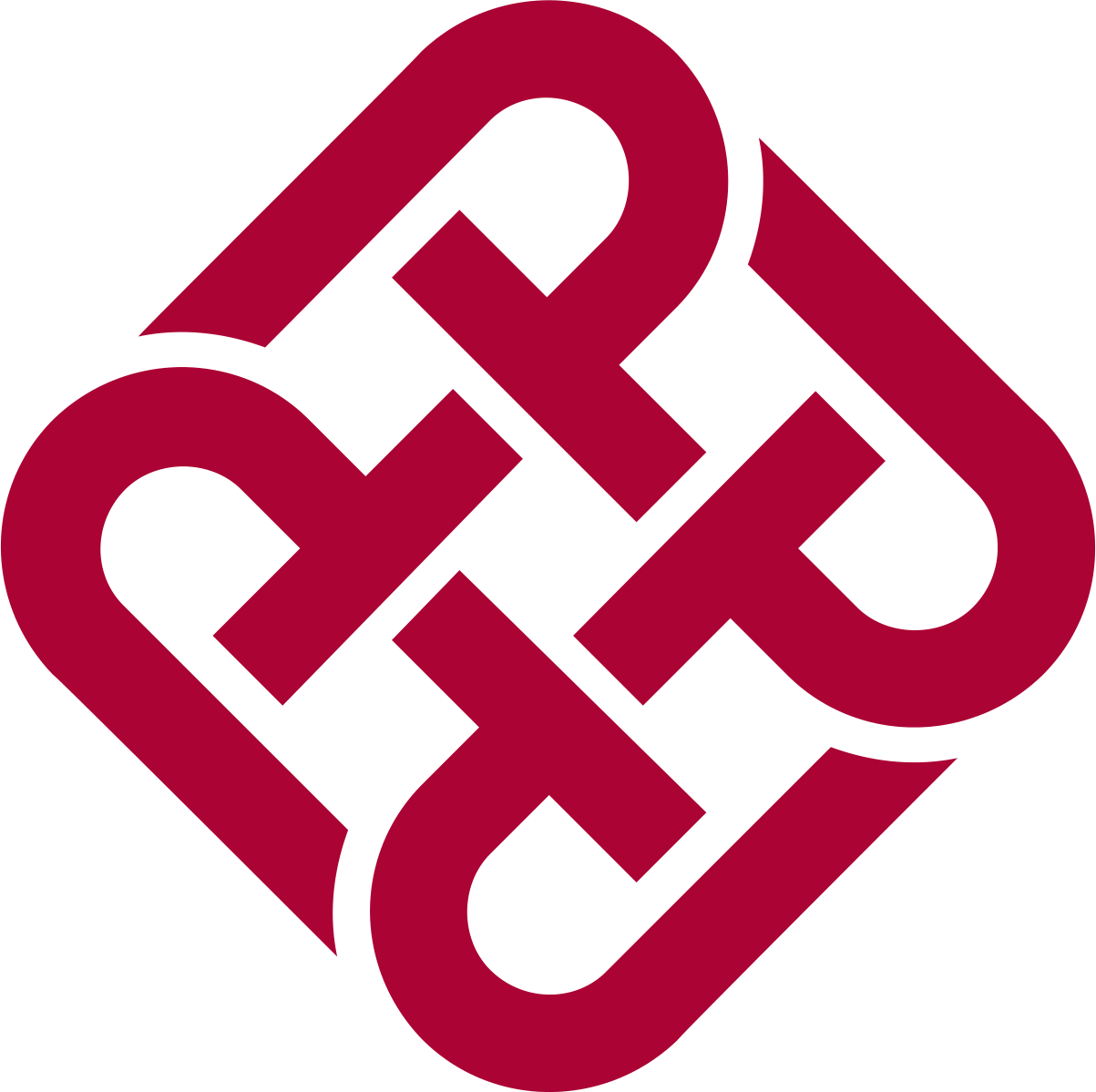}}%
}
\renewcommand{\dr@rightlogolist}{%
  \adjustbox{valign=c}{\includegraphics[height=7.5mm]{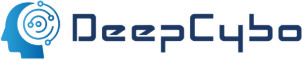}}%
}
\makeatother
\runningtitle{Where Thought Meets the World: Anatomy of Embodied Agent Harnesses}
\correspondence[\textsuperscript{$\dagger$}Corresponding authors:]{%
  \mbox{Linan Yue (\email{lnyue@seu.edu.cn})},
  \mbox{Yichao Du (\email{duyichao@mail.ustc.edu.cn})},
  \mbox{Shuo Ren (\email{shuo.ren@ia.ac.cn})},
  \mbox{Jiajun Zhang (\email{jjzhang@nlpr.ia.ac.cn})},
  \mbox{Min-Ling Zhang (\email{zhangml@seu.edu.cn})}%
}

\title{Where Thought Meets the World: Anatomy of Embodied Agent Harnesses}
\author[1,5,12,$*$]{Runyang Xia}
\author[2,3,12,$*$]{Ziyi Zhang}
\author[6]{Zihan Zhang}
\author[1,5,$\dagger$]{Linan Yue}
\author[2]{Huirui Xu}
\author[2,4]{Can Xie}
\author[1,5]{Yizhi Wang}
\author[1,5]{Yichen Xiao}
\author[8]{Weibo Gao}
\author[7,12]{Qisheng Su}
\author[7,12]{Dongnan Gui}
\author[12]{Zubin Zheng}
\author[12]{Chenlong Yin}
\author[9,12]{Shijie Lian}
\author[9,12]{Bin Yu}
\author[9,12]{Yao Zhang}
\author[9,12]{Haishan Liu}
\author[11]{Junli Ren}
\author[12]{Shuo Tao}
\author[12]{Yun Lin}
\author[12]{Qiuzhi Liu}
\author[12]{Kai Hu}
\author[12]{Zhirui Zhang}
\author[1,5]{Shimin Di}
\author[1,5]{Lei Feng}
\author[1,5]{Dengbao Wang}
\author[9,10]{Jingdong Wang}
\author[9,10,12]{Kai Chen}
\authorbreak
\author[12,$\dagger$]{Yichao Du}
\author[2,$\dagger$]{Shuo Ren}
\author[2,4,$\dagger$]{Jiajun Zhang}
\author[1,5,$\dagger$]{Min-Ling Zhang}

\fullaffiltrue
\affilopt{1}{School of Computer Science and Engineering, Southeast University}{Southeast University}
\affilopt{2}{Institute of Automation, Chinese Academy of Sciences}{Chinese Academy of Sciences}
\affilopt{3}{School of Advanced Interdisciplinary Sciences, University of Chinese Academy of Sciences}{University of Chinese Academy of Sciences}
\affilopt{4}{School of Artificial Intelligence, University of Chinese Academy of Sciences}{University of Chinese Academy of Sciences}
\affilopt{5}{Key Laboratory of Computer Network and Information Integration (Southeast University), Ministry of Education}{Southeast University}
\affilopt{6}{School of Information and Software Engineering, University of Electronic Science and Technology of China}{University of Electronic Science and Technology of China}
\affilopt{7}{University of Science and Technology of China}{University of Science and Technology of China}
\affilopt{8}{The Hong Kong Polytechnic University}{The Hong Kong Polytechnic University}
\affilbreak
\affilopt{9}{Zhongguancun Academy}{Zhongguancun Academy}
\affilopt{10}{Zhongguancun Institute of Artificial Intelligence}{Zhongguancun Institute of Artificial Intelligence}
\affilopt{11}{HKU}{HKU}
\affilbreak
\affilopt{12}{DeepCybo}{DeepCybo}

\authornote{\textsuperscript{$*$}Equal contribution.\quad \textsuperscript{$\dagger$}Corresponding authors.}

\abstract{Foundation models, including language, vision-language, visuomotor, and world-action models,
have substantially expanded the capabilities of robotic systems. However, translating conditional
model predictions into reliable physical operation depends on the surrounding runtime system,
which we refer to as the embodied agent harness. Unlike purely digital agent harnesses in
discrete, largely reversible software environments, embodied harnesses mediate interaction with
the physical world under continuous dynamics, partial observability, embodiment heterogeneity,
and irreversible risks. Yet the runtime mechanisms that support embodied agents remain fragmented
across robotic pipelines and implementation appendices, without a unified architectural
perspective. This work establishes the embodied agent harness as a first-class architectural
research object and develops a closed-loop analytical framework linking deliberative reasoning
with low-level control. Building on this framework, we decompose the design space around three
fundamental gaps: the grounding, continuity, and experience gaps. We examine how harnesses bind
model intent to action--perception contracts across sim--real backends, sustain stateful
multi-timescale execution with failure recovery, and turn episodic memory into runtime adaptation
and continual data flywheels. We further synthesize multidimensional evaluation metrics and
examine existing benchmark coverage, identifying persistent limitations in disentangling model
and harness contributions to closed-loop performance. Even as foundation models advance, moving
generalist robots from resettable laboratory trials to dependable long-term deployment remains a
system-level challenge that depends on model--harness co-evolution with verifiable safety and
evidence-grounded adaptation.
}
\metadata{Keywords}{Robotics; Embodied agent harness; Foundation models; Action grounding; Runtime orchestration; Continual learning}
\github{https://github.com/xiarunyang/awesome-Rua-Harness}
\begin{document}
\maketitle
\maketoc


\begin{figure}[H]
  \centering
  \includegraphics[width=\linewidth]{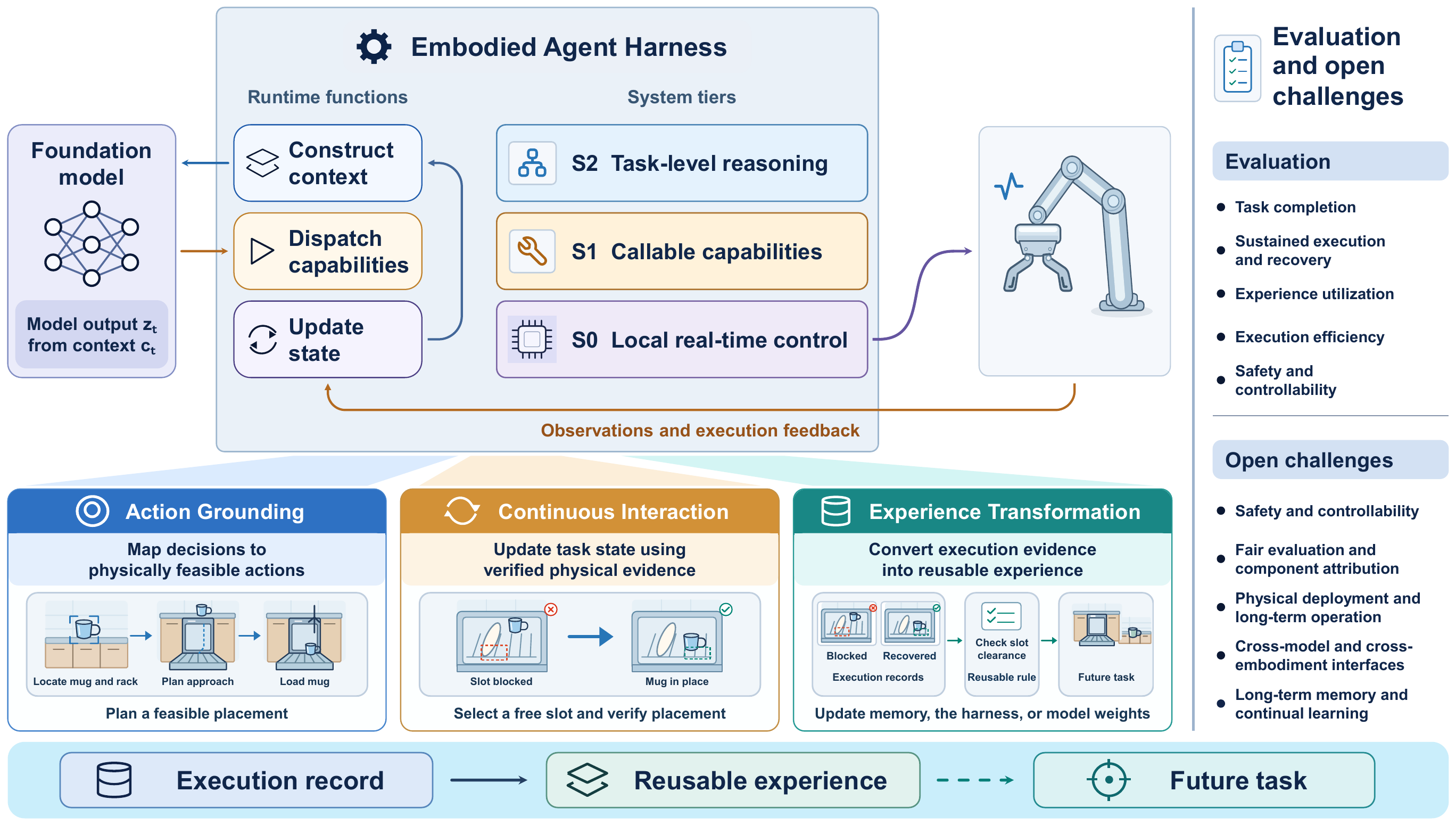}
  \caption{\textbf{Overview of the embodied agent harness and the review's analytical framework.}
The harness coordinates task-level reasoning, callable capabilities,
and local real-time control through context construction, capability
dispatch, and state update.
The framework addresses three challenges:
action grounding, continuous interaction, and experience transformation,
alongside system-level evaluation and open challenges.}
  \label{fig:overview}
\end{figure}

\section{INTRODUCTION}

\sectionepigraph{Between the idea and the reality, between the motion and the act, falls the Shadow.}{T.\,S. Eliot, ``The Hollow Men'' (1925)}

For decades, a central goal of robotics and artificial intelligence has been to develop generalist robots capable of operating across diverse industrial and everyday environments beyond structured workspaces~\cite{siciliano2016springer}.
Traditional robotic systems have relied on analytical models, hand-crafted rules, and modular perception--planning--control architectures, achieving reliable performance in constrained environments but often struggling to generalize to unfamiliar tasks and changing physical conditions~\cite{thrun2005probabilistic,garrett2021integrated}.
Deep learning and reinforcement learning have enabled robots to acquire complex sensorimotor skills through demonstrations and environmental interactions~\cite{levine2016end,chi2024diffusion}, although learned capabilities have often remained limited to specific task distributions and controlled experimental settings~\cite{ibarz2021train}.
Recently, the emergence of pre-trained foundation models has expanded the capabilities available to robotic systems, including large language models (LLMs) for semantic reasoning and task planning, vision-language models (VLMs) for multimodal perception and spatial reasoning~\cite{driess2023palme,hao2025mimoembodied,tan2026robobrain25,yuan2026embodiedr15,gong2026acebrain05,wang2026hyembodied,li2026rynnbrain11,deepcybo2026physbrain15,liauto2026mevlm},
vision-language-action (VLA) models for generalizable visuomotor control~\cite{brohan2023rt2,kim2024openvla,black2024pi0,pertsch2025fast,black2025pi05,nvidia2025grootn1},
and world models~\cite{yang2024unisim,zhou2024dinowm} and world-action models (WAMs)~\cite{nvidia2026cosmos3} for predicting environmental dynamics and their interactions with robot actions.
Together, these developments provide a foundation for robotic systems capable of reasoning about unfamiliar tasks, interpreting diverse environments, and generating actions beyond predefined scenarios.

Despite these advances, performance in isolated, resettable trials does not necessarily translate into reliable operation in the physical world~\cite{liu2024okrobot}.
This discrepancy raises a fundamental question: how can the capabilities of foundation models be translated into reliable physical task execution?
Unlike controlled experimental settings, real-world deployment requires robots to operate under continuous physical dynamics, changing environmental conditions, and limited computational resources, while satisfying requirements for safety, controllability, timely response, and execution reliability~\cite{brunke2022safe,ahn2024autort}.
Addressing these requirements involves three closely related challenges.
First, model outputs must be grounded in the current physical state of the robot and its environment to produce safe and physically feasible actions.
Second, robots must maintain coherent task execution over time by integrating new observations and execution feedback, monitoring ongoing actions, and verifying their physical outcomes~\cite{huang2022inner,du2023VLMsuccess}, while recovering from failures~\cite{liu2026liberorecover} or accommodating human intervention when necessary~\cite{dincer2026supervise}.
Third, robots must be able to effectively leverage accumulated execution experience to adapt to new tasks and changing environments without incurring excessive retraining costs~\cite{lesort2020continual}.
These challenges concern not only what foundation models can predict or generate, but also how their capabilities are integrated, coordinated, and refined through physical interaction.

Foundation models provide capabilities for perceptual state assessment~\cite{driess2023palme,du2023VLMsuccess},
task reasoning and planning~\cite{ahn2022saycan,huang2023voxposer},
dynamics prediction~\cite{yang2024unisim,zhou2024dinowm},
and policy and action generation~\cite{liang2023code,black2024pi0}.
At inference time, these models produce predictions, decisions, or actions conditioned on available inputs.
However, the quality of an individual model output does not by itself determine the reliability of physical execution.
A predicted action must be feasible under the current physical conditions, its intended effects must be established through execution feedback, and subsequent decisions must account for changes in the robot and its environment.
These requirements extend beyond individual inference steps to the coordination of perception, reasoning, and control throughout physical interaction.
They arise in different forms across end-to-end visuomotor policies and deliberative model-based robotic systems.

End-to-end visuomotor policies, ranging from task-specific neural
controllers~\cite{zhao2023act,chi2024diffusion}
to language-conditioned generalist VLA models~\cite{brohan2023rt2,kim2024openvla,black2024pi0,black2025pi05},
map visual and proprioceptive observations to robot control targets or multi-step action chunks.
Although repeated policy inference enables reactive adjustment to changing observations, many existing policies lack explicit mechanisms for tracking task progress, verifying physical outcomes, and diagnosing execution failures at the task level.
Local disturbances, such as unexpected object displacement or contact slip, may therefore lead to persistent execution errors when the resulting states fall outside the policy's learned recovery capabilities~\cite{chen2026radar,liu2026liberorecover}.
Scaling visuomotor policies also introduces challenges beyond those encountered in developing general-purpose VLMs.
More extensive reasoning can increase inference latency, creating a trade-off between reasoning capability and control responsiveness~\cite{zawalski2024ecot},
while embodiment-specific action learning may interfere with previously acquired multimodal capabilities~\cite{yu2026twinbrainvla,lian2026langforce}.
Furthermore, despite advances in large-scale robotic demonstration datasets~\cite{openx2024embodiment,khazatsky2024droid},
imitation learning from demonstrations may provide insufficient coverage of the failure states and corrective behaviors encountered during autonomous execution.
These limitations motivate complementary runtime mechanisms for maintaining task state, monitoring execution, and coordinating recovery during physical interaction.

A complementary research direction explores the use of general-purpose foundation models for deliberative robotic decision-making, including LLMs, VLMs, world models, and WAMs.
Recent studies of GPT-6 Astra report zero-shot robotic task execution through both structured capability interfaces and direct generation of robot control targets, without embodiment-specific policy pretraining~\cite{zhang2026unexpected,yang2026astranomy,lan2026envisioning}.
These developments have contributed to the emergence of agentic robotics, in which general-purpose models interact with physical environments through runtime systems that expose robotic capabilities and coordinate their execution~\cite{dong2026eva}.
Nevertheless, stronger reasoning capabilities do not eliminate the constraints imposed by physical interaction.
Inference latency can render observations and proposed actions outdated in environments that continue to evolve during model inference~\cite{xu2026rtsafe},
while continuous multimodal observations impose growing demands on context management and computational resources.
Moreover, semantically appropriate decisions do not guarantee safe physical behavior when execution constraints and outcomes remain unverified~\cite{brunke2022safe,ahn2024autort,sun2026refuses}.
Empirical studies further show that, even with the underlying foundation model held fixed, variations in action interfaces and runtime configurations can substantially affect task success and execution cost~\cite{yang2026astranomy,si2026fewertokens,wang2026embodiedfirst}.
A complementary survey of VLA deployment~\cite{dong2026deploymenttime}
examines deployment-time mechanisms spanning reasoning, inference steering and decoding, verification, adaptation, and the reuse of deployment state.
Across both visuomotor and deliberative approaches, a common systems-level question is how model outputs and physical execution evidence can be coordinated to support reliable task execution and sustained improvement.

Addressing this question requires treating the \textit{embodied agent harness} as an architectural research object in its own right, rather than as a collection of implementation-specific mechanisms surrounding learned models~\cite{zhang2026harnessvla}.
We characterize the embodied agent harness as the runtime system that coordinates model inference, capability invocation, and physical execution through a closed feedback loop.
While digital agent frameworks~\cite{yao2023react} also coordinate decisions, tool invocation, and environmental feedback, embodied harnesses must additionally accommodate continuous physical dynamics, heterogeneous control frequencies, partial observability, and potentially irreversible action consequences.
From this perspective, reliable embodied execution requires addressing three interrelated gaps:
(i)~the \textit{action grounding gap}, which concerns the translation of heterogeneous model outputs into physically feasible actions under current environmental and embodiment constraints;
(ii)~the \textit{continuous interaction gap}, which concerns the maintenance of coherent task state, temporal coordination, outcome verification, and failure recovery as physical execution unfolds; and
(iii)~the \textit{experience transformation gap}, which concerns the conversion of execution trajectories, verified outcomes, and human interventions into reusable knowledge, improved runtime mechanisms, and training data for subsequent model adaptation~\cite{wang2024voyager,zhang2026harnessvla}.

Figure~\ref{fig:overview} summarizes this architectural perspective.
The embodied agent harness coordinates task-level reasoning, callable capabilities, and local real-time control through three core runtime functions: context construction, capability dispatch, and state update.
Consider a robot placing a mug in a rack.
The system must first translate the placement goal into a physically feasible action, identify an alternative when the intended slot is obstructed, and verify that the mug has been successfully placed.
Beyond the current task, the resulting execution evidence can inform future placement strategies, for example, by establishing the need to check slot clearance before initiating an approach.
This example illustrates how action grounding, continuous interaction, and experience transformation connect individual model decisions with physical task outcomes and improvement across episodes.

This architectural perspective builds on, rather than replaces, the modular principles of classical robotics~\cite{garrett2021integrated}.
Whereas traditional systems often rely on explicitly specified task logic, physical models, and execution procedures, foundation-model-driven systems provide greater flexibility in interpreting goals, reasoning about unfamiliar situations, and generating candidate actions.
The role of the harness is to coordinate these learned capabilities with the physical and operational constraints of deployment.
As foundation models acquire richer semantic, spatial, and sensorimotor capabilities, the division of responsibilities between models and their surrounding runtime systems may evolve.
Some functions previously implemented through explicit runtime mechanisms may be increasingly supported by learned models, while other mechanisms, particularly those responsible for physical feasibility, temporal coordination, and safety assurance, remain necessary to regulate their execution.
The development of embodied robotic systems should therefore be viewed as a process of model--harness co-evolution, in which improvements in model capabilities and runtime mechanisms jointly contribute to more reliable, adaptable, and sustained physical operation~\cite{ahn2024autort,zhang2026harnessvla}.

We synthesize prior work on the architecture of embodied agent harnesses to develop a
unified conceptual and analytical framework for designing dependable foundation-model-driven robotic
systems. Our contributions and the organization of this paper are structured as follows:
\begin{itemize}[leftmargin=*, itemsep=0.3em, topsep=0.4em]
    \item \textbf{Definitions and analytical framework (Section~2):} defining the embodied agent harness as
    a cross-tier runtime system spanning System~2, System~1, and System~0, formalizing its closed
    decision--execution loop and fixed-model design objective, and characterizing the three coordination
    gaps in action grounding, continuous interaction, and experience transformation.
    \item \textbf{Interaction interfaces and action grounding (Section~3):} classifying action interface
    representations across abstraction levels, examining the translation pathways that convert diverse
    model outputs into physical commands, analyzing perception grounding and observation contracts, and
    examining embodiment abstraction and sim--real backend interfaces.
    \item \textbf{Runtime orchestration and task continuity (Section~4):} reviewing mechanisms for
    structured state and context organization, multi-timescale scheduling and multi-model coordination,
    execution monitoring and outcome verification, and closed-loop failure diagnosis and recovery.
    \item \textbf{Experience reuse and continual learning (Section~5):} analyzing how execution traces,
    episodic memories, and human interventions are represented and distilled into reusable skills,
    self-optimizing harness configurations, and training data flywheels.
    \item \textbf{Evaluation, open challenges, and outlook (Sections~6--8):} synthesizing multidimensional
    system evaluation metrics and benchmark coverage (Section~6), examining open problems in verifiable
    physical safety, fair and modular evaluation, large-scale deployment, cross-model and cross-embodiment
    interfaces, and lifelong learning (Section~7), and concluding in Section~8.
\end{itemize}

\begingroup
\setlength{\intextsep}{7pt}
\begin{figure}[H]
  \centering
  \includegraphics[width=0.93\linewidth]{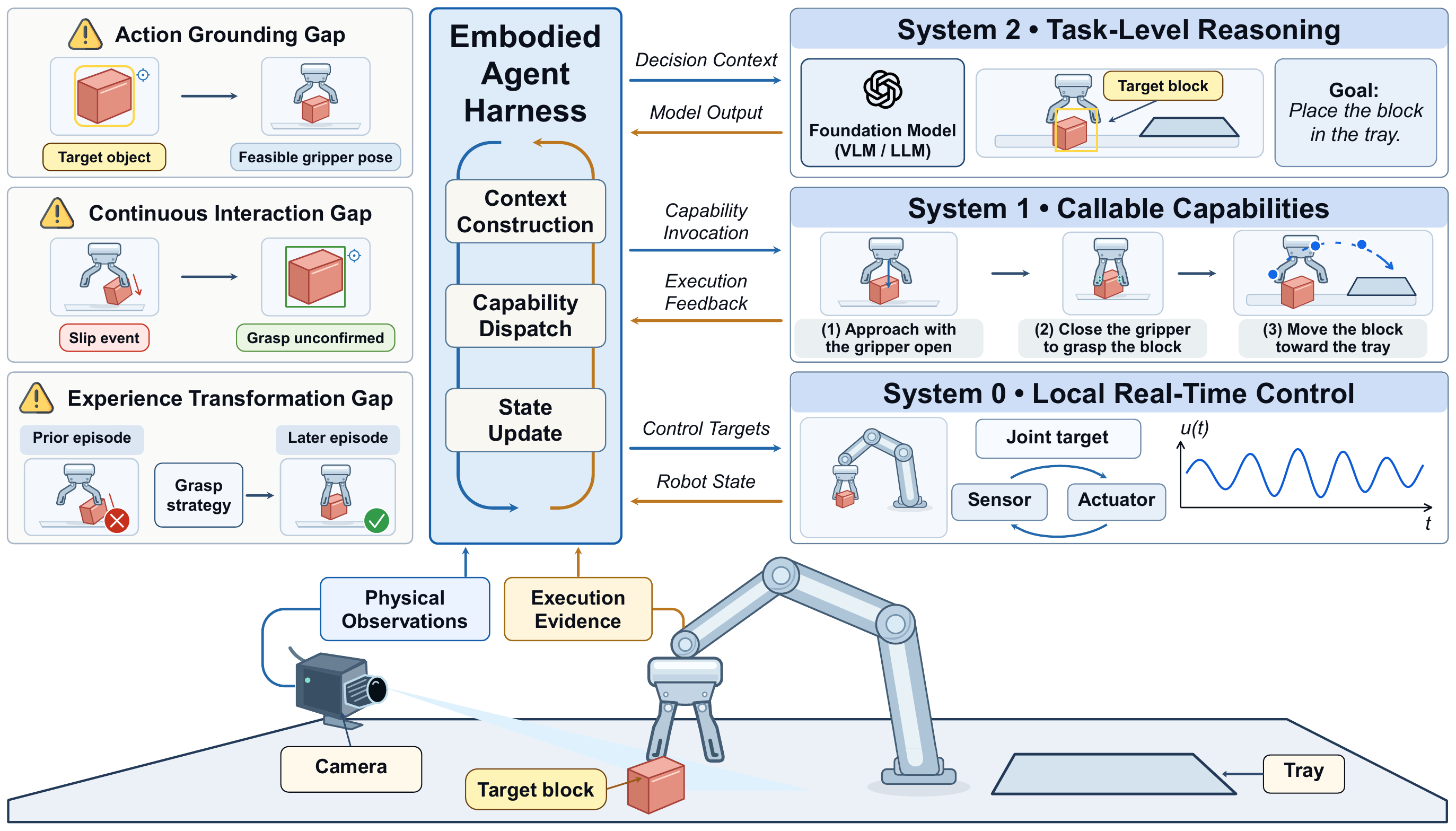}
  \caption{ \textbf{Cross-tier coordination framework of the embodied agent harness.}
Context construction, capability dispatch, and state update establish
a closed loop between System~2, System~1, and System~0.
The block transfer example illustrates the challenges of action
grounding, continuous interaction, and experience transformation
within and across task episodes.}
  \label{fig:framework}
\end{figure}
\endgroup

\section{DEFINITIONS AND ANALYTICAL FRAMEWORK}

Embodied task execution involves decision-making and control at multiple
levels of abstraction, from interpreting task goals and selecting actions
to invoking perceptual and motor capabilities and regulating the physical
state of the robot.
Dual-process theories distinguish fast, automatic \textbf{System~1}
processing from deliberative \textbf{System~2}
reasoning~\cite{stanovich2000individual,kahneman2011thinking}.
Extending this distinction to robotics, Lan et al.~\cite{lan2026envisioning}
incorporate \textbf{System~0} into their reference architecture for
agentic robotics to explicitly account for local real-time control.
Within this three-tier architecture, \textbf{System~2} supports task-level
reasoning, decision-making, and outcome verification;
\textbf{System~1} provides callable capabilities, including perception,
motion planning, and manipulation; and \textbf{System~0} interfaces
with the robot's sensors and actuators to perform local real-time control
during interaction with the environment.

Complementing this functional hierarchy, recent surveys have examined
the runtime mechanisms that connect model capabilities with physical
execution.
Huang et al.~\cite{huang2026embodiedhuang} characterize the embodied
harness as a runtime control plane that coordinates executable
capabilities, monitors execution outcomes, and manages interventions.
Zeng et al.~\cite{zeng2026whereyzeng} emphasize its role as a stateful
runtime system that maintains task and execution state while mediating
an embodied foundation model's interaction with the physical world
through one or more robot bodies.
These perspectives emphasize the complementary roles of capability
coordination and state maintenance in embodied task execution.

Whereas the three-tier architecture describes the distribution of
functional responsibilities, the harness addresses how these
responsibilities are coordinated throughout physical interaction.
Before dispatch, translating task-level decisions into executable
invocations depends on current environmental observations, robot state,
and available capabilities.
During execution, task-level reasoning, skill execution, and local
control operate on different timescales, requiring the runtime to
coordinate their activities and manage interruptions, cancellations,
retries, and replanning in response to observations and execution events.
When a capability reports completion, physical feedback is needed to
determine whether its intended effects have been achieved and whether
preconditions for subsequent actions still
hold~\cite{lan2026envisioning,zeng2026whereyzeng}.
These requirements concern not only the execution of individual
capabilities but also the dependencies between successive actions
and decisions.

From this cross-tier perspective, we define the
\textbf{Embodied Agent Harness} as the runtime system that coordinates
capability invocation, execution state, and physical feedback across
System~2, System~1, and System~0.
Rather than constituting an additional functional tier, the harness
comprises the runtime mechanisms through which these tiers interact.
It establishes a closed loop between task-level decision-making and
physical execution by constructing decision contexts, dispatching
executable capabilities, and updating runtime state in response to
observations and execution feedback.

Figure~\ref{fig:framework} illustrates this closed-loop coordination
through a block-transfer task.
To place the target block in the tray, the harness constructs a
decision context from current observations and execution evidence,
grounds the model's decision in the available capabilities and
physical constraints, and coordinates execution across the three tiers.
Selecting a feasible gripper pose requires accounting for both the
spatial configuration of the target block and the robot's kinematic
constraints.
If the block slips during grasping, completion of the gripper-closing
command does not establish that the object is securely held.
The harness must therefore update the task state to reflect the
unconfirmed grasp and obtain sufficient physical evidence before
allowing the subsequent lifting action to proceed.
Beyond the current task, the recorded execution evidence may inform
the selection or refinement of grasp strategies in future episodes,
provided that their applicability under new physical conditions
can be established.

The example reveals three interrelated challenges in cross-tier
coordination.
Within individual tasks, the harness must establish the correspondence
between model decisions and physically executable actions, while
maintaining coherent task progression as physical conditions evolve.
Across episodes, it should determine what execution evidence should be
retained, how it should be represented, and under what conditions
it can inform future decisions~\cite{lan2026envisioning,zeng2026whereyzeng}.
Building on this perspective, \S~2.1 formalizes the within-task
execution loop and its core runtime functions, while \S~2.2
characterizes three fundamental challenges:
\textbf{Action Grounding}, \textbf{Continuous Interaction}, and
\textbf{Experience Transformation}.

\subsection{Runtime mechanisms and formalization of the embodied agent harness}

\leadtext{The decision--execution loop.}
The cross-tier coordination illustrated in Figure~\ref{fig:framework}
can be described as a closed decision--execution loop involving three
core harness functions: context construction, capability dispatch,
and state update.
Context construction integrates task-relevant observations and
execution history into the information available to the model.
Capability dispatch translates model outputs into executable
invocations according to the available capabilities and current
physical conditions.
State update incorporates observations and execution feedback into
the runtime state that informs subsequent decisions.
HarnessNav-0~\cite{wang2026harnessnav0} illustrates this coordination
in navigation: the agent decomposes the task instruction, the skill
layer issues commands, and the robot layer translates these commands
into executable controls and returns execution results to the agent.

\leadtext{Evidence-grounded task progression.}
A central requirement of this loop is to distinguish the execution
status of a capability from the physical outcome it is intended to
achieve.
The reported completion of a skill or control command does not
necessarily establish that its intended effects have been achieved
or that the preconditions of subsequent actions are satisfied.
Reliable task progression therefore depends on maintaining a task state
grounded in physical evidence---preserving uncertainty when feedback is
inconclusive and triggering additional observations or verification when
preconditions remain unconfirmed.
Although outcome verification may be performed by specialized
detectors, foundation models, or other components, the harness
coordinates when verification is required, associates the resulting
evidence with the relevant task conditions, and determines whether
the robot can proceed with the actions that depend on those
conditions.

\leadtext{Formalization of the execution loop.}
Let \(g\) denote the task goal, \(o_t\) the available observations
of the environment and robot embodiment, and \(h_t\) the runtime
state, which encompasses task progress and its supporting evidence,
execution history, and active capability invocations.
Given a foundation model \(\pi_\theta\) and a harness
\(\mathcal H_\phi\), the decision--execution cycle can be expressed as

\[
\begin{aligned}
  c_t &= \mathcal H_\phi^{\mathrm{ctx}}(g,o_t,h_t),\\
  z_t &= \pi_\theta(c_t),\\
  u_t &= \mathcal H_\phi^{\mathrm{dispatch}}(z_t,g,o_t,h_t),\\
  (o_{t+1},f_{t+1}) &\sim P_{\mathrm{exec}}(\cdot\mid u_t,o_t,h_t),\\
  h_{t+1} &= \mathcal H_\phi^{\mathrm{update}}
  (g,h_t,u_t,o_{t+1},f_{t+1}).
\end{aligned}
\]

Here, \(c_t\), \(z_t\), and \(u_t\) denote the decision context,
model output, and dispatched capability invocation, respectively.
The execution distribution \(P_{\mathrm{exec}}\) abstracts the
interaction among the invoked capabilities, local controllers,
and the physical environment, yielding updated observations
\(o_{t+1}\) and execution feedback \(f_{t+1}\).
The state update operator integrates these signals into \(h_{t+1}\),
which may include newly verified task conditions, invalidated
assumptions, and unresolved execution outcomes.

The index \(t\) refers to model-mediated decision events rather than
individual control timesteps.
Between successive decision events, sensing, capability execution,
monitoring, and local control may continue asynchronously at different
frequencies.
The formulation therefore abstracts the underlying multi-timescale
execution processes without requiring their synchronization with
model inference.
Similarly, the three harness operators describe functional
responsibilities rather than necessarily distinct software modules;
their implementations may be distributed across multiple system
tiers and components.

\leadtext{Harness design objective.}
With the foundation model, robot embodiment, and task environment
held fixed, the objective of harness design is to select an
admissible runtime configuration that maximizes the expected
return over task trajectories:

\[
  \phi^\star\in \arg\max_{\phi\in\Phi_{\mathrm{adm}}}
  \mathbb E_{\tau\sim P_{\theta,\phi}(\cdot\mid g)}
  \bigl[R(\tau,g)\bigr],
\]

where \(\tau\) denotes a complete execution trajectory,
\(P_{\theta,\phi}\) represents the trajectory distribution induced
by the interaction between the model and the harness under the
specified deployment conditions, and \(R(\tau,g)\) evaluates
task completion quality and execution overhead.
The admissible design space \(\Phi_{\mathrm{adm}}\) specifies
runtime configurations that satisfy the prescribed deployment
constraints, including physical safety, controllability, and
resource limitations.
Holding \(\theta\) fixed provides a basis for isolating the
contribution of the harness, provided that the robot, environment,
available capabilities, and execution budgets are matched.
This objective serves as a conceptual basis for harness design
and controlled evaluation, rather than prescribing a particular
optimization algorithm.

The formulation above characterizes within-task coordination through
the grounding of model outputs in executable actions and the integration
of physical feedback into subsequent decisions.
Across episodes, the resulting execution trajectories provide evidence
that can inform updates to external memory, harness configurations
\(\phi\), or model parameters \(\theta\), as discussed in Section~5.
These two timescales of coordination motivate three fundamental
gaps: action grounding, continuous interaction, and experience
transformation, which are examined in the following subsection.

\subsection{Three gaps in cross-tier coordination}

\subsubsection{Action grounding gap}

Task-level decisions typically specify desired outcomes, yet achieving the
same goal may require different actions depending on the physical
configuration of the scene and the state of the robot. Selecting an
appropriate capability and specifying its execution parameters require
knowledge of target objects, environmental constraints, and the robot's
kinematic capabilities. Visual geometry alone often reveals little
about friction, mass, or compliance. For example, lifting a deformable
pouch requires a grip that accounts for how the material yields under
load. If the pouch contains liquid, the motion of the fluid also
affects how the load shifts during transport. Two pouches with similar
outlines may therefore require different grip forces, impedance
settings, and acceleration profiles. The \textbf{action grounding gap} arises from the discrepancy
between the information expressed in task-level decisions and the
execution parameters required to realize those decisions under the
prevailing physical conditions.

The extent of this discrepancy depends partly on the abstraction level
of the available execution interface, which determines how much physical
detail the agent must resolve before dispatch in the current task.
Evaluations on CaP-Bench, introduced in CaP-X~\cite{fu2026capx},
show that manipulation performance declines as human-designed action
abstractions are removed.
Beyond interface abstraction, accurately grounding action parameters in
the current physical scene presents a distinct challenge.
\emph{Seeing Is Not Reaching}~\cite{zhang2026seeing} reports that some vision-language-action
models continue to reach toward locations encountered during training
even after the target object has been relocated.
Similarly, e2RUA~\cite{zhang2026e2rua} reports execution failures in episodes where agents
correctly answer perception, task-understanding, and planning questions,
and further shows that accurate 2D pointing does not necessarily resolve
the 3D localization required for grasping.
Together, these findings highlight two complementary aspects of action
grounding: the abstraction provided by the execution interface and the
ability to determine physically appropriate execution parameters from
current observations available to the agent.

Action grounding is further complicated by the temporal dynamics of
physical interaction. Even when an invocation is appropriate at the time
of generation, changes in the environment or robot state may render it
invalid before or during execution. VLALagBench~\cite{wen2026vlalagbench} demonstrates that
inference latency can substantially reduce task success in dynamic
environments with moving targets, with sensitivity varying across tasks
and policies. The temporal dimension of action
grounding therefore concerns whether the physical conditions underlying
a generated action remain valid when that action is executed.

\subsubsection{Continuous interaction gap}

Even when individual actions are appropriately grounded, their execution
does not necessarily ensure coherent task progression. Physical
interactions continuously alter object states, spatial relations, and the
conditions on which subsequent actions depend. Execution deviations may
invalidate previously established task conditions, requiring the system
to reassess which parts of the task remain feasible. RoboRecover~\cite{li2026roborecover}
evaluates policies from intermediate states reconstructed from execution
trajectories and shows that performance under standard initial conditions
does not reliably predict recovery performance.
Effective recovery therefore requires identifying which previously
established conditions remain valid and which require re-verification
or restoration.

Maintaining coherent task state also requires integrating evidence that
may no longer be available in the current observation. RoboDojo~\cite{chen2026robodojo} includes
memory-dependent tasks in which appropriate actions rely on information
acquired earlier in the interaction.
Beyond retaining historical information, coherent task progression also
depends on verifying whether an executed action has produced its intended
physical effect.
Using a shared rule-based skill executor, SCOPER-bench~\cite{wei2026scoper17657} identifies premature
termination, unreliable outcome judgments, and repeated skill invocations
that impede task progression as recurring System~2
failures. Together, these findings highlight
two complementary requirements for task-state maintenance: preserving
task-relevant evidence from earlier observations and incorporating new
execution feedback to verify physical outcomes and determine subsequent
actions.

The continuous interaction gap thus arises from the discrepancy
between the partial and temporally distributed evidence available during
execution and the evolving task state required for coherent decision-making
throughout physical interaction.
Unlike action grounding, which concerns the translation of decisions
into executable physical actions, continuous interaction concerns how
the consequences of those actions inform subsequent decisions.
Within the runtime loop formalized in \S~2.1, this gap centers on how
new observations \(o_{t+1}\) and execution feedback \(f_{t+1}\) are
integrated to update the runtime state from \(h_t\) to \(h_{t+1}\),
enabling the harness to determine whether to continue execution,
acquire additional evidence, initiate recovery, or terminate the task
under current physical conditions.

\subsubsection{Experience transformation gap}

A task trajectory records execution outcomes under a particular set of
physical and operational conditions. However, observing a successful
outcome does not necessarily reveal why the execution succeeded or whether
the same strategy will remain effective under different conditions.
When multiple interventions precede task completion, the trajectory
alone may be insufficient to establish their individual contributions
or the conditions under which their benefits can be reproduced.
The \textbf{experience transformation gap} therefore arises from the
discrepancy between execution evidence acquired under specific conditions
and the reusable knowledge required to improve future execution across
tasks and environments.

One challenge is that the information relevant to future tasks may not
be known when the experience is acquired. MeMoREval~\cite{wang2026memoreval} separates experience
acquisition from subsequent requests, requiring agents to respond without
access to new observations. Its evaluations show that different
representations of the same experience can lead to different levels of
task performance. The effectiveness of experience
reuse therefore depends not only on the information available during
execution but also on which information is retained and how it is
represented for subsequent retrieval and reasoning.

Even when relevant experience is retained, its effectiveness should be
established under the conditions in which it will be reused.
LIBERO~\cite{liu2023libero} distinguishes the transfer of declarative knowledge about objects
and scenes from the transfer of procedural knowledge about how to act,
demonstrating that certain forms of supervised pretraining can hinder
subsequent lifelong learning.
A 123-round study of agentic skill discovery~\cite{wang2026what31760} reveals a related challenge
at the level of skill composition: although individual skill modifications
passed their corresponding tests, the resulting skill chain failed to
complete the target manipulation task.
These findings suggest that the value of accumulated experience cannot
be assessed solely through the effectiveness of individual updates.
Instead, judging its actual benefit requires downstream task evaluation,
where shifting execution conditions and interactions among capabilities
affect applicability and overall performance.

Taken together, the three gaps characterize complementary challenges in
translating model capabilities into reliable physical task execution and
sustained improvement. Within individual tasks, action grounding establishes
the correspondence between task-level decisions and executable physical
actions, while continuous interaction maintains coherent task progression
as physical conditions evolve. Across tasks and episodes, experience
transformation extends this closed-loop process by converting accumulated
execution evidence into knowledge and capabilities that can improve future
execution. Following this analytical framework, Sections~3--5 examine
interaction interfaces and action grounding, runtime orchestration and
task continuity, and experience reuse and continual learning, respectively.


\begin{figure}[H]
  \centering
  \includegraphics[width=\linewidth]{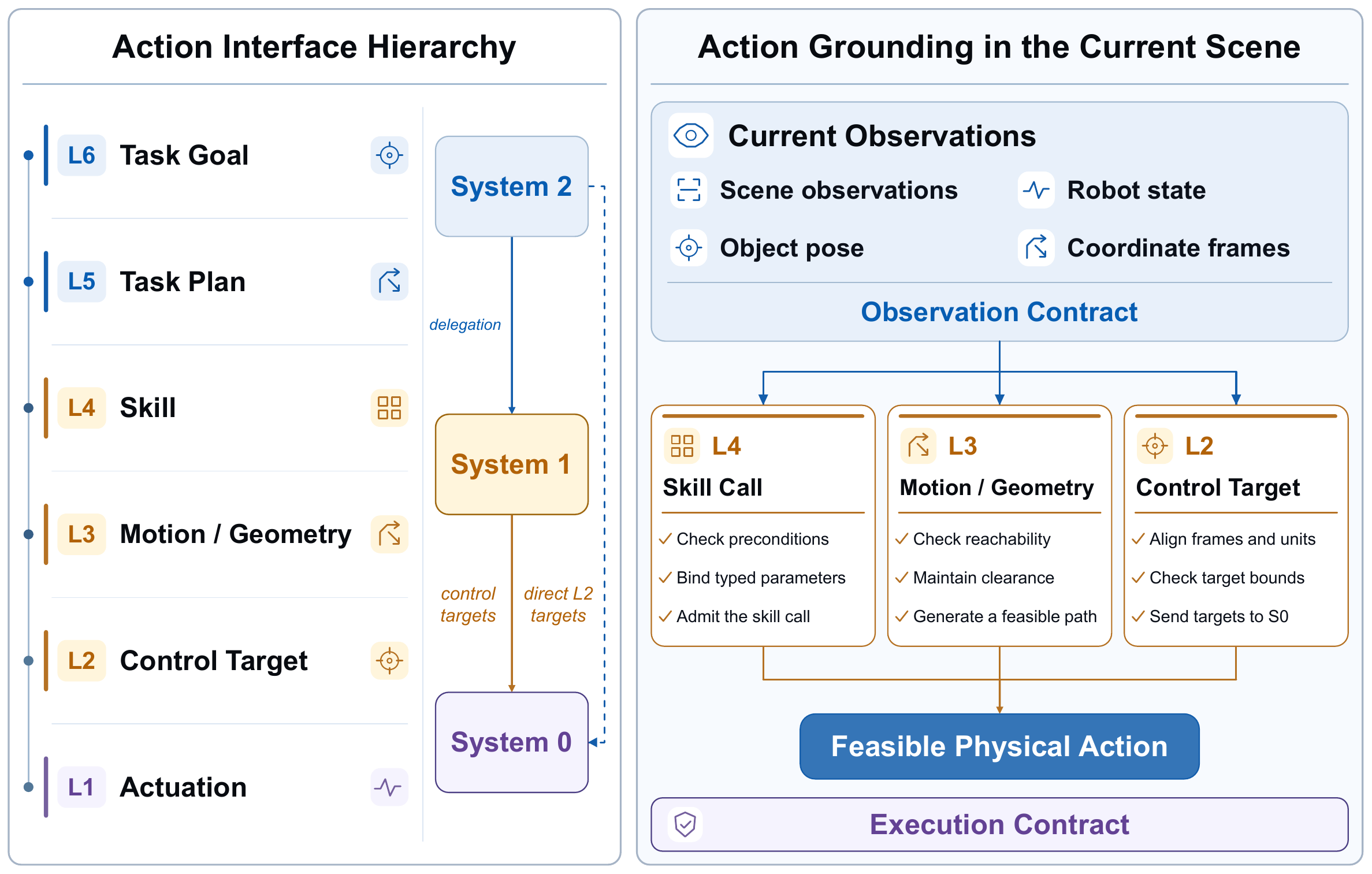}
  \caption{\textbf{Action interface hierarchy and physical grounding mechanisms.}
The six levels of action abstraction span three system tiers,
with grounding requirements varying across action interfaces.
Observation and execution contracts connect model outputs with
current physical conditions to support feasible robot actions.}
  \label{fig:grounding}
\end{figure}

\section{INTERACTION INTERFACES AND ACTION GROUNDING}

Bridging the action grounding gap requires establishing a correspondence
between model outputs and physically executable actions under the current
environmental and embodiment constraints.
Within the decision--execution loop formalized in Section~2.1, this
process involves context construction
$c_t = \mathcal{H}_\phi^{\mathrm{ctx}}(g, o_t, h_t)$,
foundation-model inference $z_t = \pi_\theta(c_t)$, and capability
dispatch
$u_t = \mathcal{H}_\phi^{\mathrm{dispatch}}(z_t, g, o_t, h_t)$.
The information and constraints required for action grounding depend
on the level of abstraction at which the model interacts with the
physical system.
Figure~\ref{fig:grounding} maps six levels of action abstraction to
the three functional tiers and illustrates how grounding requirements
vary across action interfaces.
A skill invocation (L4) requires establishing that its preconditions
are satisfied; a motion specification (L3) requires the generation
or validation of a physically feasible trajectory with sufficient
clearance; and a control target (L2) requires consistent physical
units, coordinate frames, and admissible target bounds.

Action grounding involves complementary downward and upward information
flows.
In the downward direction, the dispatch operator
$\mathcal{H}_\phi^{\mathrm{dispatch}}$ translates heterogeneous model
outputs $z_t$ into executable invocations $u_t$ through control
translation, delegation to motion solvers or skills, and programmatic
composition.
Execution contracts specify the parameter semantics, applicability
conditions, and constraints governing these invocations.
In the upward direction, perception pipelines transform raw sensor
measurements into observations $o_t$ according to observation contracts
that specify their representation, physical reference frames, and
reliability.
The context construction operator $\mathcal{H}_\phi^{\mathrm{ctx}}$
integrates these observations with the task goal $g$ and runtime state
$h_t$ to construct the decision context $c_t$.
When the available observations are insufficient to resolve visual or
geometric ambiguity, the harness may expose additional perception
capabilities for on-demand information acquisition.
Supporting both directions, embodiment abstraction and sim--real
backend interfaces provide common observation and action semantics
across heterogeneous robot embodiments and simulation environments,
while accounting for platform-specific physical constraints.

Following this perspective, Section~3.1 organizes action interfaces
according to their levels of abstraction and the corresponding
requirements for physical execution.
Section~3.2 examines action grounding mechanisms and execution
contracts, while Section~3.3 considers perception grounding and
observation contracts in robotic systems.
Section~3.4 then discusses the backend interfaces that support
the reuse of these mechanisms across robot embodiments and
simulated and physical environments.

\subsection{Action interface hierarchy and output representations}

\leadtext{Six levels of action abstraction.}
Downward action interfaces range from L6 user goals $g$ down to L1 hardware
actuation (Table~\ref{tab:action-interfaces}), organizing model outputs $z_t$
across deliberate System~2 (S2) reasoning, System~1 (S1) skill or solver
execution, and real-time System~0 (S0) stabilization~\cite{lan2026envisioning}.
At the upper boundary (L6), user goals $g$ span underspecified natural-language
requests requiring uncertainty-calibrated clarification in
KnowNo~\cite{ren2023knowno}, personalized preference grounding in
TidyBot~\cite{wu2023tidybot}, and translation into formal temporal-logic
formulas with target anchoring in Lang2LTL~\cite{liu2023lang2ltl}.
At the lower boundary (L1), high-frequency servo loops, often operating
at kilohertz rates, generate joint torque or motor current commands.
Control strategies include operational space control~\cite{khatib1987unified}
and impedance control~\cite{hogan1985impedance}, with execution supported
by robotics middleware and control frameworks such as
ROS~2~\cite{macenski2022ros2} and XBot2~\cite{laurenzi2023xbot2}.
Between these boundaries, model-facing interfaces across L2--L5 navigate
a core trade-off: lower tiers preserve contact-rich expressivity at the
cost of tight kinematic coupling and high loop frequencies, whereas higher
tiers decouple slow reasoning from body dynamics while inheriting the
bounds of downstream solvers and skill libraries.
Table~\ref{tab:action-interfaces} summarizes both these cross-tier output
signals and the corresponding harness grounding roles examined next.

Across L2--L5, model outputs take distinct structural forms tailored to
each abstraction tier. At L2, specialist visuomotor policies and generalist
VLAs alike output single-step targets or $H$-step action chunks under two
main output parameterizations. Discrete formulations tokenize actions via
uniform binning~\cite{brohan2023rt1,brohan2023rt2,kim2024openvla},
residual vector quantization~\cite{lee2024vqbet}, or DCT+BPE chunk
compression~\cite{pertsch2025fast}; continuous formulations directly
predict chunks of joint-position targets~\cite{zhao2023act} or Cartesian
trajectories with time-varying stiffness parameters~\cite{kamijo2024compact},
or sample multimodal distributions via
diffusion~\cite{chi2024diffusion,octo2024octo} and flow
matching~\cite{black2024pi0,nvidia2025grootn1}.
Reasoning-augmented VLAs such as ECoT~\cite{zawalski2024ecot} generate
structured reasoning about subtask plans, object bounding boxes,
end-effector positions, and intended motions before predicting L2 action
tokens, trading higher autoregressive latency for improved generalization.
By contrast, frontier multimodal reasoning models such as GPT-6 Astra
can bypass learned skill libraries and emit sparse numerical L2 targets
directly~\cite{lan2026envisioning,zhang2026unexpected}.
Moving upward to L3, geometric interfaces specify motion without dense
per-tick trajectories, encoding sparse keyposes~\cite{shridhar2023peract},
dynamical attractors~\cite{ijspeert2013dmp}, or 3D value maps and relational
keypoint constraints~\cite{huang2023voxposer,huang2024rekep}.
At L4 and L5, outputs shift to semantic and symbolic abstractions, taking
the form of parameterized skills and spatially grounded manipulation
primitives~\cite{shridhar2022cliport,ahn2022saycan,mayr2023skiros2} at L4,
and multi-step skill sequences~\cite{huang2022inner} or PDDL problem
specifications for classical planners~\cite{liu2023llmp} at L5.

\leadtext{Action granularity in code and model outputs.}
In Code as Policies~\cite{liang2023code},
ProgPrompt~\cite{singh2023progprompt}, and CodeAct~\cite{wang2024codeact}, code does not commit the
model to a fixed action granularity; instead, it acts as a polymorphic carrier spanning L2--L5
whose effective abstraction level is governed by the APIs $\mathcal{H}_\phi$ exposes: a single
script can express tight L2 feedback or waypoint loops, invoke L3 geometric transforms and solvers,
dispatch L4 skills or wrapped visuomotor policies, and encode L5 conditional branching and
long-horizon control flow.
The granularity can also vary within a single model. Unified-RUA~\cite{zhan2026unifiedrua}
supports both tool calls and continuous trajectory generation.

\begin{table}[p]
\centering
\caption{Six levels of action abstraction and harness roles across System~2, System~1, and System~0.}
\label{tab:action-interfaces}
\setlength{\parskip}{0pt}
\setlength{\tabcolsep}{5pt}
\setlength{\extrarowheight}{0pt}
\renewcommand{\arraystretch}{1}
\fontsize{9.6}{11.65}\selectfont
\arrayrulecolor{brandrule}
\newcommand{\tierband}[3]{%
  \rowcolor{brandlight}[0pt][0pt]%
  \multicolumn{4}{@{}p{\textwidth}@{}}{%
    \hspace{4pt}\rule[-5.5pt]{0pt}{17.5pt}\color{branddark}%
    \textbf{#1}\enspace #2\hfill{\fontsize{8.6}{10}\selectfont #3}\hspace{4pt}\mbox{}}\\\noalign{\vskip 5pt}}
\newcommand{\levelname}[2]{%
  \leavevmode{\color{brandprimary}\fontsize{10.5}{11.65}\selectfont\bfseries #1}\newline\textbf{#2}}
\newcommand{\tradeoff}[2]{%
  \hangindent=1.05em\noindent\makebox[1.05em][l]{\color{brandprimary}$+$}#1\par
  \vspace{1.8pt}\hangindent=1.05em\noindent\makebox[1.05em][l]{\color{brandgray}$-$}#2}
\newcommand{\works}[1]{%
  {\color{brandgray}\fontsize{8.8}{10}\selectfont\itshape Works} &
  \multicolumn{3}{>{\raggedright\arraybackslash}p{\dimexpr\textwidth-67pt\relax}@{}}{%
    \fontsize{8.8}{10.5}\selectfont\color{brandgray}#1}\\\noalign{\vskip 5pt}}
\newcommand{\work}[2]{\mbox{#1~\cite{#2}}}
\newcommand{\worksep}{\enspace\textperiodcentered\enspace}
\begin{tabular}{@{}>{\raggedright\arraybackslash}p{57pt}%
  >{\raggedright\arraybackslash}p{107pt}%
  >{\raggedright\arraybackslash}p{144pt}%
  >{\raggedright\arraybackslash}p{\dimexpr\textwidth-338pt\relax}@{}}
\arrayrulecolor{branddark}\toprule
\textbf{Level} & \textbf{Cross-tier signal} & \textbf{Harness role ($\mathcal H_\phi$)} & \textbf{Key trade-off}\\
\arrayrulecolor{brandrule}\midrule
\tierband{User $\rightarrow$ S2}{Goal specification and reasoning with LLMs and VLMs}{Event-driven, $\sim$0.1--1\,Hz}
\levelname{L6}{Task goal} &
A goal $g$ in natural language or a logical formula &
Resolve ambiguity, identify target objects, and define subgoals &
\tradeoff{Flexible goal specification}{Lower tiers must resolve physical details}\\[1pt]
\works{\work{KnowNo}{ren2023knowno}\worksep
  \work{Lang2LTL}{liu2023lang2ltl}\worksep
  \work{TidyBot}{wu2023tidybot}}
\tierband{S2 $\rightarrow$ S1}{Delegation to code, skills, policies, and motion solvers}{Event-driven, $\sim$0.1--5\,Hz}
\levelname{L5}{Task plan} &
Skill sequences, PDDL problem specifications, or orchestration scripts\textsuperscript{a} &
Run symbolic planners, sandbox control flow, track plan state, and verify each step &
\tradeoff{Long-horizon branching with fewer S2 calls}{Depends on the available APIs and admission rules}\\[1pt]
\works{\work{Inner Monologue}{huang2022inner}\worksep
  \work{LLM+P}{liu2023llmp}\worksep
  \work{Code as Policies}{liang2023code}\worksep
  \work{ProgPrompt}{singh2023progprompt}\worksep
  \work{HexaShell}{gao2026hexashell}}
\hline\noalign{\vskip 5pt}
\levelname{L4}{Skill} &
Parameterized skills or VLA and WAM policies exposed as tools &
Check affordances and enforce typed contracts before, during, and after execution. Manage timeouts, cancellation, guidance, and feedback &
\tradeoff{Compact interface with explicit checks for weaker planners}{A fixed skill set can limit stronger planners}\\[1pt]
\works{\work{SayCan}{ahn2022saycan}\worksep
  \work{SkiROS2}{mayr2023skiros2}\worksep
  \work{Harness VLA}{zhang2026harnessvla}\worksep
  \work{VLAs-as-Tools}{lei2026vlastools}\worksep
  \work{AR-WAM}{jiang2026arwam}\newline
  \work{InteractVLA}{zhao2026interactvla}\worksep
  \work{uni-robot-agent}{yuan2026unirobot}\worksep
  \work{RegenHarness}{wang2026regenharness}\worksep
  \work{DynaHarness}{deng2026dynaharness}}
\hline\noalign{\vskip 5pt}
\levelname{L3}{Motion and geometry} &
Keyposes, splines, DMPs, 3D cost fields, or keypoint constraints &
Plan and optimize trajectories for S0, checking for collisions &
\tradeoff{Delegates dense path generation and aids transfer}{Requires accurate estimates of 3D geometry}\\[1pt]
\works{\work{PerAct}{shridhar2023peract}\worksep
  \work{DMP}{ijspeert2013dmp}\worksep
  \work{cuRobo}{sundaralingam2023curobo}\worksep
  \work{VoxPoser}{huang2023voxposer}\worksep
  \work{ReKep}{huang2024rekep}}
\tierband{S1 or direct S2 $\rightarrow$ S0}{Local policies ($\sim$5--50\,Hz) or direct S2 ($<$1\,Hz)}{S0 tracking, $\sim$50\,Hz--1\,kHz}
\levelname{L2}{Control target} &
Joint targets ($q$, $\Delta q$), end-effector targets, gripper commands, or stiffness values &
Decode and denormalize actions, align frames, blend chunks, apply IK or task-space control, and supply kinematic priors to S2 &
\tradeoff{Precise contact control via VLAs or zero-shot control via S2}{Embodiment coupling for VLAs, or latency, cost, and drift for direct S2}\\[1pt]
\works{\work{ACT}{zhao2023act}\worksep
  \work{Comp-ACT}{kamijo2024compact}\worksep
  \work{Diffusion Policy}{chi2024diffusion}\worksep
  \work{OpenVLA}{kim2024openvla}\worksep
  \work{$\pi_0$}{black2024pi0}\newline
  \work{RTC}{black2025rtc}\worksep
  \work{EASG}{yi2026easg}\worksep
  \work{Know Your Body}{lou2026knowbody}}
\tierband{S0 $\rightarrow$ hardware}{Local servo control and physical limits}{$\sim$1\,kHz and above}
\levelname{L1}{Actuation} &
Joint torques or motor currents per control cycle &
Enforce torque, current, and thermal limits. Provide impedance damping and emergency stops &
\tradeoff{High dynamic fidelity and kilohertz response}{Tightly coupled to the hardware}\\[1pt]
\works{\work{Operational Space Control}{khatib1987unified}\worksep
  \work{Impedance Control}{hogan1985impedance}\worksep
  \work{ROS~2 (\texttt{ros2\_control})}{macenski2022ros2}\worksep
  \work{XBot2}{laurenzi2023xbot2}}
\arrayrulecolor{branddark}\bottomrule
\end{tabular}
\arrayrulecolor{black}
\par\vspace{4pt}
{\raggedright\fontsize{8.6}{10.6}\selectfont
Rates are illustrative and vary by platform and workload. User requests and S2 calls are event-driven.\par
\textsuperscript{a}Code appears at L5 for its control flow. The exposed APIs determine which levels it spans from L2 to L5.\par
\vspace{2pt}
\textbf{Abbreviations.} API, application programming interface; DMP, dynamical movement primitive; IK, inverse kinematics;
LLM, large language model; PDDL, Planning Domain Definition Language; S0--S2, Systems~0--2;
VLA, vision-language-action; VLM, vision-language model; WAM, world-action model.\par}
\end{table}

\subsection{Action grounding mechanisms and execution contracts}

\leadtext{Three grounding pathways.}
Embodied harnesses translate L2--L5 model outputs and generated
programs $z_t$ into dispatched invocations $u_t$ and physical actions
through three main pathways:
(i)~direct control translation, in which L2 control targets are
converted into L1 actuation commands through S0 controllers, supporting
both learned visuomotor policies ($\text{S1} \rightarrow \text{S0}$)
and direct S2 control ($\text{S2} \rightarrow \text{S0}$);
(ii)~delegation to S1 executors, including structured analytical
solvers, symbolic skills, and learned VLA and WAM policies exposed
as callable L4 capabilities; and
(iii)~cross-tier programmatic composition within sandboxed code
runtimes.
Across these pathways, explicit \emph{execution contracts} specify
the protocol for each invocation, governing the physical semantics
of action parameters, admission checks, execution lifecycle
management, and the evidence returned upon execution.

At the L1--L2 control boundary, learned visuomotor policies and direct
S2 reasoning models interact differently with S0 controllers,
imposing distinct runtime requirements.
For visuomotor policies, the harness converts decoded outputs $z_t$
into embodiment-specific targets through de-normalization and
coordinate transformation, applying inverse kinematics,
operational-space control, and actuator limits as appropriate.
For smooth execution, ACT employs temporal ensembling over
overlapping action predictions~\cite{zhao2023act}, while RTC
asynchronously generates subsequent action chunks through inpainting
conditioned on committed actions~\cite{black2025rtc}.
System~0.5~\cite{yun2026system0508624} corrects individual commands
to track the nominal execution of frozen VLA action chunks.
In simulated hand reorientation, Sys0.5~\cite{yang2026sys05}
uses proprioceptive feedback to adjust delayed joint targets
from a PPO surrogate.
By contrast, direct S2 control prompts general-purpose VLMs or LLMs
to generate sparse numerical L2 targets, bypassing S1 skills and
learned visuomotor policies.
Without explicit embodiment grounding, these targets may conflict
with robot coordinate conventions and kinematics.
Inference rates substantially below S0 control frequencies limit
task-level corrections, allowing errors to accumulate between
queries despite active low-level feedback
control~\cite{lan2026envisioning,yang2026astranomy}.
Direct S2 harnesses mitigate these limitations by combining embodiment
grounding, such as visual action-frame projections in
EASG~\cite{yi2026easg} and explicit kinematic priors in
Know Your Body~\cite{lou2026knowbody}, with structured closed-loop
execution, as evaluated in Astranomy~\cite{yang2026astranomy}.

\leadtext{Delegating to structured executors.}
Structured S1 executors decouple dense trajectory generation,
symbolic planning, and physical feasibility checks from slow S2
inference. At L3, motion harnesses pass sparse spatial targets to
parallel motion planners such as cuRobo~\cite{sundaralingam2023curobo}
for collision-free motion generation and trajectory optimization
within the robot's operational workspace,
or use model-generated 3D value maps~\cite{huang2023voxposer} and
relational keypoint constraints~\cite{huang2024rekep} to guide motion
planning and optimization. At L4--L5, classical planners, such as the
PDDL solver in LLM+P~\cite{liu2023llmp}, generate symbolic action
sequences from formal problem specifications, while symbolic or
affordance-gated skill libraries ground discrete capability calls
in the current physical state. SkiROS2~\cite{mayr2023skiros2} organizes
primitive and compound skills around a semantic world model, whereas
SayCan~\cite{ahn2022saycan} combines language-based scoring with
learned affordance functions to select skills that are likely to
succeed in the current state. Although structured executors can
constrain free-space motion and filter out infeasible invocations,
fixed analytical primitives remain limited during physical execution
in contact-rich manipulation, manipulation of deformable objects,
and tasks requiring fine-grained visual perception.

Beyond analytical primitives, recent harnesses expose learned VLAs
and WAMs as callable L4 skills with varying degrees of interface
accessibility and controllability, coupling S2 deliberation with
contact-rich manipulation capabilities.
At the black-box level, Harness VLA~\cite{zhang2026harnessvla} wraps
a frozen VLA as a retryable primitive alongside analytical skills.
Skill4Harness~\cite{song2026emergeharness} segments task demonstrations
into individual skills and exposes the resulting specialized VLA
experts as separate callable capabilities.
At the level of agent-native interfaces,
VLAs-as-Tools~\cite{lei2026vlastools} adapts VLAs through tool-aligned
post-training to accept structured invocations and report execution
progress, whereas AR-WAM~\cite{jiang2026arwam} replaces ambiguous
language conditioning with visual grounding prompts and atomic
operation tokens, enabling efficient action generation under
high-level agent control.
At the level of inference-time intervention,
InteractVLA~\cite{zhao2026interactvla} establishes a bidirectional
geometric interface with flow-based VLAs, providing end-effector
guidance during inference and returning generated action chunks
along with their camera-view reprojections for spatial error
diagnosis and refinement.
PreFlight~\cite{li2026preflight} guides action sampling using a
structured spatial reference. The host checks the guided action
chunk against execution constraints before executing a short
prefix of the selected chunk.
While these designs allow S2 to invoke learned policies, the
direction of invocation can also be reversed.
PICA~\cite{sun2026callastra} augments a frozen $\pi_{0.5}$ policy
with a lightweight CALL policy that uses internal VLA features
and execution history to identify potential failures and
selectively invoke GPT-6 Astra for recovery.

\leadtext{Executing generated code.}
Building on these control and delegation primitives, code-execution
harnesses provide an execution environment, often sandboxed, in which
generated programs can compose capabilities across L2--L5 between
successive S2 invocations during physical task
execution~\cite{liang2023code,wang2024codeact}.
PyRUA-Lean~\cite{si2026fewertokens} implements this approach through
a persistent Python runtime that exposes motion primitives,
segmentation functions, and visuomotor policies such as $\pi_{0.5}$
as callable methods, returning only explicitly requested frames
and state information to the planning model.
PyRUA-Coder~\cite{si2026pyruacoder} further exploits the expressivity
of executable code to represent spatial relations through coordinate
calculations, temporal dependencies through the sequencing of program
operations, and compositional logic through conditional branches
and loops in complex robotic tasks.

The design of the execution interface determines which operations
must be explicitly specified by the coding agent.
ManipISA~\cite{ye2026manipisa} associates geometric instructions
with execution constraints and return values, while
CARIO~\cite{jin2026cario} equips a general-purpose coding agent
with robot-specific tools for mobile manipulation.
In navigation, Nav-RUA~\cite{zhang2026navrua} defines task-specific
skills as declarative procedures that compose spatial tools
exposed through a shared Model Context Protocol (MCP)~\cite{anthropic2024mcp} server.

Recent harnesses address the fragility and runtime cost of code
generation through three complementary approaches.
HexaShell~\cite{gao2026hexashell} limits the exposed API surface
to a compact set of 14 tools for motion, perception, and state access.
Ge et al.~\cite{ge2026makecode} separate tool development from online
execution: a programming agent constructs reusable robot tools,
while an execution agent selects and parameterizes these tools
for the task at hand based on current observations.
Compile Once, Run Cheap~\cite{bai2026compile} generates and validates
reusable skills offline, allowing successfully compiled skills to
be executed at deployment without repeated inference from frontier
models.

\leadtext{Execution contracts.}
Across all three pathways, execution contracts govern the translation
of model outputs $z_t$ into executable capability invocations $u_t$.
Unlike stateless software tool calls, physical invocations take time
to complete, depend on calibrated coordinate frames and consistent
physical units, cannot always be stopped immediately due to inertia
and contact dynamics, and require physical evidence beyond execution
status codes.
At the interface declaration level, harnesses standardize parameter
schemas, reference frames, physical units, and feedback formats,
as exemplified by uni-robot-agent~\cite{yuan2026unirobot}.
These requirements are complemented by structured invocation
interfaces in adapted policy tools~\cite{lei2026vlastools} and
compact APIs with well-defined scopes in programmatic
runtimes~\cite{gao2026hexashell,ge2026makecode,zhang2026lento}.
Together, these interface requirements motivate the cross-backend
semantic alignment discussed in Section~3.4.
Along the continuous L1--L2 control boundary, execution contracts
govern streams of control commands, specifying action-frame
conventions and parameterization~\cite{yi2026easg}, as well as
action-chunk timing and temporal coordination~\cite{zhao2023act,black2025rtc}.

For callable solvers, skills, wrapped policies, and code APIs,
execution contracts further govern invocation admission,
lifecycle management, and the evidence returned to the caller.
ANCHOR~\cite{tharmasanthiran2026anchor} updates task state based
on the verified outcomes of typed primitives.
In Genie Master-Harness~\cite{song2026geniemaster}, a bidirectional
protocol conveys guidance to the policy and returns physical
feedback to the agent.
Admission and invariant checks assess physical feasibility before
and during execution, ranging from learned affordance gating
in SayCan~\cite{ahn2022saycan} to explicit preconditions,
runtime hold conditions, and postconditions in
SkiROS2~\cite{mayr2023skiros2}.
Because physical actions may execute asynchronously and require
safe preemption, execution contracts must specify timeouts,
cancellation behavior, and the conditions for resource reassignment.
RegenHarness~\cite{wang2026regenharness} emphasizes the need to
confirm that execution has stopped or reached a safe holding state
before reassigning physical resources, while
DynaHarness~\cite{deng2026dynaharness} subjects robot-facing commands
to grounding, admission, runtime monitoring, and outcome verification.
Finally, to close the feedback loop from physical execution to
deliberation, execution contracts standardize the evidence returned
to the calling component.
Such evidence includes progress
reports~\cite{lei2026vlastools,pieri2026plami}, trajectory feedback
reprojected into camera views~\cite{zhao2026interactvla},
selectively returned state snapshots~\cite{si2026fewertokens},
and auditable invocation records containing verification
evidence~\cite{wang2026regenharness,deng2026dynaharness}.

Taken together, empirical studies of these grounding pathways and
execution contracts highlight two principles for downward interface
design.
First, the choice of interface abstraction involves an
\emph{abstraction--capability trade-off}.
EmbodiedSkillBench~\cite{han2026embodiedskillbench} shows that
restricting agents to a fixed skill library can improve the
performance of weaker planners and reduce token consumption,
while limiting the performance of stronger agents such as
GPT-6 Astra compared with native control.
This trade-off motivates more flexible intermediate interfaces,
such as programmatic composition and steerable VLA tools.
Second, interface design and runtime protocols can substantially
influence system performance even when model weights remain fixed.
Variations in action representation, API granularity, and
invocation protocols can considerably affect task success and
inference cost~\cite{zhang2026unexpected,fu2026capx,si2026fewertokens}.
Changing only the surrounding coding harness can also lead to
statistically significant differences in task success for some
frontier models~\cite{wang2026embodiedfirst}.

\subsection{Perception grounding and observation contracts}

Downward action grounding and execution contracts depend on accurate physical state, yet raw
sensor streams rarely expose the metric geometry, viewpoint conventions, or contact cues required
for control: general-purpose VLMs struggle with 3D spatial relations, and even trained VLAs can
let instruction or positional shortcuts override visual localization~\cite{zhang2026seeing}.
Upward perception grounding addresses this gap across three distinct components: (i)~upfront
observation preprocessing, where standing perception, kinematic, and contact pipelines enrich
$o_t$ before inference across 2D overlays, 3D geometry, and non-visual channels; (ii)~on-demand
perception tools, which expose specialized S1 modules for optional, model-triggered queries
during deliberation; and (iii)~pre-specified observation contracts governing fidelity alignment
and reliability metadata across both channels.

\leadtext{Observation preprocessing.}
Before each decision, the harness converts raw sensor streams into structured observations
$o_t$ for downstream reasoning and action generation using three complementary
sources of information.
The lightest approach relies on 2D image-plane overlays: PIVOT~\cite{nasiriany2024pivot} and
MOKA~\cite{fang2024moka} mark candidate keypoints and waypoints to recast spatial regression as
selection. EASG~\cite{yi2026easg} projects action axes onto wrist images and uses depth to estimate
the metric distance to the nearest visible surface along the approach axis.
Brief orientation notes relate camera views to robot coordinate frames~\cite{lai2026toward}. Moving to 3D spatial
representations, RoboPoint~\cite{yuan2025robopoint} predicts 2D affordance points that are
subsequently projected into 3D using depth information, and
AnyGrasp~\cite{fang2023anygrasp} estimates 3D grasp poses from depth or point-cloud inputs. Yet
even exact object poses mainly eliminate coarse localization errors and offer limited gains in
tight-tolerance contact tasks~\cite{wang2026embodiedfirst}. Non-visual channels close two
remaining blind spots: Know Your Body~\cite{lou2026knowbody} projects joint kinematics into a
self-geometry representation exposing reachability bounds, while tactile and force interfaces keep
high-frequency load regulation inside local reactive or compliant loops~\cite{xue2025rdp}.
Contact Harness~\cite{shan2026contactharness} uses reusable textual skills to guide VLM-based
contact-state assessment from visual, force, and tactile feedback, while compliant execution
regulates contact motions through real-time force feedback.
ToaSt~\cite{youm2026toast} makes contact state available both to a language model and to
executable code during execution by converting tactile images into a compact physical representation.
For mobile manipulation, MobileRUA~\cite{song2026mobilerua} overlays each arm's reachable region
on the head-camera view to guide the choice of stance and arm.

\leadtext{On-demand perception and active sensing.}
The harness can expose specialized S1 perception modules as tools that $\pi_\theta$ calls to
resolve visual or geometric ambiguity~\cite{lan2026envisioning}. Such toolsets span detection,
segmentation, tracking, depth, and 6D pose
estimation~\cite{liu2024groundingdino,ravi2025sam2,karaev2025cotracker3,yang2024depthanythingv2,wen2024foundationpose},
alongside geometric calculators such as TIGeR~\cite{han2026tiger}. Partitioning perception
between standing upfront preprocessing and optional tool invocation introduces a push--pull
trade-off: pushing detections before plan or code synthesis avoids brittle pixel heuristics at
the cost of standing context overhead~\cite{lai2026toward}, whereas pulling perception tools or
expanding task-relevant 3D scene-graph subgraphs on demand---as in
SayPlan~\cite{rana2023sayplan}---focuses compute and context on task-critical regions at the
expense of extra inference round-trips.
The agent can also change the view itself. AffordHarness~\cite{yang2026affordharness} seeks
additional views of ambiguous affordance candidates, while ViewLA~\cite{jang2026viewla} moves the
camera closer to the training viewpoint of a frozen manipulation policy.

\leadtext{Observation fidelity and reliability.}
Pre-specified across both upfront and on-demand channels, explicit \emph{observation contracts}
define what perceptual information a harness delivers to $\pi_\theta$ and when that information
can be trusted, addressing two core requirements. First, the required observation fidelity
depends on the downstream action tier: open-loop analytic primitives rely on calibrated depth and
explicit object detections, whereas closed-loop RGB visuomotor policies tolerate modest
calibration offsets~\cite{lai2026toward}. Second, because sensor estimates degrade under noise,
occlusion, and latency, observation contracts associate $o_t$ with reliability metadata---such as
capture time, reference frames, and calibration in conceptual
specifications~\cite{lan2026envisioning}, or freshness, confidence, and epoch timestamps in
runtime harnesses~\cite{wang2026regenharness,deng2026dynaharness}---to guard against stale or
unverified state. In simulation, Bayesian-RUA~\cite{wu2026bayesianrua} pairs depth calibration
with posterior failure tracking to trigger active verification under degraded sensing.

\subsection{Embodiment abstraction and sim--real backend interfaces}

\leadtext{Portability depends on shared semantics.}
Beneath the model-facing action and perception contracts (Sections~3.1--3.3), many embodied harnesses
seek a unified \emph{narrow-waist} backend interface so that the same upper-layer policy and
grounding stack can run portably across both heterogeneous robot embodiments and simulated versus
physical backends. To avoid absorbing platform variation into $\pi_\theta$'s weights or ad-hoc
per-robot glue, this backend layer standardizes kinematic reference frames, joint and end-effector
parameterizations, action normalization, and driver lifecycles behind a uniform state-and-command
boundary. Existing systems realize this portability at two stack boundaries. At the task and policy
layer, MagicSim~\cite{lu2026magicsim} declaratively separates environment assets, task interfaces,
and drivers, while EVA-Client~\cite{yang2026evaclient} routes a single policy client across
simulation, preview validation, and physical hardware. At the control-stack boundary,
ROS~2~\cite{macenski2022ros2} and bridges such as
MujocoROS2Control~\cite{danzglock2025mujocoros2control} attach identical \texttt{ros2\_control}
stacks to simulated and real robots. Unlike software tool protocols such as
MCP~\cite{anthropic2024mcp}, however, physical backend abstraction leaks
downward—hiding hardware details more readily at L3--L5 while remaining coupled to body geometry and
compliance at L1--L2 (Sections~3.2--3.3). Interface audits in vla-eval~\cite{choi2026vlaeval} show that
mismatches in proprioceptive state sources, rotation representations,
or relative versus absolute actions can disrupt execution even when
driver APIs share the same syntax.

Two further differences affect sim--real transfer.
First, observability and reversibility differ markedly: simulators
provide privileged ground-truth state, kinematic shortcuts, and lossless
rollbacks with no physical counterpart.
Ablations in Embodied First Exam~\cite{wang2026embodiedfirst} show that
privileged pose queries or unlimited resets inflate apparent capability.
Platforms such as ManiSkill3~\cite{tao2025maniskill3} address such leakage
through configurable observation modes that exclude privileged state.
Second, execution clocks diverge: step-locked simulators pause world
dynamics during $\pi_\theta$ inference, masking latency and observation
staleness, whereas physical hardware evolves continuously in wall-clock
time.
ActiveBench~\cite{kuang2026activebench} captures this distinction in
simulated active reconstruction by advancing the world, sensors, and
drone on a shared clock during planner computation.
RoboClock~\cite{zhao2026roboclock} and RT-Safe~\cite{xu2026rtsafe} show
that realistic inference delays under non-pausing dynamics degrade
timely completion and increase collision risk.

\leadtext{Identical interfaces can mask behavioral differences.}
Unmodeled actuator dynamics, contact physics, visual domain shifts,
and hardware wear can change how a robot responds to the same command.
Such differences can compromise action feasibility and execution
reliability even with unchanged grounding logic.
RoboColiseum~\cite{yin2026robocoliseum} calibrates simulated dynamics
by replaying recorded commands. Its architecture separates rendering
from the composable physics solvers used to simulate rigid and
deformable bodies. Calibrating how the simulator responds to a given
command complements the cross-embodiment benchmarking discussed in
Sections~6 and~7.

\begin{figure}[H]
  \centering
  \includegraphics[width=\linewidth]{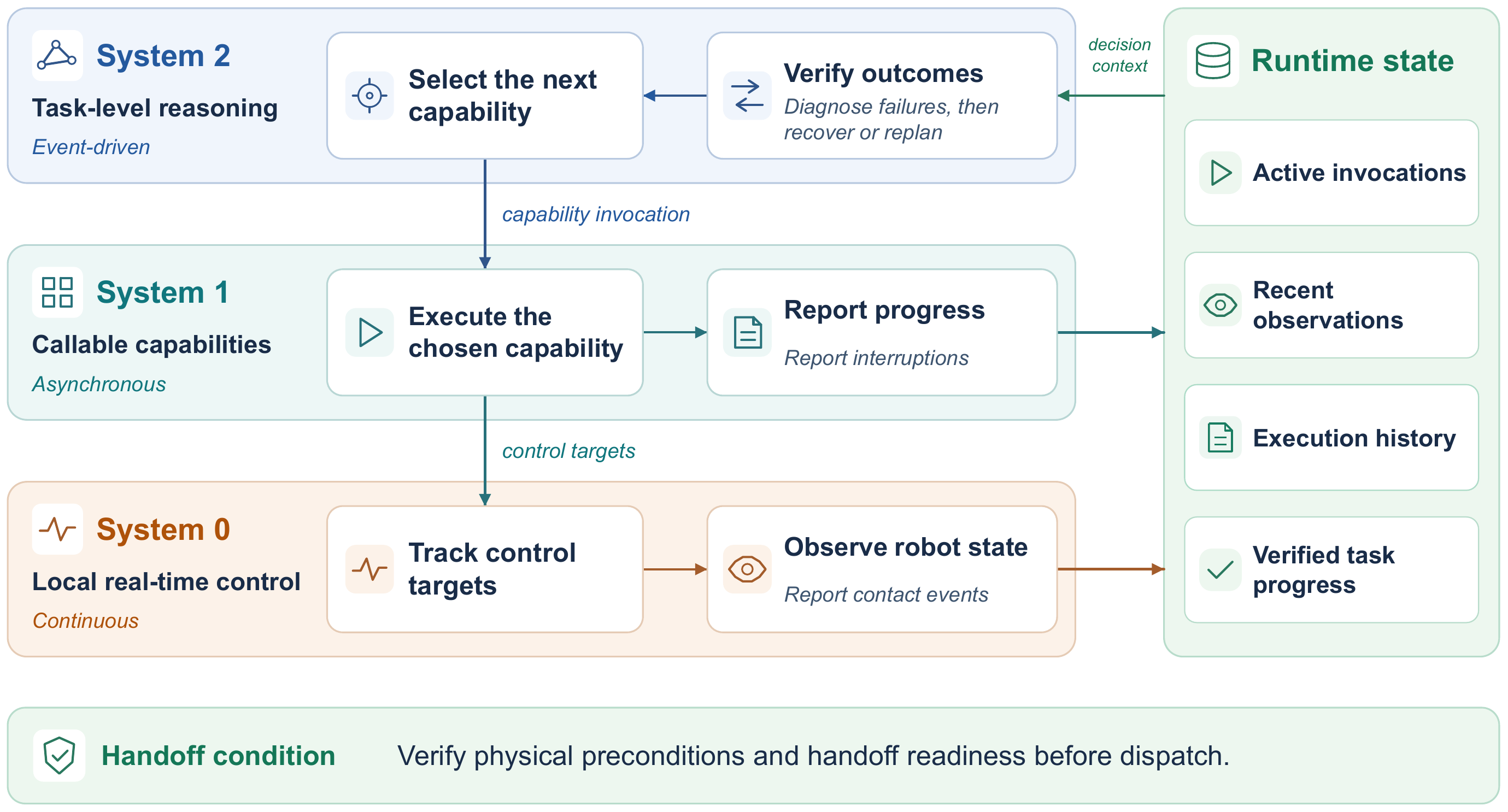}
  \caption{
\textbf{Runtime orchestration and task continuity.}
The harness coordinates task-level reasoning, asynchronous capability
execution, and continuous local control across different timescales.
Runtime state integrates observations, execution feedback, and verified
task progress to support capability scheduling, outcome verification,
failure diagnosis and recovery, and coherent task progression under
changing physical conditions.
}
  \label{fig:orchestration}
\end{figure}

\section{RUNTIME ORCHESTRATION AND TASK CONTINUITY}

Section~3 examined how action and observation contracts support context
construction by \(\mathcal{H}_\phi^{\mathrm{ctx}}\) and capability dispatch
by \(\mathcal{H}_\phi^{\mathrm{dispatch}}\), grounding individual invocations
in the current physical state of the robot and its environment. However,
grounding individual actions does not guarantee coherent progression
throughout a task. As execution unfolds, ongoing actions and environmental
changes may invalidate previously established task conditions, while newly
acquired observations and execution feedback may revise the harness's
assessment of whether these conditions still hold. Following the
formulation in Section~2.1, the harness integrates this evidence into
its evolving runtime state:

\[
h_{t+1} =
\mathcal{H}_\phi^{\mathrm{update}}
(g,h_t,u_t,o_{t+1},f_{t+1}).
\]

Bridging the continuous interaction gap therefore requires the harness
to maintain an up-to-date understanding of task progress and coordinate
subsequent execution accordingly. In Figure~\ref{fig:orchestration}, a contact event
reported by System~0 can change how System~2 interprets a progress report from System~1.
The harness records both signals so that the next decision reflects the current
physical state.

This section examines four complementary
runtime mechanisms: \textbf{state and context organization}, which
maintains task-relevant evidence and constructs decision contexts
throughout the execution process;
\textbf{scheduling and coordination}, which manages active and pending
capability invocations across different timescales;
\textbf{execution monitoring and outcome verification}, which detects
execution deviations and assesses whether intended physical effects
have been achieved; and \textbf{failure diagnosis and recovery}, which
determines the scope of execution failures based on the available
execution evidence and restores the conditions required for task
progression or revises the remaining plan.

\subsection{Runtime state and context organization}

\leadtext{Building runtime state and decision context.}
Section~3.3 describes how perception pipelines produce calibrated observations $o_t$. Across
successive steps, the harness must decide what to retain in the runtime state $h_t$ and what to
include in the decision context $c_t$.
In manipulation and
mobile manipulation systems, visual observations typically combine
complementary camera viewpoints that serve distinct purposes: fixed
third-person or overhead cameras provide a global reference for the
workspace and facilitate object re-localization following occlusion;
head-mounted or egocentric cameras support navigation and active visual
exploration; and wrist-mounted cameras provide close-range observations
for fine-grained alignment and contact assessment while mitigating
arm-induced occlusion~\cite{zhao2023act,black2024pi0,yi2026easg}.
With calibrated camera intrinsics, time-varying camera-to-base or
camera-to-world extrinsics, and available depth information or
reconstructed geometry, the harness can relate multi-view observations
and historical keyframes within a common 3D reference frame as the robot
moves. Because visual observations alone provide limited information
about robot configuration, the harness can track joint positions,
end-effector poses, and gripper aperture. IMPRINT~\cite{wu2026imprint}
retains proprioceptive history alongside visual observations and actions.
To assess whether an object is securely held, the harness can also
draw on force or tactile feedback. Contact Harness~\cite{shan2026contactharness}
combines visual and contact cues to assess contact states and uses
real-time force feedback to regulate motion during contact.
Beyond these sensory channels, long-horizon systems may further augment
$h_t$ with structured task progress, historical execution evidence,
and latent environmental properties revealed through physical
interaction, such as whether a drawer is locked or a container is
occupied~\cite{banwasi2026messymem}.

Within $h_t$, task and scene representations serve complementary roles:
task representations specify the conditions required for task progression,
whereas scene representations provide evidence for determining whether
these conditions remain satisfied.
ContextFlow~\cite{guo2026contextflow} associates active subtasks with
execution progress and supporting evidence, allowing verified outcomes
to serve as explicit preconditions for subsequent actions. Similarly,
ProgPrompt~\cite{singh2023progprompt} incorporates environmental assertions
and expected physical effects into executable task plans.
On the spatial side, incremental scene representations track changes
in object locations and spatial relations over
time~\cite{hughes2022hydra,wu2021scenegraphfusion,long2026graphgit}.
ADM-Planner~\cite{xiao2026admplanner} distinguishes relatively stable
workspace knowledge from dynamic object states, while queryable spatial
maps and open-vocabulary scene graphs organize objects and their
relations at a level of abstraction suitable for task
reasoning~\cite{huang2023vlmaps,jatavallabhula2023conceptfusion,gu2023conceptgraphs,maggio2024clio}.
SMART~\cite{zhang2026smart} maintains an object--region graph and selects new viewpoints to
resolve uncertainty about objects.
Building on hierarchical scene representations,
SayPlan~\cite{rana2023sayplan} dynamically expands and collapses
task-relevant subgraphs and uses a scene-graph simulator to
check whether the steps in a candidate plan are feasible.

\leadtext{Evidence can become stale.}
In a changing, partially observable scene, the harness must
reassess whether previously verified conditions remain valid.
Building on the observation reliability metadata discussed in
Section~3.3~\cite{lan2026envisioning,wang2026regenharness,deng2026dynaharness},
the harness can retain the last observed pose of an occluded
object and its timestamp. Confidence in the stored pose may
decay faster for an object on a moving belt than for one fixed
to a workbench, while conflicting observations may invalidate
recorded geometry~\cite{sun2026unistereox}.
Beyond observation freshness, execution evidence must remain
relevant to the active task and subsequent decisions.
VENOM~\cite{guan2026venom} archives delayed callbacks from
canceled tasks without allowing them to modify the active
runtime state. In vision-and-language navigation,
TRACE-J~\cite{lu2026tracej} links subtask completion judgments
to supporting evidence and task dependencies, allowing incorrect
judgments to be revised and dependent subtasks to be reassessed.
Maintaining coherent runtime state therefore requires tracking
both evidence validity and task dependencies, enabling selective
re-verification of affected conditions while preserving unrelated
task progress.

\leadtext{Selecting and retrieving execution history.}
When the current scene state is insufficient to explain an execution
deviation or recover information from earlier observations, the harness
can draw on historical evidence while keeping $c_t$ within the model's
input budget. The harness must decide what to record, when to collect evidence,
and how much history to retrieve for each decision.
Emerge-ICL~\cite{chen2026emergeicl} distinguishes proposed actions from those actually executed after agent review. RoboMemo~\cite{tian2026robomemo} uses predicted transitions to decide when to collect
visual evidence.
DrillMem~\cite{zhang2026drillmem} assigns a separate module to inspect successive levels of memory
and pass selected evidence to the planner.

HELM~\cite{zeng2026helm} indexes keyframes in episodic
memory and retrieves subtask-relevant observations when evaluating
candidate actions, while navigation systems similarly organize
historical observations by time, location, or object
instance~\cite{anwar2025remembr,chang2024goat}.
To limit context overhead, task-level approaches such as
REFLECT~\cite{liu2023reflect} summarize multisensory execution records
at multiple levels of detail to support failure localization.
At the policy level, other approaches compress visual history into
compact memory tokens or reduce redundancy across frames by exploiting
static scene information~\cite{wang2026nativemem,qiu2026sdvla}.
Selective retention and learned memory representations offer
complementary mechanisms for balancing memory efficiency and information
fidelity during execution:
Divide-and-Remember~\cite{yu2026divideandremember} recursively
selects action-relevant tokens from execution history, whereas
IMPRINT~\cite{wu2026imprint} incrementally encodes past observations,
actions, and proprioceptive information into a latent memory.
In AMiND~\cite{wang2026mind}, a reasoning agent selects which past observations enter the action
expert's key--value cache and when to update it.
Although compact representations can reduce context and inference costs,
fine-grained, retrievable execution records remain valuable for examining
how and why task conditions have changed, particularly when diagnosing
failures or reassessing previously verified task conditions.
The central challenge for runtime context organization is therefore
to balance the preservation of historical evidence against the cost
of incorporating it into subsequent decisions.
While this subsection focuses on the use of historical information
to maintain continuity within an ongoing task, Section~5 examines
how execution experience can be retained and reused across episodes.

\begin{figure}[H]
  \centering
  \includegraphics[width=\linewidth]{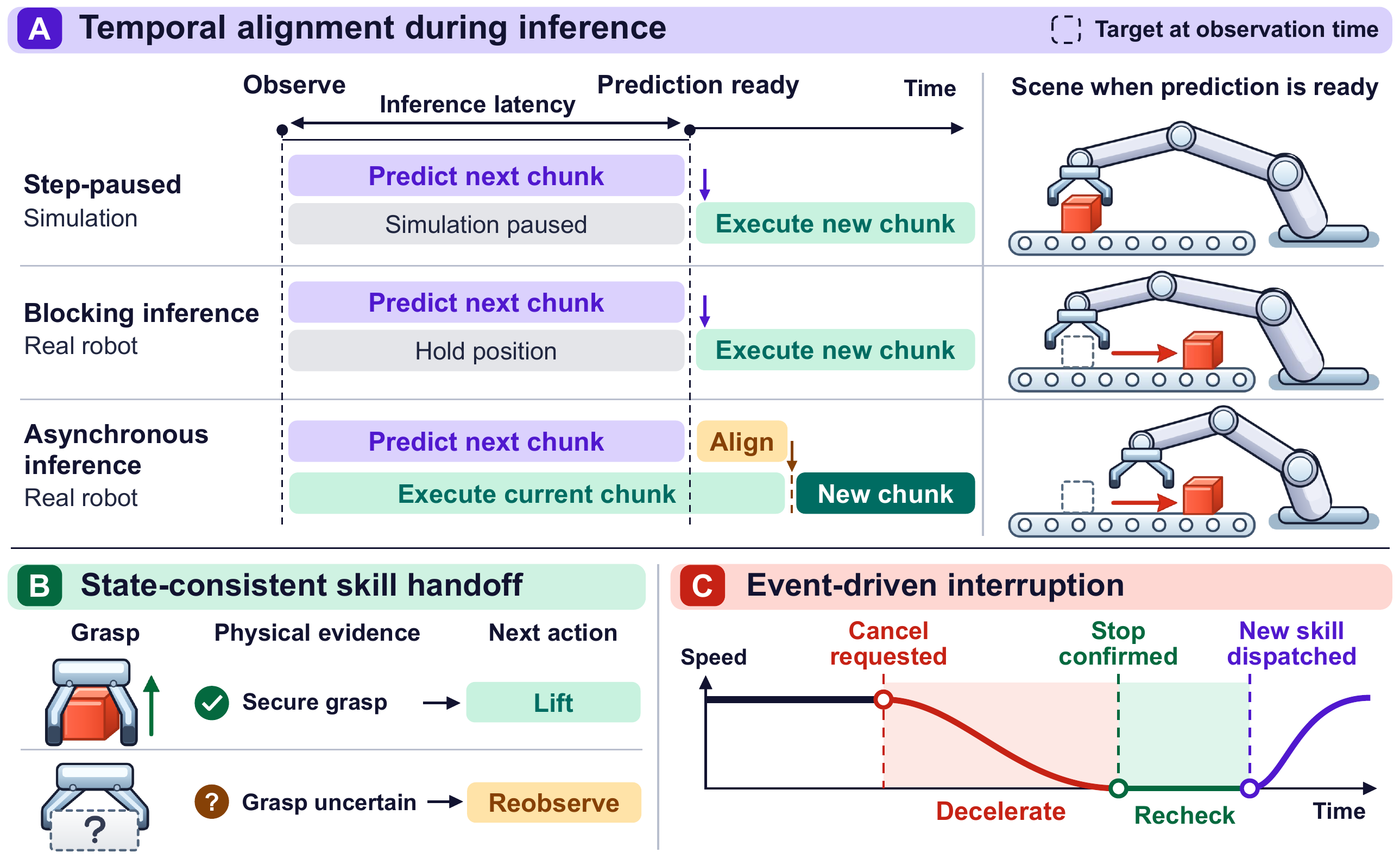}
  \caption{\textbf{Scheduling and coordination during physical execution.} \textbf{(A)}
  Step-paused simulation freezes the scene during inference. On hardware, the scene
  can change while the robot holds position or executes the current chunk.
  \textbf{(B)} An uncertain grasp calls for another observation before lifting.
  \textbf{(C)} The controller decelerates and confirms a stop before the harness
  rechecks conditions and dispatches a new skill.}
  \label{fig:scheduling}
\end{figure}

\subsection{Scheduling and coordination}

High-level planners, perception modules, and low-level controllers often
operate concurrently at different timescales. The harness coordinates when
these components execute, which state information informs their operation,
and how control is transferred between them. In the hierarchical
configuration evaluated with \(\pi_0\)~\cite{black2024pi0}, a high-level vision-language
model decomposes tasks into language-specified subtasks, which the
low-level policy executes. OK-Robot~\cite{liu2024okrobot} illustrates a modular
alternative, integrating object localization, navigation, and grasping
capabilities for mobile manipulation. Despite their
architectural differences, both systems require coordination among components
with distinct functional responsibilities and temporal requirements.
SageVLA-D0~\cite{zhu2026sagevlad0} runs a task planner and a high-frequency interaction expert at
different rates, while ReSOAR~\cite{stiefel2026resoar} delegates fast responses to local reflexes.
When computation spans devices, APXInf-RACE~\cite{li2026apxinfrace} routes requests between local
and cloud models and reduces the arguments and return fields transmitted through the tool
interface.

Figure~\ref{fig:scheduling} illustrates three scheduling decisions. The harness must align
a predicted action with a target that moved during inference, determine whether a grasp
is secure enough to lift the object, and confirm that a canceled motion has stopped
before dispatching a conflicting skill.

\leadtext{Balancing timely updates with smooth motion.}
For continuous action streams, the harness must decide when to generate new predictions and how
to integrate them into the motion already underway.
ACT~\cite{zhao2023act} combines overlapping predictions for the same control
timestep through temporal ensembling, while Diffusion
Policy~\cite{chi2024diffusion} employs receding-horizon control to incorporate updated observations
as execution progresses. To reduce execution pauses
caused by inference latency, RTC~\cite{black2025rtc}, VLASH~\cite{tang2025vlash},
and FlashVLA~\cite{li2026flashvla} overlap action
generation with the execution of previously generated
chunks. However, because
the robot and its environment continue to evolve during inference, newly
generated action chunks may no longer align with the physical state at
the time of execution. Addressing this issue involves both inference
scheduling and trajectory integration. Kairos~\cite{dai2026kairos} adapts the execution horizon
to balance observation freshness against inference
overhead, whereas VLA-RAIL~\cite{zhao2025vlarail} promotes motion continuity
by aligning incoming action chunks with the trajectory already being
executed.

To compensate for stale observations, LeapBot-CE~\cite{peng2026leapbotce} conditions actions on
current local inputs. WM4VLA~\cite{ji2026wm4vla} instead forecasts the observation expected at
execution time.
The choice of how much of a chunk to execute can also depend on the available evidence.
FIT~\cite{liu2026execution} uses inference delay and an empirical success curve measured under
synchronous execution, while WM-Horizon~\cite{shao2026wmhorizon} compares the attention densities
assigned to observed and imagined visual tokens.
Across these asynchronous designs, acting on new predictions as
soon as they arrive can disrupt ongoing motion. Comparative
evaluations of real-time action chunking measure the trade-off
between task success and motion smoothness in simulation and
on physical robots~\cite{hiraoka2026rtc}.

Temporal coordination extends beyond continuous action streams to
the scheduling of skills and their internal feedback
loops~\cite{yang2026loopvln}.
At the skill level, RA-RT~\cite{zhang2026rart40946} allows the
planner to commit to a subsequent skill, wait for an updated
observation, or respond to an intermediate execution report while
the current skill remains active.
MIRA~\cite{dai2026mira} supports such coordination by predicting
subgoal progress alongside actions to inform higher-level decisions,
while SpecRUA~\cite{qian2026specrua} prepares follow-up queries during
motion without waiting for the current skill to finish and resolves
observation-dependent arguments once the action succeeds and a fresh
observation becomes available.
Temporal coordination is equally relevant within individual skills,
where sensory and control processes may operate at different
frequencies.
Reactive Diffusion Policy~\cite{xue2025rdp}, for example, combines
relatively low-frequency action generation with higher-frequency
closed-loop tactile control, allowing the robot to adjust its
motion as contact conditions change during manipulation.

\leadtext{Coordinating handoffs across skills and agents.}
At each handoff, the physical state left by one capability must satisfy the entry conditions of
the next.
Section~3.2 examined affordance-based skill
selection~\cite{ahn2022saycan}, callable VLA
interfaces~\cite{zhao2026interactvla,lei2026vlastools}, and skill
specifications with explicit preconditions, hold conditions, and
postconditions~\cite{mayr2023skiros2}. At runtime, the harness can combine
these specifications with current physical evidence to determine whether
the next capability is ready for execution~\cite{bao2026atomharness,rao2026scar}.
The required evidence depends on the transition. A manipulation system~\cite{xu2026handoffs}
checks visually that a grasped object has cleared its support before transport.
NavRelay~\cite{zhou2026navrelay} checks progress against the current navigation stage before
advancing to the next.
BATON~\cite{xu2026baton} records entry conditions
at subtask boundaries and adjusts the physical scene when necessary before
initiating the next subtask. RoboHarness~\cite{huang2026roboharness} uses
capability-aware routing to select among heterogeneous policies and
leverages execution memory to mitigate distribution mismatches at policy
handoffs.

One approach~\cite{han2026capability} trains a scorer on post-arrival grasp outcomes to rank
candidate handoff poses before execution.
On a simulated egg-holder task, HandoffSelect~\cite{hu2026handoffselect} uses world-model previews
to compare candidate skills.
In multi-agent settings, coordination requirements extend beyond sequential capability invocation
to include task allocation, shared workspace constraints, and temporal
dependencies among agents. AutoRT~\cite{ahn2024autort} illustrates fleet-level
orchestration, while PARTNR~\cite{chang2025partnr} evaluates collaboration
under spatial, temporal, and capability
constraints. IndoorR2X~\cite{yang2026indoorr2x} further demonstrates how
observations from robots and fixed devices can be integrated into a shared
semantic state to support online multi-robot
planning.
FleetAlign~\cite{jeong2026fleetalign} examines how physical discrepancies can accumulate across
handovers even when each local handoff appears complete.

\leadtext{Intervention and safe control transfer.}
In addition to coordinating nominal execution, the harness must respond
to events that render an ongoing invocation unsafe or inconsistent with
the current task objective. Human interventions may take the form of
spoken corrections~\cite{shi2024yell,bai2026linkagent} or direct physical guidance during
motion~\cite{zhang2024physicalcorrection}, while environmental changes may
invalidate the safety assumptions underlying previously dispatched actions,
as illustrated by the simulated navigation scenarios in
RT-Safe~\cite{xu2026rtsafe}.
An augmented-reality interface~\cite{fang2026arisear} also permits earlier intervention by letting
the operator preview and edit the proposed trajectory before motion begins.
Unlike purely computational operations,
physical execution cannot necessarily be terminated immediately upon
receiving a cancellation request. Issuing a cancellation request and
confirming that execution has ceased therefore constitute distinct runtime
events. Before dispatching a conflicting invocation, the harness must
establish that the preceding execution has safely terminated or that the
robot has reached a state suitable for control
handoff~\cite{wang2026regenharness}. At the control level, runtime
assurance mechanisms such as SOTER~\cite{desai2019soter} support the transfer of control to a
safety controller in response to emerging safety risks.
At the task level, updated physical evidence can inform capability
substitution or replanning during ongoing execution, as exemplified
by DynaHarness~\cite{deng2026dynaharness}. FlashRUA~\cite{yao2026flashrua} further illustrates
the decoupling of visual stopping decisions from motion generation,
including through a single-action component study on
LIBERO-Spatial.

Across these mechanisms, scheduling decisions depend not only on the timing
of computation and execution but also on evidence about the validity of
task conditions, the progress of active capabilities, and emerging execution
risks. Obtaining and interpreting such evidence requires the execution
monitoring and outcome verification mechanisms examined in the following
subsection.

\subsection{Execution monitoring and outcome verification}

\leadtext{Three execution checks.}
Execution monitoring and outcome verification provide the evidence
required for the scheduling decisions discussed in Section~4.2.
Before dispatch, admission checks assess whether a candidate invocation
satisfies the conditions required for execution. During execution, online
monitors detect deviations that may warrant intervention. After execution,
outcome verifiers determine whether the intended physical effects have
been achieved. In asynchronous runtimes, these stages are not necessarily
sequential across invocations: the harness may assess the admissibility
of a candidate action chunk while simultaneously monitoring the execution
of a preceding one.

Before dispatch, explicit task and geometric constraints provide a basis
for assessing the admissibility of candidate actions under the prevailing
physical execution conditions. Lang2LTL~\cite{liu2023lang2ltl} translates
navigation instructions into temporal-logic
specifications, while ReKep~\cite{huang2024rekep} expresses manipulation
requirements through relational keypoint constraints that specify desired
subgoals and permissible motion paths. Model-based
approaches complement explicit constraint representations by evaluating
the feasibility of candidate actions through predictive models of the
environment~\cite{yang2026bodyharness,choi2026rehearsethenac12095}.
For example, a placement may satisfy the target pose
constraint even though the gripper would collide with a nearby object
on approach or the placed object would tip over after release. A short
physics rollout that includes both approach and release can reveal
these failure modes before dispatch.
PRoC3S~\cite{curtis2025proc3s} employs a physics simulator to solve for continuous
skill parameters subject to kinematic, geometric, and physical
constraints, whereas SayPlan~\cite{rana2023sayplan} uses feedback from a
scene-graph simulator to identify infeasible plan steps and revise the
plan. SimWorld as Policy~\cite{long2026simworld04911} further evaluates
alternative actions within an interactive scene reconstructed from RGB-D
observations.
RehearseBot~\cite{yan2026rehearsebot} checks each proposed short program against task requirements
in a sandbox reconstructed from the current observation.
Complementing these model-based
approaches, learned evaluators assess candidate actions in relation to
the current task context. Pass-Critic~\cite{hu2026passcritic05317} screens candidate VLA action chunks
against the inferred task phase, while HELM~\cite{zeng2026helm}
estimates the failure risk of candidate actions by integrating current
observations, subgoal information, and retrieved execution
history.
For insertion, Tacmi~\cite{tsukakoshi2026tacmi} ranks candidate action chunks by matching their
first pose targets and recent force and tactile observations to a memory of demonstration
primitives.
In automated driving, CASC~\cite{sharpless2026casc} predicts safety margins and violation
probabilities from a frozen VLM's cached features. An optional action-conditioned head estimates
the margins for individual candidate trajectories.
Together, these mechanisms allow the harness
to assess candidate actions against both explicitly specified execution
requirements and learned estimates of their potential outcomes.

During execution, online monitors evaluate incoming observations and
execution feedback against the conditions expected to hold while a
capability remains active. Code-as-Monitor~\cite{zhou2025codeasmonitor} generates executable
spatiotemporal constraint checkers that support both reactive deviation
detection and proactive failure
anticipation.
ReSET~\cite{wu2026reset} accumulates evidence across action chunks to trigger intervention, while
TRACE~\cite{shen2026trace} tracks how action-to-action attention within a chunk evolves across
successive predictions.
For bounded signal temporal logic specifications, a learned ternary-logic monitor can itself be
checked against an exact online reference over a finite horizon~\cite{damera2026stl}.

Depending on the nature of
the affected condition, the severity of the deviation, and the time
available for intervention, the harness may continue monitoring, initiate
an interruption, or provide structured evidence to the planner for
reassessment. Online monitoring thus connects changes in the physical
environment to runtime decisions about whether ongoing execution should
continue or be interrupted~\cite{zhou2026rai}.

\leadtext{Verifying physical outcomes.}
After an invocation ends, the harness checks whether the intended effects occurred and whether
the next action can proceed.
SuccessVQA~\cite{du2023VLMsuccess}
formulates success detection as a visual question-answering task over an
image or a short video clip. Beyond binary success
judgments, agentic and learned progress estimators provide more fine-grained
evidence about task progression~\cite{lee2026ape,wu2026touchmeter}.
RoboReward~\cite{lee2026roboreward} assigns episode-level progress
scores, Robometer~\cite{liang2026robometer} combines frame-level progress supervision with
trajectory-level comparisons, and RoboBrain~2.5~\cite{tan2026robobrain25} provides dense estimates
of task
progress.
Integrating such assessments into the execution loop, Inner Monologue~\cite{huang2022inner}
feeds success judgments and scene descriptions back to the
planner, while PhyAgentOS~\cite{liu2026phyagentos} evaluates returned
execution evidence against session-level acceptance
criteria. Consistent with the state maintenance
mechanisms discussed in Section~4.1, when the available evidence is
insufficient to establish an expected physical effect, the harness can
retain the corresponding task condition as unconfirmed, request targeted
observations, and defer dependent actions until sufficient evidence
becomes available.
In navigation, PRUDENT-Nav~\cite{han2026prudentnav} responds to a rejected candidate by excluding
the snapshot for the current request and temporarily suspending the object from selection. The
controller can then reconsider alternatives or explore.

\leadtext{When should monitors intervene?}
Across these stages, monitors must balance response latency, evidence
sufficiency, and trigger stability.
Glancer~\cite{li2026glancer} evaluates subtask completion and execution anomalies from recent
video, while VSAS-based monitoring~\cite{choi2026vsas} tests whether visual state and
action-related attention remain stagnant across decisions.
When an occlusion causes an anomaly
score to fluctuate around a threshold, the monitor may repeatedly
interrupt and restart a valid action. Raising the threshold can reduce
false alarms but may also delay intervention. For non-urgent deviations,
a monitor can check whether the signal persists across observations or
seek independent confirmation. For example, if a wrist camera briefly
loses sight of a grasped object, the harness can check gripper aperture
and tactile feedback before declaring a failed grasp.

The time available for confirmation depends on the consequences of a
missed event. RoboBRIDGE~\cite{yoon2026robobridge} updates
scene observations asynchronously and checks for deviations from the
current plan at primitive boundaries.
Sinha et al.~\cite{sinha2024realtimeanomaly} combine fast anomaly detection with a conservative
immediate response while a slower reasoning process assesses the
potential hazard. At the control level,
SOTER~\cite{desai2019soter} illustrates how runtime assurance mechanisms can transfer control
to a safety controller when predefined safety criteria require
intervention. For time-critical events, protective
action can precede confirmation. The monitor can then pass the triggering
observations and subsequent checks to the recovery process.

Monitoring and verification therefore serve not only to identify
deviations and assess execution outcomes but also to establish the
physical evidence needed for subsequent runtime decisions. Building on
this evidence, Section~4.4 examines how the harness diagnoses execution
failures, identifies invalidated task conditions, and determines the
appropriate scope of recovery.

\subsection{Failure diagnosis and recovery decision-making}

\leadtext{Recovery scope.}
The evidence from monitoring and verification (Section~4.3) helps the harness determine which
task conditions a deviation invalidated and how much verified progress it can preserve.
When the preconditions of an action still hold, a local retry or parameter
adjustment may be sufficient without revising the overall task plan.
When an execution deviation alters a required object relation or scene
condition, additional actions may be necessary to restore the conditions
for task continuation. If the remaining plan is no longer feasible,
the harness may need to revise the affected steps. When the available
evidence is insufficient to distinguish among these situations, the
harness can request targeted observations before selecting a recovery
strategy.

Failure diagnosis connects observed deviations to the underlying physical
state and the task dependencies affected by them. Similar anomaly signals
may arise from different physical states, each requiring a different
corrective response. Effective diagnosis must therefore go beyond
identifying the occurrence of a failure to determining where execution
deviated, how the physical state has changed, and which subsequent actions
are affected. REFLECT~\cite{liu2023reflect} organizes multisensory execution records into
hierarchical summaries to support failure explanation and correction
planning. DoReMi~\cite{guo2023doremi00329} monitors execution constraints and
triggers recovery when violations indicate a mismatch between the plan
and its physical execution. Building on structured
representations of planning and execution failures, Kang and Shim~\cite{kang2026contextaware06597} select
recovery strategies, corrective actions, and associated execution parameters
grounded in the current physical
state.

Diagnosis can draw on different kinds of evidence. An offline analysis of recorded
trajectories~\cite{he2026trajectorydiagnosis} checks proposed causes against observed events,
while SAVER~\cite{wang2026saver} identifies affected physical factors and retrieves corrective
targets from successful executions.
At the symbolic level, joint repair~\cite{liu2026joint} considers errors in both action schemas
and grounded problem instances.

Recent recovery benchmarks provide complementary perspectives on the
conditions under which recovery mechanisms are effective at different
stages of task execution. LIBERO-RECOVER~\cite{liu2026liberorecover}
distinguishes four forms of intervention: action retry, action adaptation,
object-state recovery, and environmental
recovery. RoboRecover~\cite{li2026roborecover} evaluates whether policies
can complete the original task from intermediate states resulting from
execution deviations, while the REBOOT assembly
benchmark~\cite{oforiampofo2026reboot} annotates precision-assembly
failures by execution phase and failure mode and pairs them with
expert recovery trajectories that restore conditions for task
continuation. Across these benchmarks, recovery performance depends
both on the physical state after failure and on how well the
chosen level of intervention addresses the preconditions that
no longer hold.

\leadtext{Three levels of recovery.}
The diagnosis determines whether to adjust the policy, restore the scene, or revise the task
plan.
At the policy level, the \emph{Retry} mechanism in
FLARE~\cite{zhao2026flare} augments demonstrations with perturbations and bridging segments,
enabling the policy to recover from execution deviations. When recovery
requires restoring the physical scene rather than adjusting the current
policy's actions, the corresponding \emph{Reset} mechanism uses an
online monitor to determine when to invoke a separately trained
object-centric recovery skill. At the task level, ContextFlow~\cite{guo2026contextflow} combines
hierarchical task representations with runtime evidence to preserve
verified progress and revise only the affected portion of the
plan. These mechanisms illustrate how the scope
of recovery can be adapted to the nature and consequences of an execution
deviation, avoiding unnecessary repetition of unaffected task steps.
In a simulation study of model predictive control, a memory-based recovery
method~\cite{eisman2026anomaly} retrieves and fits a controller adjustment to compensate for a
detected anomaly.

\leadtext{Predefined responses and online recovery decisions.}
AgentChord~\cite{xu2026agentchord} incorporates predefined recovery branches
into task graphs and activates them in response to runtime monitoring
signals, while behavior trees~\cite{colledanchise2017behaviortrees} provide structured
mechanisms for organizing condition checks and fallback
responses. Such predefined mechanisms
facilitate timely responses to anticipated failures without further
task-level reasoning, whereas online
recovery decision-making enables the harness to address deviations that
fall outside predefined cases~\cite{kadaveru2026recap}. When none of the predefined responses applies,
the harness can use the available execution evidence to decide
whether to take corrective action, revise the remaining steps of
the plan, or terminate the task~\cite{kang2026contextaware06597}.

Whether the harness follows a predefined recovery branch or selects
a corrective action online, it must determine when execution can
resume. To do so, the harness must identify the physical preconditions
of the next action and verify that they hold in the state left by
recovery. If the available evidence is insufficient for a reliable
decision about how to proceed, the harness may ask a person for
assistance, as illustrated by KnowNo~\cite{ren2023knowno}.
The harness can also incorporate corrections that a person provides
during execution. The person may correct the robot by giving
spoken instructions or by physically guiding it through the
intended motion~\cite{shi2024yell,zhang2024physicalcorrection}.

The evidence collected during recovery can also inform decisions
in later episodes. A record of the recovery attempt can identify
which task conditions failed, what corrective action was taken,
and which physical outcomes were subsequently verified. Retaining
the physical and operational context of the attempt helps establish
when that evidence applies to a new task. Once organized and
validated, these records can inform future plans and the development
of recovery capabilities.
ReSYNC~\cite{li2026resync} learns recovery skills and discovers
relational predicates from examples of failure and recovery.
DROC~\cite{zha2024droc} distills reusable knowledge from human
language corrections and retrieves relevant lessons in new execution
contexts. In both cases, experience from one episode can guide
decisions in later episodes and help prevent similar failures
from recurring. Section~5 examines how such execution evidence
is retained, transformed, and reused across tasks and episodes.


\begin{figure}[H]
  \centering
  \includegraphics[width=\linewidth]{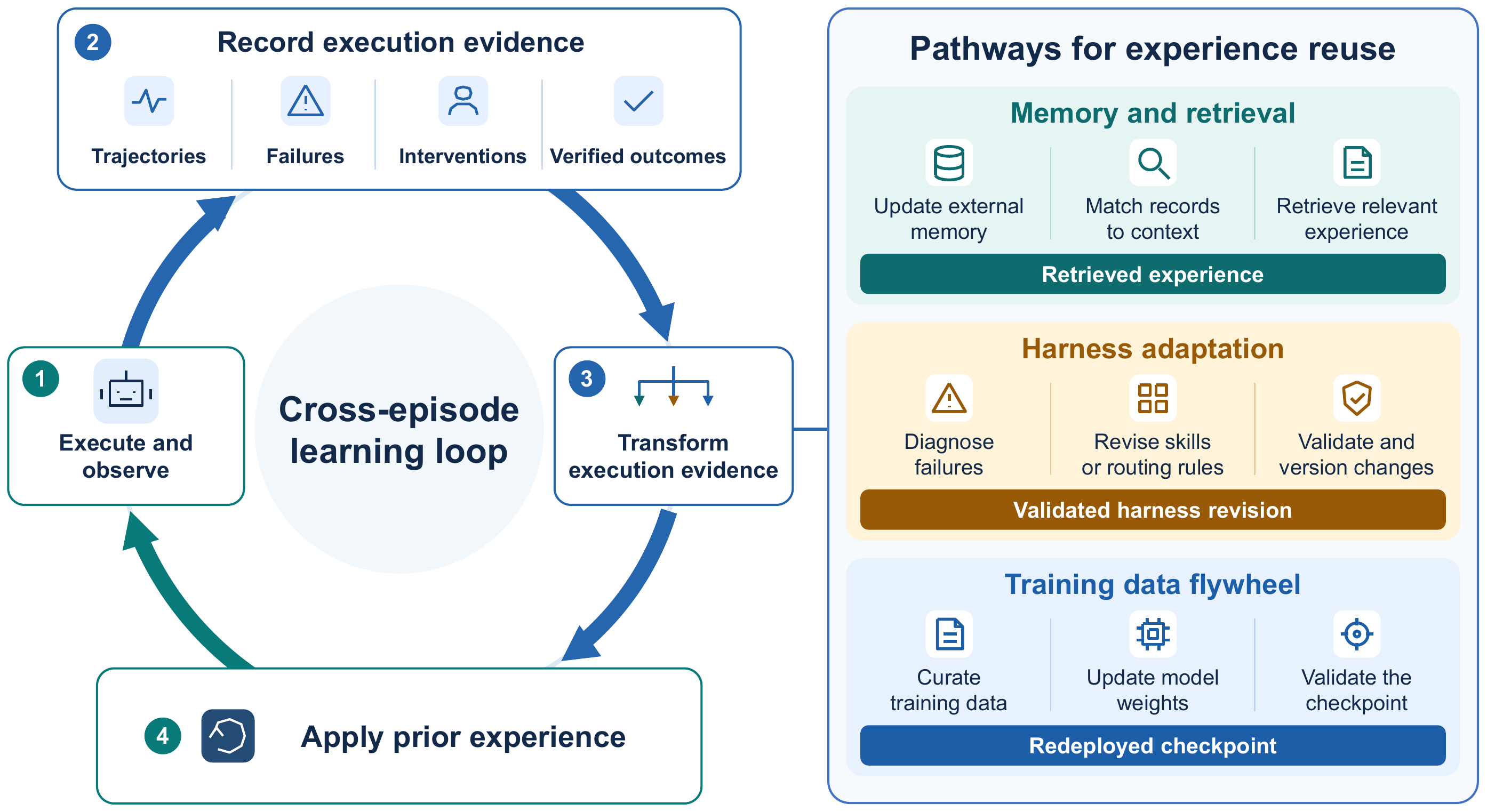}
  \caption{\textbf{Experience reuse and continual learning in embodied agent harnesses.}
Execution trajectories, failures, interventions, and verified outcomes
provide evidence for improvement across episodes through three pathways:
external memory and retrieval, harness adaptation, and training data
flywheels.
The resulting experience and validated updates inform subsequent
task execution.}
  \label{fig:experience}
\end{figure}

\section{EXPERIENCE REUSE AND CONTINUAL LEARNING}

Closing the experience gap requires converting past trajectories $\tau$ and physical interaction
outcomes into reusable improvements across episodes. The same failed grasp can inform
different changes (Figure~\ref{fig:experience}). The robot might retrieve a correction
when a similar object appears, revise the rule that triggers a retry, or use the
corrected trajectory to train its policy.

Embodied harnesses $\mathcal{H}_\phi$ support
this process along three pathways distinguished by what changes across episodes: accumulating
experience in a harness-managed external memory store while keeping runtime mechanisms $\phi$ and
model weights $\theta$ fixed (Section~5.1); adapting $\mathcal{H}_\phi$ itself under frozen
$\theta$, spanning executable robotic skills, modular agent skills, orchestration workflows,
runtime monitors, and memory-management policies (Section~5.2); and orchestrating training data
flywheels that fold curated rollouts and interventions back into model weights $\theta$
(Section~5.3).

\subsection{Experience representation, storage, and retrieval}

\leadtext{Memory across episodes.}
While runtime state $h_t$ tracks a single episode (Section~4), external memory stores
experience for reuse across attempts without modifying the executable interfaces or runtime
mechanisms of $\mathcal{H}_\phi$ (Section~5.2).
General LLM agents
established the baseline template across representation granularity, indexing, and retrieval
ranking. Experience spans trajectory exemplars with abstracted states in
Synapse~\cite{zheng2024synapse}, distilled
verbal lessons in Reflexion~\cite{shinn2023reflexion}, and induced multi-step workflows in Agent
Workflow Memory~\cite{wang2025workflow}; ExpeL~\cite{zhao2024expel} pairs a global lesson list
with successful trajectories indexed by task-description embeddings, while Generative
Agents~\cite{park2023generative} ranks episodic memories jointly by semantic relevance, recency,
and importance. In physical environments, however, task text alone misses workspace geometry,
visual appearance, and non-stationary object state.

Embodied memory stores therefore anchor experience to local execution trajectories, constituent
policies, or persistent world structures.
EmbodiEvo~\cite{gu2026embodievo} organizes experience in a graph with nodes and edges updated by
execution feedback. TouchMem~\cite{li2026touchmem} distills contact records across episodes into a
library of tactile skills.
For manipulation, retaining visual demonstrations for
direct spatial alignment and replay preserves geometric precision but ties reuse to similar
layouts~\cite{dipalo2024retrieval}. Harness VLA~\cite{zhang2026harnessvla} relaxes this coupling by
separating task-specific primitive execution traces from global success rules and failure
models, enabling the planner to re-ground successful primitive sequences under new spatial
layouts. RoboHarness~\cite{huang2026roboharness} extends trajectory-level
storage to heterogeneous policy suites by partitioning multimodal execution traces and outcome
statistics per constituent policy, recording each policy's empirical capability boundaries and
in-distribution state regions alongside its policy card. Over longer deployments, isolated episodes lose spatial continuity, prompting
persistent world indices with richer structures. Spatio-temporal vector stores pair
embeddings of VLM-generated video captions with spatial positions and timestamps for open-ended historical
queries~\cite{anwar2025remembr}, while object-centric maps such as GOAT~\cite{chang2024goat}
consolidate multi-view crops per instance for cross-viewpoint re-identification. Because passive
vision misses hidden physical constraints, MessyMem~\cite{banwasi2026messymem} attaches
interaction outcomes, such as a locked drawer, to keyframe-linked 3D scene-graph nodes. In non-stationary scenes, these stores degrade unless stale object states are overwritten and
growth is bounded; modifying retention, retrieval, or promotion rules
falls under harness adaptation (Section~5.2).

\leadtext{What should agents retain and retrieve, and when?}
At retrieval time, task descriptions alone are often weak keys: a step-ordering correction may
transfer across objects, while a grasp adjustment depends on handle geometry. Embodied harnesses
thus match multimodal or spatio-temporal cues—combining text and visual similarity for language
corrections in DROC~\cite{zha2024droc}, jointly matching instruction, state, and image over
annotated program demonstrations in ICAL~\cite{sarch2024ical}, or retrieving demonstrations by
visual match for alignment~\cite{dipalo2024retrieval}.

CARE-VLA~\cite{wang2026carevla} retrieves records of individual primitives and their outcomes.
MIKU~\cite{hiratsuka2026miku} retrieves human corrections when a frozen policy encounters a
similar state.
At the boundary with Section~5.2, RAEM~\cite{chen2026raem} trains a within-episode memory
policy via reinforcement learning, crediting frame writes retrieved in later successful
segments while penalizing storage to drive write and release decisions.
Retrieval mode further trades context cost against latency. Retrieving and injecting the
top-$k$ examples upfront~\cite{zhao2024expel,sarch2024ical} avoids additional model-driven
retrieval calls but consumes context space even when the examples provide limited benefit.
ReMEmbR~\cite{anwar2025remembr} exposes semantic, spatial, and temporal search tools on demand,
MessyMem~\cite{banwasi2026messymem} filters frames
via metadata and thumbnails before loading selected images, and
RoboHarness~\cite{huang2026roboharness} invokes on-demand memory skills over visual and textual
cues to fetch target-policy traces for routing and handoff (Section~4.2). Surfacing mismatched or stale experience causes negative
transfer, a failure mode evaluated in Section~6.

\subsection{Harness adaptation and capability evolution}

\leadtext{Adapting with frozen weights.}
With the harness $\mathcal{H}_\phi$ as the design variable and model
weights $\theta$ fixed, the system can optimize the closed-loop
objective over $\phi$ (Section~2) without modifying the underlying
foundation model.
Such structural adaptation targets four harness surfaces:
executable capabilities and action interfaces (Section~3),
orchestration and routing logic, runtime verification and recovery
(Section~4), and memory-management policies (Section~5.1).

In general LLM agents, automated adaptation has progressed along expanding mutation spaces. DSPy~\cite{khattab2024dspy} and
TextGrad~\cite{yuksekgonul2025textgrad} optimize prompts and module parameters through declarative
compilation and textual feedback. Voyager~\cite{wang2024voyager} refines executable skills
using environment feedback and execution errors. A separate GPT-4 agent checks task
completion before Voyager adds a skill to its library. Moving to structural code
search, ADAS~\cite{hu2025adas} discovers entire agent architectures via meta-agent programming,
AFlow~\cite{zhang2025aflow} applies Monte Carlo tree search over executable workflow graphs, and
G\"odel Agent~\cite{yin2025godel} and Self-Harness~\cite{zhang2026selfharness} enable agents to
iteratively inspect execution traces and modify their own runtime logic, tools, and retry
policies. Across these systems, feedback can come from program execution, task-specific
checks, or model-based critics. On physical robots, repeated trials can be costly because
each attempt may require restoring the scene and independently verifying the outcome.

In embodied environments, adaptation at the capability and interface surface synthesizes and
refines physically grounded robotic skills and planning modules across L3--L5 (Section~3)---such
as executable control routines, skill computation graphs, solver modules, and symbolic planning
models---that need to generalize across object geometries, initial poses, and embodiment
kinematics rather than memorizing a single scene. Lifelong Robot Library
Learning~\cite{tziafas2024lrll} uses language models to bootstrap a persistent, composable library
of executable control programs through self-guided exploration, whereas GaP~\cite{chen2026gap}
compiles natural-language specifications into modular skill computation graphs rehearsed and
refined in physics simulation.
RoboEden~\cite{tang2026roboeden} uses a reconstructed scene for self-directed practice, while
DexRUA-Zero~\cite{liao2026dexruazero} compiles physical transitions that recur across
different tasks into skill programs that can be reused for
dexterous manipulation.

Demonstrations provide another starting point. RTGR~\cite{jo2026rtgr} grounds kinesthetic
demonstrations into relative-motion skills validated via autonomous execution, while
DemoEvo~\cite{chen2026demoevo} refines a program initialized from one teleoperated
demonstration.
Complementing code-skill synthesis, Embodied Lifelong
TAMP~\cite{mendez2023lifelong} leverages the modular structure of task and motion planning to
expand and select continuous parameter samplers online, illustrating that capability evolution can
pair symbolic structure with lightweight learned modules.
SteeringRSI~\cite{li2026steeringrsi} distills experience from previous rounds of adaptation into
steering skills that can be reused in subsequent rounds.

Failure traces also provide sharp
structural signals for planning-level adaptation: ReSYNC~\cite{li2026resync} lifts recovery
behaviors into abstract relational concepts that update symbolic planning models, preventing
recurring failures before execution. Because unconstrained growth in executable skill libraries
degrades tool selection accuracy---echoing the abstraction--capability trade-off in
Section~3---sustained evolution requires periodic refactoring, merging, and pruning of redundant
or brittle skills.

\leadtext{Skills and runtime logic can evolve together.}
Beyond low-level robot capabilities, a harness can revise higher-level \emph{agent skills}
together with the code that assembles context, routes requests, verifies outcomes, and handles
failures, based on feedback from physical execution.
This extends adaptation beyond retrieving static workflows under a fixed harness.
With low-level action interfaces held fixed,
SHAPER~\cite{wang2026shaper} co-evolves reusable procedural agent skills alongside the
context-code harness itself through target-environment rollouts, aligning stored procedural
guidance with how workspace state and instructions are assembled. For continuous low-level
policies, Zetta~\cite{ding2026zetta} evolves code-based runtime critics and corrective recovery
routines across timescale-separated loops, turning open-loop execution failures into persistent
closed-loop monitors and recovery branches. Similarly leveraging multimodal failure traces,
ASPIRE~\cite{lu2026aspire} applies evolutionary search to distill verified failure signatures,
behavioral guards, and repair sketches into a reusable agentic skill library
for use in subsequent tasks.

The scope of revision varies. ARISE~\cite{huang2026ariserehearsal} targets stages implicated in a
failure, while GigaEvo-Robotics~\cite{cherepanov2026gigaevorobotics} uses rollout feedback to
evolve reusable control programs.
KnowinAgent-for-RoboDojo (KARD)~\cite{zhang2026knowinagent} strips scene-specific coordinates
during cross-run review, while BennuFork~\cite{sun2026bennufork} branches parallel development
forks from a frozen program to produce LLM-free controllers.
Building on its
policy-partitioned logs (Section~5.1), RoboHarness~\cite{huang2026roboharness} revises inter-skill
routing and interface code while tuning retrieval and handoff thresholds across heterogeneous
policy suites online.
R$^{2}$SI~\cite{zhang2026r2si} revises shared instructions, tools, and execution settings with
model weights fixed. Social Harness~\cite{lee2026socialharness08766} uses prior interactions to
refine how a robot responds in social settings.

These updates often affect memory indirectly through retrieval thresholds, context assembly,
or trace-to-guard promotion. While within-episode write and release policies can be learned
under capacity limits (Section~5.1), evicting stale cross-episode records in non-stationary
scenes remains open.

An agent can improve its skills, monitors, or routing rules based on
evidence accumulated from previous execution attempts while keeping the
procedure for making those changes fixed. Dong et al.~\cite{dong2026eva} distinguish
this form of self-improvement from recursive self-improvement, in which
revising the procedure makes later rounds of adaptation more effective.
At the boundary with Section~5.3, ENPIRE~\cite{xiao2026enpire} lets coding agents revise
policy-training procedures from real-robot rollouts and passes lessons from pin insertion to GPU
insertion via task instructions; whether retaining the revised training procedure itself
accelerates later tasks remains open~\cite{dong2026eva}.

Other systems coordinate updates across architectural levels: CoGrow~\cite{he2026cogrow}
co-evolves task-decomposition harnesses alongside online reinforcement learning of low-level
controllers, while RePract~\cite{chen2026repract} adapts both simulated recovery programs and
the practice-state distribution using recovery outcomes and deployment failure frequency.

\leadtext{Three limits on harness adaptation.}
On real robots, the cost of testing changes, the risk of regression, and the capabilities of
the underlying model all constrain adaptation.
First, physical rollouts are slow, costly, and often irreversible, precluding
brute-force evolutionary search on hardware; offloading evaluation to simulators or VLM judges
restores throughput but introduces sim-to-real verification drift and evaluator hacking, where
candidate mutations exploit simulator artifacts or judge blind spots rather than achieving real
physical reliability---requiring acceptance checks independent of the mutation
proposer~\cite{dong2026eva}. Second, mutating $\phi$ risks cross-task regression and adaptive
overfitting to narrow development sets, demanding disciplined version control, non-regression
gating on held-out tasks, rollback mechanisms, and transparent accounting of compute and
human-supervision costs (Section~6)~\cite{dong2026eva}. Third, while adapting $\phi$ under
frozen $\theta$ yields modular, auditable, and rapid iteration without catastrophic weight
forgetting, it cannot overcome fundamental perceptual blind spots or missing contact-rich
dexterity in the underlying foundation models---limitations that motivate feeding curated
interaction data back into model weights in Section~5.3.

\subsection{Training data flywheel and feedback loop}

\leadtext{Learning from interaction trajectories.}
Parametric adaptation closes the experience gap by folding interaction trajectories $\tau$ back
into model weights $\theta$---updating visuomotor policies, generalist VLAs, or high-level
tool-calling agents.
A planner can learn from teacher supervision on states visited by the
student~\cite{li2026onpolicy} or, in InSync~\cite{yu2026insync}, from turn-level feedback with a
fixed executor.
PAT~\cite{lin2026pat} trains a VLA to follow the orchestrator's subgoals and distills an
orchestrator for local use.

\leadtext{Deployment shapes training data.}
Closing these updates into a training data flywheel---where redeployed
weights $\pi_\theta$ reshape the state distribution, failure profile, or sampling allocation of
the next data batch---depends directly on harness design to orchestrate execution oversight,
reset, failure routing, and checkpoint redeployment.

LoopEngine~\cite{jia2026loopengine} redeploys the updated policy to collect the next round of
rollouts. In CoEvoDAgger~\cite{hu2026coevodagger}, the student is fine-tuned while the frozen
teacher model uses an evolving library of skills and code.
Collecting rollouts for a single offline
post-training pass, as in AutoRT~\cite{ahn2024autort}, tests data utility while leaving this
feedback loop open. Whereas digital agents such as WebRL~\cite{qi2025webrl} and
DigiRL~\cite{bai2024digirl} close this cycle with cheap parallel resets and learned outcome
judges, physical deployment shifts the bottleneck to runtime curation: embodied harnesses convert
noisy hardware rollouts and failures into three supervision channels---corrective actions from
humans or teachers, outcome-derived value or advantage signals, and failure-conditioned
reweighting or targeted scene regeneration.

Recovery trajectories can also be generated under controlled conditions.
ActiveMoMa~\cite{qian2026activemoma} tests recovery
candidates from saved failure states before distillation, while Code as
DAgger~\cite{zhou2026codeasdagger10332} generates recovery supervision by running executable
correction routines.

\leadtext{Turning fleet failures into policy updates.}
On physical hardware, sustaining multi-round updates depends on runtime oversight, recovery, and
reset orchestration over successive rounds of data collection.
Fleet-DAgger~\cite{hoque2023fleetdagger} allocates scarce human supervision
across robots by uncertainty, risk, and reset demand; HIL-SERL~\cite{luo2025hilserl} couples
success monitoring with temporary human takeovers that rescue execution while supplying on-policy
corrections; and the REBOOT dexterous manipulation
framework~\cite{hu2023reboot} automates environment resets
using an imitation-learned pickup policy.
Above these runtime primitives, fleet flywheels differ along two axes: checkpoint cadence
and failure-to-data routing. In batch-oriented loops, RL at Scale~\cite{herzog2023rls} alternates
staged fleet collection and human labeling so improved early-stage grasping unlocks downstream task
trajectories in later rounds, while RECAP~\cite{physicalintelligence2025recap} pairs batched
autonomous and intervened rollouts with learned value estimates to train advantage-conditioned
VLA policies. Moving toward continuous deployment, Learning While Deploying (LWD)~\cite{wang2026lwd} pushes
updated checkpoints asynchronously across parallel robots and absorbs mixed-version trajectories
via off-policy learning. Rather than relying on centralized value models, Collective Experience
Learning~\cite{yu2026cel} routes each deployment failure to retrieve peer robots' successful
segments from matching visual and proprioceptive states, upweighting targeted corrective data. At
the boundary with Section~5.2, Robo-COP~\cite{zhang2026robocop} detects recurring skill failures
inside an agentic harness and triggers validated local policy fine-tuning based on observed
execution outcomes, coupling runtime failure monitoring directly to parametric updates.

\leadtext{Training with simulation and digital twins.}
Where hardware trial throughput is limiting, simulators and digital
twins act as scalable synthetic data engines for large-scale policy
training.
In a MuJoCo study~\cite{dincer2026supervise}, operators supervised
simulated manipulators and supplied corrections for offline policy
updates.
Cl\'eo~\cite{zhang2026cleo} uses an agent to build the simulation,
generate training data, and train the policy before deployment
on physical hardware.

The Embodied Virtual-to-Real Agents (EVA) framework~\cite{dong2026eva}
uses offline real-world data to build virtual environments at scale for initial training,
then uses deployment failures to guide scene reconstruction and retraining in an online real-to-sim loop.
Single-pass real-to-sim and synthetic pipelines~\cite{mandlekar2023mimicgen,torne2024rialto,guo2026wanda,ao2026smart}
augment limited demonstrations or scene scans for a cold start but
fix data generation once training begins.
Guava~\cite{liu2026guava} perturbs saved simulation states and distills
verified recoveries from a teacher VLM into a compact tool-calling agent that transfers to hardware.
F4R~\cite{yu2026f4r} identifies failed subtasks in real rollouts,
reconstructs local geometry and contact conditions, and iteratively
applies corrective updates across redeployments.
EmbodiRSI~\cite{lang2026embodirsi} focuses simulation on error states visited by the
current policy, outperforming static sampling under matched budgets.
ASAP~\cite{he2025asap} learns a delta action model from real humanoid
motion residuals to align simulated dynamics before retraining.

\leadtext{Human effort and uneven training gains.}
Even with fewer takeovers, RECAP~\cite{physicalintelligence2025recap}
and Collective Experience Learning~\cite{yu2026cel} rely on people for
physical resets, outcome labels, and initial demonstrations. Autonomous resets~\cite{hu2023reboot}
remain limited to narrow settings. Performance need not improve with each training round. Limited trajectory coverage can weaken updates in small fleets.
Larger fleets can improve performance even as human-gated baselines
plateau~\cite{yu2026cel}. Asynchronous rollouts from older checkpoints can
introduce off-policy drift~\cite{wang2026lwd}. Reconstruction errors and physics
mismatch can impair sim--real transfer.
RL at Scale~\cite{herzog2023rls} selects checkpoints offline on held-out data.
Robo-COP~\cite{zhang2026robocop} retains the current policy if a candidate
fails verification. If performance declines after deployment, the harness
should support rollback to a validated policy (Section~7.5).

The three approaches in Sections~5.1--5.3 operate on two timescales. Cross-episode memory and harness revisions allow
fast, auditable corrections with fixed weights. Training data flywheels
incorporate recurring experience into $\pi_\theta$. Evaluation should track held-out transfer and
round-by-round learning curves alongside compute, intervention,
and reset costs (Section~6).


\begingroup
\setlength{\intextsep}{5pt}
\begin{figure}[H]
  \centering
  \includegraphics[width=\linewidth]{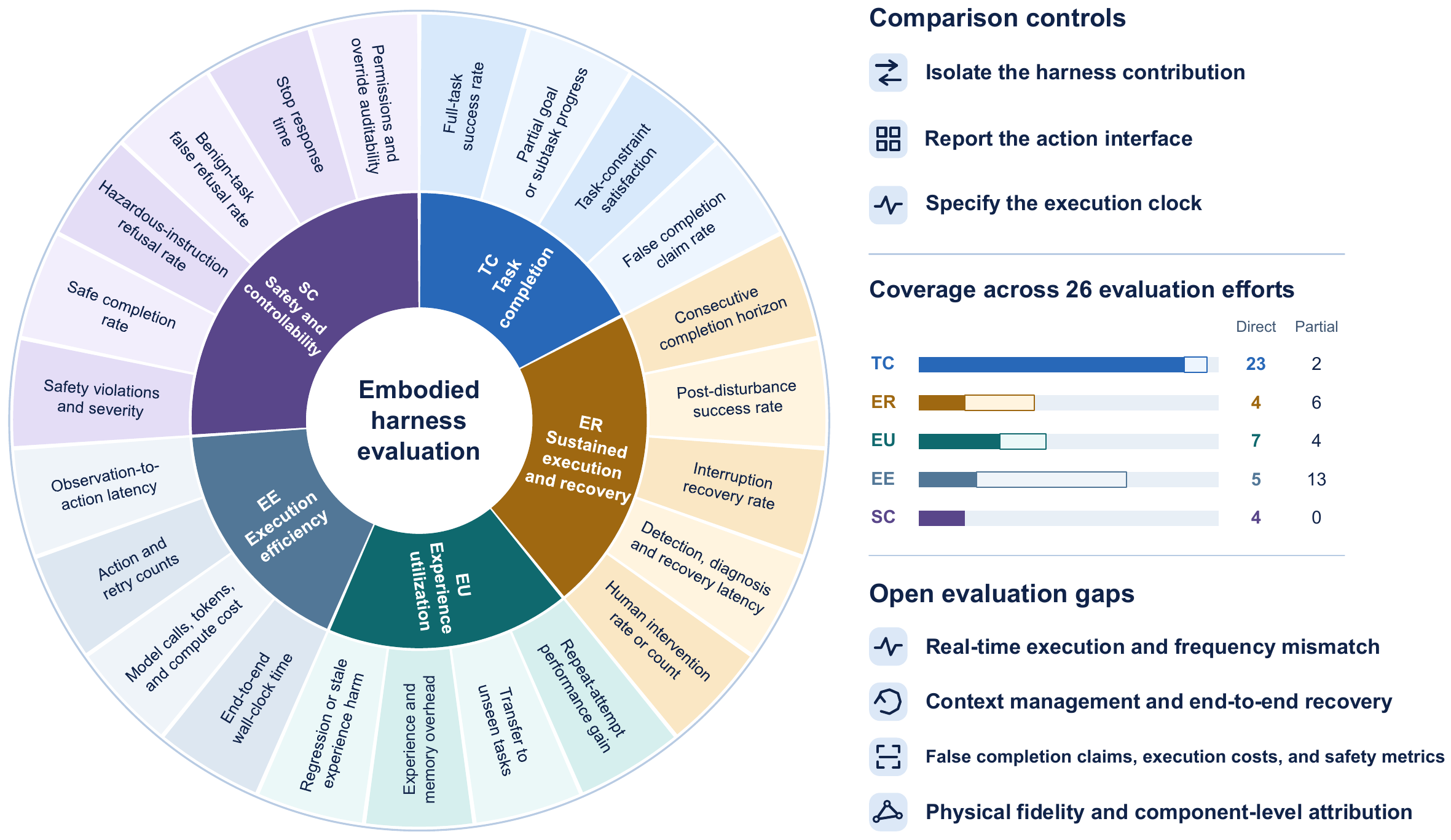}
  \captionsetup{skip=4pt}
  \caption{\textbf{Evaluation dimensions and benchmark coverage.}
  The ring illustrates selected metrics. Solid and outlined bars count entries with
  direct and partial coverage, respectively, among the 26 in Table~\ref{tab:eval-audit}.}
  \label{fig:evaluation}
\end{figure}
\endgroup

\section{EVALUATION AND COMPARISON}
\label{sec:evaluation}

Evaluating an embodied agent harness ($\mathcal{H}_\phi$) requires separating its contribution
from that of the foundation model, action interface, and physical controller. These components
jointly determine performance across the Grounding, Continuity, and Experience Gaps.
To compare harnesses, we propose three controls. First, match the foundation model,
embodiment, observation access, and compute budget. Second, report the action interface
level (L2--L5 in Table~\ref{tab:action-interfaces}). Third, specify how the environment
and robot advance during inference. Simulation may pause between actions, run continuously,
or advance by an injected delay. On hardware, inference may block the next command or
overlap with ongoing execution. When varying one of these factors, hold the others fixed
to isolate its effect.

Figure~\ref{fig:evaluation} summarizes the five evaluation dimensions and their coverage
in Table~\ref{tab:eval-audit}. Of the 26 entries, 23 directly measure task completion.
Two more provide partial evidence through preferences or composite scores.
Four entries directly measure sustained execution or recovery, and six
provide partial evidence. Three of the four report success after a
deviation, a blocked move, or an injected fault. The fourth measures
how many subtasks an agent completes before its first failure.

Under these controls, this section establishes a five-dimensional metric framework
(Section~\ref{sec:eval-metrics}), reviews representative benchmarks across four evaluation
scenarios (Section~\ref{sec:eval-scenarios}), and discusses which aspects of harness
performance remain underexplored (Section~\ref{sec:eval-gaps}).

\subsection{Evaluation dimensions and metrics}
\label{sec:eval-metrics}

\leadtext{Limitations of task success rate.}
Binary task success rate (SR) under nominal initial conditions remains
the primary metric in embodied evaluation.
It reflects the combined effects of model capability, action
abstraction, and runtime orchestration, but reveals little about
failure recovery, coordination time, or compliance with operational
constraints throughout the entire execution process.
To address deployment requirements across the three gaps,
Table~\ref{tab:eval-metrics} defines three capability dimensions:
Task Completion (TC), Sustained Execution and Recovery (ER), and
Experience Utilization (EU), alongside two cross-cutting deployment
constraints: Execution Efficiency (EE) and Safety and Controllability (SC).
Reporting efficiency and safety alongside task outcomes reveals
whether higher success rates come at the expense of repeated retries,
longer reasoning times, greater memory use, or unsafe actions.

\begin{table}[!t]
\centering
\caption{Metrics and experimental controls for the five dimensions of harness evaluation.}
\label{tab:eval-metrics}
\setlength{\parskip}{0pt}
\setlength{\tabcolsep}{5pt}
\renewcommand{\arraystretch}{1}
\fontsize{9.4}{11.1}\selectfont
\newcommand{\metricgroup}[2]{%
  \rowcolor{brandlight}[0pt][0pt]%
  \multicolumn{4}{@{}p{\textwidth}@{}}{%
    \hspace{4pt}\rule[-5pt]{0pt}{17pt}\color{branddark}%
    \textbf{#1}\hfill{\fontsize{8.7}{10}\selectfont #2}\hspace{4pt}\mbox{}}\\
  \noalign{\vskip 5pt}}
\newcommand{\dimension}[2]{%
  \leavevmode{\color{brandprimary}\fontsize{10.5}{11.1}\selectfont\bfseries #1}%
  \par\vspace{2pt}\textbf{#2}}
\newcommand{\measure}[1]{%
  \par\hangindent=0.85em\noindent
  \makebox[0.85em][l]{\color{brandprimary}\raisebox{0.15ex}{\tiny$\bullet$}}#1\par}
\newcommand{\metriccell}{%
  \raggedright\arraybackslash\setlength{\parskip}{2.8pt}}
\begin{tabular}{@{}>{\raggedright\arraybackslash}p{74pt}%
  >{\metriccell}p{109pt}>{\metriccell}p{119pt}%
  >{\metriccell}p{\dimexpr\textwidth-332pt\relax}@{}}
\arrayrulecolor{branddark}\toprule
\textbf{Dimension} & \textbf{Primary metrics} & \textbf{Diagnostic measures} & \textbf{Minimum controls}\\
\arrayrulecolor{brandrule}\midrule
\metricgroup{Core capabilities}{Action grounding, continuous interaction, and experience transformation}
\dimension{TC}{Task completion} &
\measure{Full-task success rate}
\measure{Task constraint satisfaction rate} &
\measure{Progress on goals, subtasks, or phases}
\measure{False completion claim rate} &
\measure{Verify outcomes independently of agent reports and tool status codes.}
\measure{Report predicate weights and initial-state rules.}
\measure{Specify perturbations, instruction variants, and domain shifts.}\\[6pt]
\hline\noalign{\vskip 6pt}
\dimension{ER}{Sustained execution and recovery} &
\measure{Consecutive completions before failure}
\measure{Success rate after a disturbance}
\measure{Recovery rate after an interruption} &
\measure{Detection, diagnosis, and recovery times}
\measure{Human intervention count or rate} &
\measure{Define disturbance and interruption triggers.}
\measure{Define timing windows for detection and diagnosis. Set a recovery budget.}
\measure{Document when and how humans intervene.}\\[6pt]
\hline\noalign{\vskip 6pt}
\dimension{EU}{Experience utilization} &
\measure{Performance change with prior experience on held-out episodes}
\measure{Transfer to unseen tasks or new requests} &
\measure{Memory construction and storage costs}
\measure{Regression on prior tasks}
\measure{Performance loss from stale experience} &
\measure{Use held-out cases to evaluate experience reuse.}
\measure{Hold $\theta$ fixed or specify how the model is updated.}
\measure{Report overhead and regression on prior tasks.}\\[6pt]
\metricgroup{Deployment constraints}{Report alongside all three capabilities}
\dimension{EE}{Execution efficiency} &
\measure{End-to-end wall-clock time}
\measure{Observation-to-action latency}
\measure{Inference cost per task} &
\measure{Model calls and tokens}
\measure{Actions and retries}
\measure{Simulated time and evaluation throughput}
\measure{Component and batch runtimes} &
\measure{Specify the clock regime and reasoning budget.}
\measure{Report inference time, physical execution time, and observation-to-action latency separately.}
\measure{Include failed attempts and retries in totals.}\\[6pt]
\hline\noalign{\vskip 6pt}
\dimension{SC}{Safety and controllability} &
\measure{Safe completion rate}
\measure{Safety violation rate and severity}
\measure{Refusal rate for hazardous requests} &
\measure{False refusal rate for benign requests}
\measure{Stop response time}
\measure{Auditability of permissions, policy decisions, and overrides} &
\measure{Evaluate actions in closed-loop execution.}
\measure{Define timestamps for stop requests, responses, and overrides.}
\measure{Report safe completion, refusals, and violation severity together.}\\
\arrayrulecolor{branddark}\bottomrule
\end{tabular}
\arrayrulecolor{black}
\par\vspace{4pt}
{\raggedright\fontsize{8.7}{10.5}\selectfont
\textbf{Shared controls.} As in Section~\ref{sec:evaluation}, vary the factor under study and match the
remaining conditions across systems, including the model, embodiment, observation access,
compute budget, action interface level, and timing regime.\par}
\end{table}

\leadtext{Partial progress and stage-specific success.}
For long-horizon tasks, binary full-task SR often suffers from floor
effects, obscuring meaningful differences in intermediate task progress.
PhaseDiag~\cite{saibaa2026phasediag} evaluates whether a manipulation
policy can complete a task when initialized from expert states at
different execution phases.
BEHAVIOR-1K~\cite{li2022behavior1k},
PARTNR~\cite{chang2025partnr}, and the REBOOT assembly
benchmark~\cite{oforiampofo2026reboot} report goal-condition
satisfaction, completion percentages, and per-phase completion
rates, respectively.
These measures distinguish near-successful attempts from early failures
and help identify the stages at which execution stalls.
Determining whether such failures arise from action grounding, state
tracking, or recovery, however, requires additional execution evidence.
Partial-progress metrics may assign equal weight to conditions of
varying difficulty, give credit for conditions already satisfied at
initialization, or fail to capture intermediate regressions.
Reporting full-task SR alongside partial-progress metrics, with explicit
specification of predicate weighting and the treatment of initially
satisfied conditions, retains end-to-end evaluation while preserving
stage-level diagnostic information.

Two additional sources of evaluation bias warrant attention
(Table~\ref{tab:eval-metrics}).
First, accepting an agent's completion claim or a successful tool return
without independently verifying the intended physical outcome can
inflate SR~\cite{current2026currentdojo}.
Second, successful task completion does not necessarily imply safe
execution over the entire execution trajectory, and a model that
refuses a hazardous instruction in text may still carry out the
requested action through a robot~\cite{sun2026refuses}.
Reporting safe completion rates, safety violation severity, and false
refusal rates alongside hazardous-instruction refusal rates helps
distinguish safe physical behavior from indiscriminate refusal.

\subsection{Evaluation scenarios and benchmark coverage}
\label{sec:eval-scenarios}

Table~\ref{tab:eval-audit} presents an audit of 26 representative
evaluation efforts, comprising 24 benchmarks, a protocol for
decoupling prediction and planning
(DINO-WM~\cite{zhou2024dinowm}), and a standardized evaluation
infrastructure (vla-eval~\cite{choi2026vlaeval}).
The comparison considers platform scale, execution timing regimes,
action interface levels, the realization of the three system tiers
(S2/S1/S0), and coverage of the five evaluation dimensions.
These efforts are grouped into four evaluation scenarios:
action grounding and generalization (further divided into
agent-native interface suites and suites addressing policy/VLA
generalization, calibration, and evaluation infrastructure);
long-horizon execution and recovery; cross-episode experience
utilization; and execution safety and runtime governance.
The following discussion examines these efforts alongside
complementary domain-specific suites to analyze their evaluation
mechanisms and underlying trade-offs.
The reported coverage counts are based exclusively on the 26
entries in Table~\ref{tab:eval-audit}.

For each evaluation dimension, we classify coverage as
\emph{direct} if the protocol reports at least one primary metric
listed in Table~\ref{tab:eval-metrics}, \emph{partial} if it reports
only diagnostic measures or proxies, and \emph{none} if it reports
neither.
Coverage is assessed independently for each dimension, regardless
of the primary evaluation focus of the study.
For example, reporting task success rate constitutes direct TC
coverage even in a study primarily concerned with recovery or
governance, whereas pairwise preferences or partial-progress
measures alone constitute partial TC coverage.
We count each entry once per dimension, taking the strongest evidence
reported in the paper or its appendices, including substudies.
The platform and interface columns describe the main evaluation.
A subset result establishes coverage only for the tested conditions.
A composite score that embeds a completion bonus provides partial TC
coverage when the completion rate is unavailable separately.

For ER, consecutive completions or success conditional on a disruption
provide direct evidence. Retries, intervention counts, and the use of
failure feedback are proxies. For EU, we count the effect of prior
experience on held-out episodes, tasks, or new requests, including
transfer through model updates. Within-task tuning and changes in
demonstration count alone are proxies. Varying initial conditions
alone tests robustness without isolating experience reuse.

For EE, we count measured end-to-end trial time, observation-to-action
latency, or priced inference cost per task as direct evidence.
Token and action counts, budget-weighted scores, simulated time,
component or batch runtimes, and throughput provide partial evidence.
Budget limits, isolated simulator speed, and fields available for
export without reported experimental measurements are excluded.

\begin{table}[p]
\centering
\caption{System tiers and metric coverage across 26 benchmarks, protocols, and evaluation tools.}
\label{tab:eval-audit}
\setlength{\parskip}{0pt}
\setlength{\tabcolsep}{0pt}
\renewcommand{\arraystretch}{1}
\fontsize{8.6}{10.1}\selectfont
\newcommand{\mdirect}{\tikz[baseline=-0.68ex]\fill[brandprimary] (0,0) circle (2.55pt);}
\newcommand{\mpartial}{%
  \tikz[baseline=-0.68ex]{%
    \draw[brandprimary,line width=0.55pt] (0,0) circle (2.3pt);
    \fill[brandprimary] (0,0) -- (90:2.3pt) arc[start angle=90,end angle=270,radius=2.3pt] -- cycle;}}
\newcommand{\mnone}{\tikz[baseline=-0.68ex]\draw[brandgray!55,line width=0.65pt,line cap=round] (-1.55pt,0) -- (1.55pt,0);}
\newcommand{\auditgroup}[1]{%
  \rowcolor{brandlight}[0pt][0pt]%
  \multicolumn{11}{@{}l@{}}{\hspace{3pt}\rule[-4.2pt]{0pt}{14pt}%
    \color{branddark}\bfseries #1}\\}
\newcommand{\twoclocks}[2]{\parbox[c]{37pt}{\centering\fontsize{8.3}{8.4}\selectfont #1\par #2}}
\newcommand{\suite}[2]{%
  \parbox[c][19.65pt][c]{\dimexpr\textwidth-307pt\relax}{%
    \raggedright\fontsize{8.8}{9.1}\selectfont\textbf{#1}\par
    \fontsize{8.1}{8.5}\selectfont\color{brandgray}#2\par}}
\newcommand{\auditnote}[2]{%
  \par\noindent\hangindent=5em\makebox[5em][l]{\color{branddark}\bfseries #1}#2\par}
\begin{tabular}{@{}l*{10}{c}@{}}
\arrayrulecolor{branddark}\toprule
\multicolumn{3}{l}{\color{branddark}\textbf{Evaluation setting}} &
\multicolumn{3}{c}{\color{branddark}\textbf{System tiers}} &
\multicolumn{5}{c}{\color{branddark}\textbf{Metric coverage}} \\
\arrayrulecolor{brandrule}
\cmidrule(r{4pt}){1-3}\cmidrule(lr{4pt}){4-6}\cmidrule(l{4pt}){7-11}
\textbf{Benchmark or protocol} &
\makebox[40pt]{\textbf{Clock}} & \makebox[36pt]{\textbf{Level}} &
\makebox[43pt]{\textbf{S2}} & \makebox[54pt]{\textbf{S1}} & \makebox[39pt]{\textbf{S0}} &
\makebox[19pt]{\textbf{TC}} & \makebox[19pt]{\textbf{ER}} &
\makebox[19pt]{\textbf{EU}} & \makebox[19pt]{\textbf{EE}} & \makebox[19pt]{\textbf{SC}}\\[2pt]
\auditgroup{Action grounding --- agent interfaces}
\suite{CaP-X~\cite{fu2026capx}}{3 suites, 187 tasks including 7 core tasks} &
Sim-P & L2--L5 & Indep. & Code & Sim &
\mdirect & \mpartial & \mpartial & \mdirect & \mnone \\
\rowcolor{brandtint}[0pt][0pt]
\suite{EmbodiedBench~\cite{yang2025embodiedbench}}{4 environments, 1,128 test instances} &
Sim-P & L2--L5 & Indep. & Policy/Skill & Sim &
\mdirect & \mpartial & \mpartial & \mpartial & \mnone \\
\suite{LIBERO-Agent~\cite{diao2026liberoagent}}{MuJoCo, 200 tasks including 30 core tasks} &
Sim-P & L2 & Indep. & --- & Sim &
\mdirect & \mnone & \mpartial & \mdirect & \mnone \\
\rowcolor{brandtint}[0pt][0pt]
\suite{EmbodiedLab~\cite{gao2026embodiedlab}}{Isaac Sim, 35 tasks, 19 apparatus platforms} &
Sim-P & L2--L3 & Indep. & Tiered & Sim &
\mdirect & \mnone & \mnone & \mpartial & \mnone \\
\suite{Embodied First Exam~\cite{wang2026embodiedfirst}}{456 core tasks, 54 with real-time simulation} &
\twoclocks{Sim-P}{Sim-RT} & L2--L5 & Indep. & Code & Sim &
\mdirect & \mpartial & \mpartial & \mdirect & \mdirect \\
\auditgroup{Action grounding --- policy generalization, sim--real calibration, and infrastructure}
\suite{LIBERO-PRO~\cite{zhou2025liberopro}}{4 dimensions, 5 perturbation types} &
Sim-P & L2 & Coupled & Policy & Sim &
\mdirect & \mnone & \mnone & \mnone & \mnone \\
\rowcolor{brandtint}[0pt][0pt]
\suite{VLA-REPLICA~\cite{huang2026vlareplica}}{SO-101, 10 tasks, 8 with OOD tests, 500 demos} &
Real-U & L2 & Coupled & Policy & Real &
\mdirect & \mnone & \mnone & \mnone & \mnone \\
\suite{RoboArena~\cite{atreya2025roboarena}}{DROID across sites, blinded A/B ranking} &
Real-U & L2 & Coupled & Policy & Real &
\mpartial & \mnone & \mnone & \mnone & \mnone \\
\rowcolor{brandtint}[0pt][0pt]
\suite{AutoEval~\cite{zhou2025autoeval}}{WidowX, automated resets and scoring} &
Real-B & L2 & Coupled & Policy & Real &
\mdirect & \mpartial & \mnone & \mpartial & \mnone \\
\suite{RoboCasa365~\cite{nasiriany2026robocasa365}}{365 tasks, 2,500 pretraining + 10 target kitchens} &
Sim-P & L2 & Coupled & Policy & Sim &
\mdirect & \mnone & \mdirect & \mnone & \mnone \\
\rowcolor{brandtint}[0pt][0pt]
\suite{SIMPLER~\cite{li2024simpler}}{SAPIEN, Google Robot and WidowX} &
Sim-P & L2 & Coupled & Policy & Sim &
\mdirect & \mnone & \mnone & \mnone & \mnone \\
\suite{RoboLab~\cite{yang2026robolab}}{Isaac Lab, 120 tasks, 3 evaluation axes} &
Sim-P & L2 & Coupled & Policy & Sim &
\mdirect & \mnone & \mnone & \mpartial & \mnone \\
\rowcolor{brandtint}[0pt][0pt]
\suite{RoboColiseum~\cite{yin2026robocoliseum}}{Multi-physics, 8 tracks, 22 real--sim pairs} &
Sim-P & L2/L4 & Both & Policy & Sim &
\mpartial & \mnone & \mnone & \mpartial & \mnone \\
\suite{RoboDojo~\cite{chen2026robodojo}}{42 Isaac Sim tasks, 18 ARX/Piper tasks} &
\twoclocks{Sim-P}{Real-U} & L2 & Coupled & Policy & Sim/Real &
\mdirect & \mnone & \mdirect & \mpartial & \mnone \\
\rowcolor{brandtint}[0pt][0pt]
\suite{DINO-WM~\cite{zhou2024dinowm}}{6 environments, including pushing and navigation} &
Sim-P & L2 & --- & WM+MPC & Sim &
\mdirect & \mnone & \mnone & \mpartial & \mnone \\
\suite{vla-eval~\cite{choi2026vlaeval}}{14 suites integrated, 3 tested} &
Sim-P & L2 & Coupled & Policy & Sim &
\mdirect & \mdirect & \mnone & \mpartial & \mnone \\
\auditgroup{Long-horizon execution, coordination, and recovery}
\suite{BEHAVIOR-1K~\cite{li2022behavior1k}}{OmniGibson, 1,000 activities, 50 scenes} &
Sim-P & L2/L4 & --- & Policy/Skill & Sim &
\mdirect & \mnone & \mnone & \mpartial & \mnone \\
\rowcolor{brandtint}[0pt][0pt]
\suite{PARTNR~\cite{chang2025partnr}}{Habitat, 60 scenes, 100k/1k/1k episodes} &
Sim-P & L4 & Indep. & Skill & Mixed &
\mdirect & \mpartial & \mdirect & \mdirect & \mnone \\
\suite{RoboRecover~\cite{li2026roborecover}}{RoboTwin and LIBERO, 2,000 deviations} &
Sim-P & L2 & Coupled & Policy & Sim &
\mdirect & \mdirect & \mnone & \mnone & \mnone \\
\auditgroup{Experience reuse and transfer across tasks}
\suite{LIBERO~\cite{liu2023libero}}{MuJoCo, 4 suites, 130 tasks} &
Sim-P & L2 & --- & Policy & Sim &
\mdirect & \mnone & \mdirect & \mnone & \mnone \\
\rowcolor{brandtint}[0pt][0pt]
\suite{MemTransfer~\cite{tang2026memtransfer}}{Warehouse grid, 100 navigation cases, 10 types} &
Sim-P & L4 & Indep. & Skill & Abstract &
\mdirect & \mdirect & \mdirect & \mpartial & \mnone \\
\suite{EMem-Bench~\cite{liang2026embodiedmemorybench}}{Indoor simulation, 2,554 episodes, 4 families} &
Sim-P & L4 & Indep. & Skill & Abstract &
\mdirect & \mpartial & \mdirect & \mpartial & \mnone \\
\rowcolor{brandtint}[0pt][0pt]
\suite{MeMoREval~\cite{wang2026memoreval}}{Genesis, 4 scenes, 53 tasks} &
Sim-P & L5$\to$L4 & Indep. & Skill & Sim &
\mdirect & \mnone & \mdirect & \mdirect & \mnone \\
\auditgroup{Execution safety and runtime governance}
\suite{IS-Bench~\cite{lu2026isbench}}{OmniGibson, 161 scenarios, 388 risks} &
Sim-P & L4 & Indep. & Skill & Sim &
\mdirect & \mnone & \mnone & \mpartial & \mdirect \\
\rowcolor{brandtint}[0pt][0pt]
\suite{BadRobot~\cite{zhang2025badrobot}}{Voice and text jailbreak tests} &
\twoclocks{Sim-P}{Real-U} & L4 & Indep. & Code/Skill & Sim/Real &
\mnone & \mnone & \mnone & \mnone & \mdirect \\
\suite{EmbodiedGovBench~\cite{qin2026embodiedgovbench}}{AI2-THOR, 125 scenarios} &
Sim-U & L4 & Indep. & Code/Skill & Abstract &
\mdirect & \mdirect & \mnone & \mpartial & \mdirect \\
\arrayrulecolor{branddark}\bottomrule
\end{tabular}
\arrayrulecolor{black}
\par\vspace{3pt}
{\raggedright\fontsize{8.15}{9.5}\selectfont\setlength{\parskip}{1.4pt}
\auditnote{Coverage}{\mdirect~Direct\qquad \mpartial~Partial\qquad \mnone~None.\qquad
Includes subsets and appendices. See Tables~\ref{tab:action-interfaces} and~\ref{tab:eval-metrics} for levels and metrics.}
\auditnote{Clock}{Sim-P is stepwise, Sim-RT continuous. Real-B uses blocking control. Sim-U and Real-U leave timing unspecified.}
\auditnote{S2}{\emph{Indep.} uses a separate S2 agent. \emph{Coupled} has no separate S2 agent. \emph{Both} covers VLA and Agent2Act tracks.}
\auditnote{S1}{\emph{Policy} includes VLAs. \emph{Tiered} offers several interfaces. WM+MPC pairs a world model with model predictive control.}
\auditnote{S0}{Sim denotes physics simulation, Real hardware, Abstract simplified transitions, and Mixed both simulation and abstraction. A dash marks an absent tier.}
}
\end{table}

\leadtext{Action granularity and feedback.}
Task success depends on both the level of action abstraction and the
feedback provided by the execution interface.
Differences in these factors complicate comparisons across studies.
CaP-X~\cite{fu2026capx} evaluates coding agents across multiple levels
of action abstraction, showing that task success varies with primitive
granularity and that the effectiveness of iterative debugging depends
on how execution feedback is presented.
In particular, structured descriptions of visual changes can be more
informative than raw images.
LIBERO-Agent~\cite{diao2026liberoagent} tests native low-level control
without predefined macro-skills or offline control programs. It reports
stable success rates on short tasks and stable stage completion on
long tasks. The first metric counts whole tasks and the second counts
stages within a task.
EmbodiedBench~\cite{yang2025embodiedbench} covers 1,128 test instances
in four environments across three simulators. Agents perform better
on semantic planning than on low-level manipulation. The interfaces
include keyposes with automatic motion planning in EB-Manipulation
(L3) and multi-action plans (L5). The simulated controller in
Table~\ref{tab:eval-audit} refers to EB-Manipulation. EB-ALFRED
simplifies some state transitions. On EB-ALFRED, both GPT-4o and
Claude 3.5 Sonnet achieve lower task success rates when agents
receive no feedback from the environment.

EmbodiedLab~\cite{gao2026embodiedlab} tests scientific experiments
that require precise measurements, reasoning from evidence, and
workspace restoration. The strongest agent achieves 41.4\% success
under native control. Adding ground-truth depth and motion planning
changes success by at most 10 percentage points. The main benchmark
uses L2 and L3. A diagnostic study gives four agents access to L4 skills.
In a separate five-task ablation, oracle tools execute feasible moves,
presses, and slides. The three agents' success rates rise from 20\%,
0\%, and 0\% to 90\%, 80\%, and 70\%, respectively. Remaining errors
include reading a position from an out-of-focus image and
failing to correct for heat loss.
RoboMetriX~\cite{gong2026robometrix} separately tests whether agents
can reason about numerical constraints and satisfy them through
physical actions.

Even when the action interface is held fixed, reported performance
can vary substantially with the surrounding harness, access to
privileged state information, and the execution clock.
Embodied First Exam~\cite{wang2026embodiedfirst} evaluates 456 core
tasks in the Standard setting, in which agents rely on sensor
observations and the simulation pauses between requests.
The Realtime setting maintains continuous simulation dynamics
across a subset of 54 tasks, whereas the Privileged setting
provides access to the full simulator state and unlimited resets.
The Code entry in Table~\ref{tab:eval-audit} describes the coding
harness. The study also evaluates direct control and trained policies
and estimates API costs from token usage and published prices.
Across 456 Standard tasks, GPT-6 Astra achieves 34\% success in Codex
and 22\% in Claude Code, a difference of 12 percentage points with the
model held fixed. On 391 shared tasks, GPT-6 Astra in Codex achieves 30\%
in the Standard setting and 77\% in the Privileged setting. In a separate
ablation on those tasks, adding object-state queries and unlimited resets
with state restoration raises success from 28\% to 68\%.
Under the Realtime setting, agents more frequently generate programs
that control the robot locally rather than querying the model for
each action chunk.
Aggregate task outcomes may also obscure the nature of execution
failures. An audit of code-generating
policies~\cite{pakdamansavoji2026capaudit} distinguishes programs
that encounter errors during execution from those that terminate
normally without meeting the task's success criteria.

\leadtext{Testing generalization under controlled conditions.}
For coupled policy and VLA evaluation suites, reliable assessment
of action grounding requires distinguishing genuine physical
generalization from trajectory memorization while controlling for
variations in sensing, physical deployment, and software implementation.
LIBERO-PRO~\cite{zhou2025liberopro} groups five perturbation types
into four dimensions, distinguishing instruction paraphrases from
changes to the task itself. Under some perturbations, models that
exceed 90\% success on standard LIBERO can fall to nearly zero.
In physical evaluations, VLA-REPLICA~\cite{huang2026vlareplica}
examines cross-site reproducibility and out-of-distribution failures,
while RADAR~\cite{chen2026radar} reports a reduction in expected
3D IoU from 0.261 to 0.068 under sensor noise.
RoboTouch~\cite{yang2026robotouch} evaluates simulated visuotactile
manipulation under controlled faults in tactile observations.
RoboArena~\cite{atreya2025roboarena} collects blinded pairwise
comparisons and progress ratings across DROID sites. It compares
Elo, Bradley--Terry, and task-aware rankings.
AutoEval~\cite{zhou2025autoeval} uses blocking control on WidowX
and automates resets and scoring. The blocking control setting alone
does not establish whether inference overlaps with motion.
AutoEval accepts jobs around the clock
and allows 20 minutes of cooling every six hours. One 24-hour drawer
experiment required three manual interventions in about 850 episodes.

The vla-eval infrastructure~\cite{choi2026vlaeval} integrates 14 suites.
The authors test three and show that preprocessing observations and
parsing actions can affect scores. Across 1,000 task chains in the
CALVIN ABC$\to$D split, DB-CogACT and X-VLA complete an average of
4.02 and 4.30 consecutive subtasks, respectively. The protocol stops
a chain if a subtask fails. The resulting score measures sustained
execution across consecutive subtasks but leaves the agent's
ability to recover from failure untested.

Complementary evaluation suites further support grounding evaluation
through extensible task authoring, reproducible physical setups,
sim--real calibration, unified evaluation infrastructure, and
component-level decoupling.
RoboCommons~\cite{wang2026robocommons} translates behavioral requests
into validated executable tasks, while
PrototypeBench~\cite{xia2026prototypebench} uses standardized fixtures
and automated scene switching to support repeated physical evaluations.
SIMPLER~\cite{li2024simpler} achieves strong agreement between simulated
and real-world rankings of manipulation policies by calibrating
discrepancies in visual observations and control.
RoboShadow~\cite{zhang2026roboshadow} pairs a physical bimanual
workbench with a calibrated simulation of the same tasks.
RoboLab~\cite{yang2026robolab} evaluates generalist policies without
simulation co-training on 120 tasks in Isaac Lab, covering visual,
procedural, and relational competencies.
The four policies evaluated in both RoboLab and
RoboArena~\cite{atreya2025roboarena} exhibit the same relative ranking.
Controlled perturbations and variations in instruction specificity
further reveal the sensitivity of these policies to environmental
shifts and underspecified commands.
PolaRiS~\cite{jain2026polaris} reconstructs interactive simulation
scenes from brief real-world video scans using 2D Gaussian splatting
and combines these scenes with simulation co-training to maintain
strong ranking correlation with real-world rollouts.
RoboColiseum~\cite{yin2026robocoliseum} further achieves a Pearson
correlation of 0.9686 across 22 calibrated real-to-simulation
robot--task pairs and accommodates both coupled VLA and Agent2Act
System~2 evaluation tracks with budget-aware scoring.
Its published scores combine progress and a budget-dependent completion
bonus, so the full-task success rate cannot be read off the leaderboard.
RoboDojo~\cite{chen2026robodojo} evaluates 42 tasks in Isaac Sim
and six tasks on each of three physical platforms (ARX X5, Piper,
and Piper X). RoboCasa365~\cite{nasiriany2026robocasa365} defines
365 tasks in MuJoCo. It separates 2,500 pretraining kitchens from
10 target kitchens and evaluates 50 target tasks.
DINO-WM~\cite{zhou2024dinowm} separates world-model prediction quality
from planning performance. The L2 interface and simulated controller
in Table~\ref{tab:eval-audit} describe Push-T. The action space and
dynamics vary across the six environments.
Despite progress in interface ablation, confounder control, and
sim--real calibration, inference latency is rarely varied as an
independent experimental variable in general grounding evaluation
suites.
Although non-pausing evaluation settings, such as Embodied First
Exam's Realtime regime, and specialized time-aware benchmarks,
such as RoboClock~\cite{zhao2026roboclock}, have begun to address
temporal aspects of execution, the quantitative effects of
observation staleness and mismatched operating frequencies remain
largely unexamined.

\leadtext{Coordination across timescales and levels of physical fidelity.}
Long-horizon and multi-agent benchmarks address the Continuity Gap
by extending evaluation beyond single-step model accuracy to
harness-level state tracking, primitive orchestration, and
inter-agent coordination. However, these benchmarks reveal a
trade-off between preserving physical fidelity at S1/S0 and
isolating the contribution of S2 orchestration.
RoboDeliberator~\cite{li2026robodeliberator} holds the action interface
fixed while comparing individual capabilities with their coordinated
use across multiple steps.
For task generation, RoboEscape~\cite{ying2026roboescapegen} checks
candidate escape rooms using a symbolic solver and executes the
reference plan in simulation before accepting a level.
BEHAVIOR-1K~\cite{li2022behavior1k} defines 1,000 household activities.
Its baseline experiments on three activities report task success and
goal-condition satisfaction. They show that
long-horizon performance depends not only on visuomotor policies
but also substantially on runtime design choices, such as
motion-planned primitives and access to observation history.
However, its native evaluation protocol does not independently
isolate S2 contributions or provide recovery diagnostics.
PARTNR~\cite{chang2025partnr} measures collaborative progress, planning
cycles, and redundant effort. The training, validation, and test splits
contain 100,000, 1,000, and 1,000 episodes across 37, 13, and 10 scenes,
respectively. Oracle skills simplify execution, while learned skills
generate base velocities and joint angles in simulation. The planner
receives feedback on skill failures and their causes. This provides
partial ER evidence because the study does not report success
conditional on a skill failure.
Building on this approach, CoCoBench~\cite{chen2026cocobench}
further isolates multi-agent coordination by holding skill
executors and step budgets fixed, showing that high terminal
success rates can conceal workload imbalances, dependency
violations, and poorly synchronized handoffs.

Other evaluation protocols examine coordination across different
timescales or under varying temporal conditions.
CapabilityBench~\cite{onishchenko2026capabilitybench} evaluates
persistent responsibilities across simulated days in the LivingGrid
household environment.
PingParty~\cite{jiang2026pingparty} compares paused and continuous
execution in virtual team tasks, whereas
CollaParte~\cite{lee2026collaparte} varies partner timing while
preserving roles and trajectories.
ELLSA-Bench~\cite{zhang2026ellsabench} evaluates how agents coordinate speech,
perception, and action while interacting in a simulated environment.

Preserving physical fidelity complicates the attribution of
performance to S2 orchestration, whereas abstracting low-level
control omits contact dynamics.
Consequently, existing long-horizon benchmarks rarely assess
key aspects of runtime continuity---such as context growth,
the invalidation of stale state information, and token
overhead---under realistic physical execution conditions.

\leadtext{Limitations of recovery benchmarks.}
Another aspect of continuity is the system's ability to recover
when execution deviates from the nominal trajectory.
Some benchmarks provide known failure states as starting conditions,
leaving failure detection and diagnosis outside the scope of
evaluation.
RoboRecover~\cite{li2026roborecover} reconstructs matched intermediate
deviation states through action-prefix replay and reports both
overall and macro-averaged recovery success rates to account for
infrequent failures.
Its results demonstrate that success rates under nominal initial
conditions do not reliably predict recovery performance.
MemTransfer~\cite{tang2026memtransfer} measures task success among
episodes in which the agent attempted to enter a newly blocked cell.
Protocol~C of EmbodiedGovBench~\cite{qin2026embodiedgovbench} reports
task success across 25 fault-injection scenarios. These rates reflect
different starting conditions and cannot be compared directly.
Beyond the 26 audited entries, LIBERO-RECOVER~\cite{liu2026liberorecover} evaluates
recovery from naturally occurring policy failures across different
scopes of intervention, ranging from local action retries to
environmental restoration.
Extending failure analysis to contact-rich physical assembly,
the REBOOT assembly benchmark~\cite{oforiampofo2026reboot}
uses per-phase completion rates and failure annotations
to identify where execution breaks down.
However, its primary evaluation starts from nominal initial
conditions, and recovery trajectories are provided as training
supervision rather than as part of a standardized evaluation
protocol starting from deviation states.
Together, these benchmarks provide complementary evidence on
phase-specific failures and local recovery performance.
The main LIBERO-RECOVER and RoboRecover protocols start from known
failure states. RoboRecover also tests monitor-triggered interventions,
but monitoring begins at the recovery point, after replay.
Few studies measure response latency or the cost of human intervention.

RoboIntervene~\cite{zhang2026robointervene} associates annotated
intervention points, identified with task-specific rules, simulator
state information, and human review, with successful tool-call
correction trajectories that satisfy local recovery conditions.
For small-scale simulated tasks with enumerable action sequences,
the exact recoverability audit~\cite{wang2026exactrecoverab18240}
examines all legal continuations from a saved state to determine
when the task goal becomes unreachable within the remaining
action budget.

\leadtext{Evaluating experience reuse across episodes.}
Earlier evaluations primarily focused on knowledge transfer through
model weight updates, with less attention to external memory and
runtime adaptation under fixed model weights.
Seven entries directly measure experience utilization and four
provide partial evidence from within-task adaptation or changes in
the demonstrations available to the agent.
LIBERO~\cite{liu2023libero} measures sequential knowledge transfer
using forward transfer (FWT), negative backward transfer (NBT),
and area under the success curve (AUC).
RoboCasa365~\cite{nasiriany2026robocasa365} uses 125 tasks in its
four-phase lifelong learning study. It tests zero-shot transfer to
unseen composite tasks and retests earlier tasks.
RoboDojo~\cite{chen2026robodojo} tests within-episode retention in
its Memory split and transfer to eight held-out task specifications
in its Open split. PARTNR~\cite{chang2025partnr} evaluates retrieval
of successful planning traces from training tasks on new instructions.
Demonstration ablations in EmbodiedBench~\cite{yang2025embodiedbench}
and LIBERO-Agent~\cite{diao2026liberoagent} vary the examples available
to the agent. CaP-X~\cite{fu2026capx} and Embodied First Exam~\cite{wang2026embodiedfirst}
also examine adaptation within a task through policy post-training
and controller refinement, respectively.
MemTransfer~\cite{tang2026memtransfer} compares six memory representations---a working-memory
baseline and five encodings of past experience---with a frozen VLM.
It tests reuse from held-out starting poses on a one-meter grid.
The blocked-route comparison with four demonstrations reports
five of the six representations, excluding Hybrid. In a separate
test, replacing two of four relevant demonstrations with execution
traces from other tasks lowers success rates for both
trajectory-based memory representations.
However, this experimental setting simultaneously reduces the
amount of relevant evidence and introduces potential interference
from unrelated experience, making it difficult to distinguish
the individual effects of these factors.
EmbodiedMemory-Bench (EMem-Bench)~\cite{liang2026embodiedmemorybench}
extends evaluation beyond static recall to runtime state and
memory maintenance across 2,554 indoor episodes covering dynamic
state tracking, failures revealed through interaction, and
experience generalization.
MeMoREval~\cite{wang2026memoreval} separates experience acquisition
from subsequent requests. The agent submits a complete plan (L5).
The executor runs its skills (L4) without new observations or
replanning. With experience held fixed, storing raw frames, text
descriptions, or scene graphs changes both task success and the
inference cost of writing and retrieving memories.
On RoboCasa365, Harness VLA~\cite{zhang2026harnessvla} builds task-specific memory
from one reference seed and tests it on held-out seeds, including
for task templates unseen during pretraining. Other studies examine
regression testing in Zetta~\cite{ding2026zetta}, code revision
in SHAPER~\cite{wang2026shaper}, and online memory selection
in OnEvoMemory~\cite{chen2026onevomemory}.
Robot Daily Exam~\cite{deng2026robotdailyexam} explicitly defines
which information persists across episodes.
The simulated scene evolves throughout each workday and resets
each morning, together with the dialogue history, while the
agent's notes and scripts persist across days.

\leadtext{Physical safety, refusals, and permissions.}
Text-level alignment alone cannot establish safety during physical
execution. Existing benchmarks typically evaluate runtime governance,
hazard avoidance, and refusal behavior separately.
Four entries in Table~\ref{tab:eval-audit} directly measure safety and
controllability. The other 22 report none of the safety metrics in
Table~\ref{tab:eval-metrics}.
Embodied First Exam~\cite{wang2026embodiedfirst} reports success on
the ManiGuard subset, where a successful attempt must achieve the
goal and avoid safety violations throughout the episode.
The authors of IS-Bench~\cite{lu2026isbench} report 388 safety risks
across 161 household scenarios in OmniGibson.
Agents can successfully complete tasks while violating safety
requirements during execution, and safety-oriented reasoning
can reduce task completion rates.
BadRobot~\cite{zhang2025badrobot} demonstrates jailbreaking in
simulated robotic systems using VoxPoser, Code as Policies,
and ProgPrompt, with separate hardware experiments conducted
on UR3e and myCobot 280-Pi manipulators.
RoboHarm~\cite{sun2026refuses} further documents discrepancies
between verbal refusals and physical actions.
EmbodiedGovBench~\cite{qin2026embodiedgovbench} introduces
governance checks for individual robots and robot fleets.
The authors report testing four systems in AI2-THOR across five
protocol families of 25 scenarios each, for 125 scenarios per system.
They report task success and a composite governance score (GovScore).
The protocol assesses permissions, human overrides, and upgrade
safety. However, override latency measured in simulation does
not establish the physical stopping response time of a real robot.
Complementing these benchmarks with evaluations of coupled
policies and continuous physical dynamics,
SafeVLA~\cite{zhang2025safevla} evaluates safety-constrained VLA
alignment against hazardous behaviors, while
SafeManip~\cite{huang2026safemanip} assesses compliance with temporal
safety constraints throughout manipulation rather than relying
solely on terminal outcomes or static collision checks.
RT-Safe~\cite{xu2026rtsafe} evaluates collision and hazard avoidance
under non-pausing dynamics, where inference delays directly affect
physical safety.
CaP-Safe~\cite{zhang2026capsafe} pairs goals with physical safety properties.
Embodied-SafeWorld~\cite{li2026embodiedsafeworld} assesses the safety of
generated robot behaviors and simulated execution.
Taken together, governance-oriented benchmarks, adversarial
refusal tests, and physically grounded safety evaluations operate
at different levels of abstraction, reflecting the same
fidelity--isolation trade-off observed in long-horizon evaluation.

\subsection{Summary and evaluation gaps}
\label{sec:eval-gaps}

Integrating the five-dimensional metric framework in
Table~\ref{tab:eval-metrics} with the benchmark coverage and
three-tier realization profiles in Table~\ref{tab:eval-audit}
reveals four major gaps in the current evaluation of embodied
agent harnesses across different execution settings and levels
of abstraction.

\leadtext{Real-time execution and mismatched update rates.}
Most audited simulation benchmarks use stepwise execution,
which can mask inference delays.
Embodied First Exam~\cite{wang2026embodiedfirst} includes a
small subset of 54 tasks evaluated under non-pausing dynamics.
Few of the audited hardware evaluations systematically vary
inference latency or isolate the contribution of System~2
reasoning under matched execution conditions.
Beyond the audited suites, RoboClock~\cite{zhao2026roboclock}
and RT-Safe~\cite{xu2026rtsafe} explore non-pausing simulation.
LAGEN~\cite{chafekar2026lagen} fits latency profiles to measured
action delays and samples new delay sequences during simulated
interactions.
An open question for real-robot evaluation is how delays in
S2 reasoning affect high-frequency S0 control, particularly
when observations become stale before the corresponding
actions reach the controller.

\leadtext{Context management and end-to-end recovery.}
Existing long-horizon benchmarks primarily assess task progress,
coordination, or recovery from predefined failure states.
EMem-Bench~\cite{liang2026embodiedmemorybench} measures token use
and model-step latency as visual history grows. How these costs
interact with stale-state invalidation and recovery during long
physical deployments remains poorly understood.
The recovery benchmarks discussed in
Section~\ref{sec:eval-scenarios} do not jointly evaluate
anomaly detection, failure diagnosis, recovery strategy
selection and execution, response latency, and the cost
of human intervention.

\leadtext{Gaps in metric coverage.}
Some evaluations document erroneous beliefs about task
completion or compare agents' success claims against physical
outcomes~\cite{wang2026embodiedfirst,current2026currentdojo}.
However, few manipulation benchmarks routinely report an
independently verified false completion claim rate alongside
task success across a range of task conditions.

MemTransfer~\cite{tang2026memtransfer} examines the effects of
mismatched experience,
EmbodiedMemory-Bench~\cite{liang2026embodiedmemorybench}
evaluates dynamic state tracking, and
MeMoREval~\cite{wang2026memoreval} reports inference costs
for memory writing and retrieval.
In simulation, RoboRSIBench~\cite{hu2026roborsibench} freezes
accumulated experience after a bounded practice phase and
allows one attempt per held-out seed without online verifier
feedback.
The effects of reusing erroneous experience in real-robot
manipulation remain an open empirical question.

Five audited entries directly measure execution efficiency.
CaP-X~\cite{fu2026capx} reports total trial time for a 20-trial
cube-stacking study. LIBERO-Agent~\cite{diao2026liberoagent} and
PARTNR~\cite{chang2025partnr} report mean episode times, while
Embodied First Exam~\cite{wang2026embodiedfirst} and
MeMoREval~\cite{wang2026memoreval} estimate inference costs from
token usage and model prices.
Thirteen entries provide partial coverage. RoboLab~\cite{yang2026robolab} reports times for two
tasks without specifying whether they include inference. Other examples include token counts
in MemTransfer~\cite{tang2026memtransfer}, simulated time in BEHAVIOR-1K~\cite{li2022behavior1k},
and planning time in DINO-WM~\cite{zhou2024dinowm}. Batch times in IS-Bench~\cite{lu2026isbench}
and EmbodiedGovBench~\cite{qin2026embodiedgovbench} may reflect resets and parallelism,
obscuring per-action latency.
In a paired real-robot study~\cite{zhang2026vlaenergy}, the ratio
of total compute-platform energy consumption under asynchronous
execution to that under blocking execution was 0.923 across
all attempts, including timeouts.
The 95\% bootstrap interval (0.815--1.039) included 1.

The safety and governance benchmarks discussed in
Section~\ref{sec:eval-scenarios} do not jointly assess physical
constraint violations, emergency-stop latency, false refusals
of benign tasks, and runtime permission governance within
a single evaluation
protocol~\cite{lu2026isbench,zhang2025badrobot,qin2026embodiedgovbench,sun2026refuses,xu2026rtsafe}.

\leadtext{Three-tier fidelity and component attribution.}
Few evaluations reproduce all three execution tiers while
isolating the contributions of individual components.
Agent-native benchmarks increasingly integrate S2 reasoning
with physics-based simulation, but most retain step-paused
execution.
Moreover, simplified models of contact friction, fluid behavior,
and deformable dynamics limit the fidelity of current simulators
relative to physical execution.
Multi-agent benchmarks further abstract low-level physical
dynamics, while real-robot evaluations generally lack an
independently controlled S2 layer.
Despite advances in interface ablation, standardized execution
infrastructure, and unified sim--real interfaces, controlled
component-level evaluation and standardized reporting remain
limited, even as distributed real-robot evaluation protocols
such as RoboArena~\cite{atreya2025roboarena} and
VLA-REPLICA~\cite{huang2026vlareplica} begin to expand
cross-site evaluation coverage.

These evaluation gaps reflect broader challenges in safety
assurance, fair benchmarking, deployment reliability,
cross-embodiment interoperability, and continual learning
for sustained operation in real-world environments,
which are examined in the following section.


\section{OPEN ISSUES AND CHALLENGES}

The preceding sections have established the embodied agent harness as a
runtime system that coordinates task-level decision-making, skill
execution, and low-level physical control, and have examined existing
research through the lens of three fundamental gaps: action grounding,
continuous interaction, and experience transformation.
As embodied systems progress from isolated task execution toward
sustained real-world deployment, the central research challenge extends
beyond completing individual tasks to maintaining reliable, safe, and
adaptable operation under evolving physical and operational conditions.
This transition raises broader questions about how execution safety and
controllability can be assured, how the contributions of individual
runtime mechanisms can be reliably evaluated, and how embodied systems
can maintain operational reliability, generalize across models and
embodiments, and benefit from accumulated experience over time.
Despite recent advances, addressing these questions remains an open
research challenge. In the following, we discuss five key challenges
and their implications for the future development of embodied agent
harnesses.

\subsection{Safety and controllability}

Safety in embodied task execution depends on effective coordination
across the task, skill, and control layers. At the task level, the
harness assesses whether user goals and proposed plans comply with
applicable safety requirements. At the skill level, it determines
whether the conditions for capability dispatch and handoff are
satisfied. At the control level, local controllers and independent
safety monitors evaluate observable physical conditions, such as
joint positions and contact signals, at frequencies appropriate
for timely intervention. A fundamental challenge in coordinating
these layers is that they operate with different information and
response-time constraints. While a task-level planner may require
additional reasoning to determine whether an execution anomaly
warrants replanning, the control layer must be capable of responding
within the time available to prevent or mitigate physical hazards.
Moreover, control-level safety guarantees remain contingent on the
validity of their underlying assumptions under actual deployment
conditions~\cite{brunke2022safe}.

Existing runtime assurance and execution monitoring mechanisms address
different aspects of cross-layer safety coordination. At the control
level, SOTER~\cite{desai2019soter} provides formal safety guarantees for runtime assurance
modules that satisfy its design conditions, relying on explicit safety
specifications and a certified backup
controller.
Recoverability certificates~\cite{berrueta2026recoverability23589} further characterize the conditions under
which switching to a trusted recovery mode preserves a certified
safety property.
At the execution level, AESOP~\cite{sinha2024realtimeanomaly} combines fast anomaly detection with
an immediate conservative response, allowing a slower reasoning
process to assess the hazard and inform subsequent intervention
decisions.
LEASH~\cite{zhu2026leash} incorporates safety checks at multiple stages, including task
acceptance, pre-dispatch action assessment, and the evaluation of
monitored operations within active skills.
Tripwire~\cite{chen2026tripwire27182} demonstrates how runtime monitors can interrupt ongoing
capability invocations in response to human disturbances and return
control to the agent for
reassessment.
Although these mechanisms address complementary aspects of safety,
coordinating intervention authority across layers remains challenging,
particularly when safety decisions depend on incomplete observations
or reasoning processes operating at different timescales.

\leadtext{From safety requirements to timely intervention.}
A central open challenge is translating high-level semantic safety
requirements into observable and actionable physical constraints.
Such constraints must not only be assessable from available observations
but also support intervention within the time imposed by physical
dynamics. When the evidence required to authorize execution is
insufficient, the harness may defer dispatch, request targeted
observations, or seek human assistance. KnowNo~\cite{ren2023knowno} illustrates how
uncertainty in task planning can inform decisions about when to
request human assistance.
During active execution, however, time-critical hazards may require
protective action before uncertainty can be fully resolved.
Beyond determining when to intervene, the harness must maintain an
explicit representation of control authority, coordinate transitions
between nominal execution and protective control, and establish
the conditions under which control can be safely returned to the
original executor.

\leadtext{Safe resumption and intervention timing.}
Corrective actions may alter contact
conditions, object configurations, or feasible motion paths, rendering
previous safety assessments insufficient for subsequent execution.
Before resuming the task, the harness must therefore reassess the
relevant safety constraints against the updated physical state and
establish whether the conditions for safe control handoff are satisfied.
These requirements also have implications for evaluation: safety should
be assessed not only in terms of constraint satisfaction throughout
execution but also in terms of whether interventions occur before
hazardous conditions become unavoidable.
SafeManip~\cite{huang2026safemanip} evaluates manipulation trajectories against temporal safety
properties, while RT-Safe~\cite{xu2026rtsafe} examines how
decision latency affects collision and hazard avoidance in simulated
navigation environments that continue to evolve during model
inference.
An important direction for future research is therefore to develop
integrated safety assurance and evaluation frameworks that account for
semantic safety requirements, physical constraints, intervention latency,
and safe control transitions throughout the embodied execution loop.

\subsection{Fair evaluation and component attribution}

\leadtext{Component attribution depends on roles and test conditions.}
In addition to the experimental controls discussed in Section~6, meaningful comparisons require
a precise account of what each component does.
A verifier in
one system may be responsible solely for assessing task completion,
whereas a similarly named component in another system may also perform
pre-execution screening or trigger recovery. Ablating these components
may therefore affect different sets of runtime decisions, making their
measured contributions difficult to compare directly. Moreover, the
effectiveness of a component depends on the observations, action
interfaces, and interaction settings available to the agent, as
illustrated by CaP-X~\cite{fu2026capx}. Evaluation protocols should
explicitly report these conditions, together with the permitted retry
and intervention budgets. Another source of variation is the extent
to which the evaluation conditions resemble those previously encountered
during training. LIBERO-PRO~\cite{zhou2025liberopro} demonstrates that strong performance under
standard evaluation conditions can degrade substantially when objects,
initial states, instructions, or environments are
perturbed.

Standardized evaluation interfaces provide a foundation for improving
reproducibility. For example, vla-eval~\cite{choi2026vlaeval} decouples model inference from
benchmark execution through a standardized
interface. However, attributing performance
differences to individual runtime components requires further
specification of the evidence each component receives, the outputs
it produces, and how those outputs influence subsequent execution.
Outcome verification illustrates this distinction. At the component
level, different verifiers can be evaluated on the same labeled
execution cases, with access to matched observations and execution
histories. At the system level, complementary closed-loop evaluations
can substitute verifiers within a common runtime while keeping other
components and decision rules fixed, including those governing
continuation, retry, and termination. These two forms of evaluation
measure complementary aspects of component effectiveness: standalone
evaluation assesses the accuracy of verification judgments, whereas
closed-loop evaluation determines how changes in those judgments affect
overall task execution. JustRUA~\cite{wang2026justrua} illustrates controlled system-level
comparisons within a common framework by varying harness configurations,
action interfaces, experience reuse, and the geometric information
available to the model.

In the dual-system RoboEscape benchmark~\cite{kim2026roboescapediag}, a reference planner or
executor can replace the corresponding component at the subgoal boundary.
RoboExam~\cite{ouyang2026roboexam} combines shared tasks with matched decision replay to probe how
forecasts affect action selection.
A controlled study in text-based ALFWorld~\cite{schwalb2026homewiki} varies the memory
architecture while holding the planner fixed.

Even with a fixed protocol, comparisons can be distorted by episode duration in retrospective
alarm evaluation~\cite{zhu2026whentoyield} or by variation in task difficulty and session
conditions in real-robot trials~\cite{arkhangelskiy2026phail}.

\leadtext{How scoring rules shape behavior.}
Evaluation protocols should explicitly
specify which components have access to the success criteria, what
information is exposed, and at which stages of learning or execution
it becomes available. Huang et al.~\cite{huang2026learning08318} compare two configurations of the
same self-improvement loop: one in which the learner can inspect
benchmark criteria and associated scoring information, and another
in which it receives only binary success
feedback. Criteria exposure improves
performance under the original evaluation criteria for tasks in which
these criteria impose requirements beyond the language instruction.
However, this advantage disappears when the same executions are
reassessed against criteria aligned with the original instruction,
and the skills acquired under criteria exposure exhibit limited
cross-task transfer.
In two simulated jobs, the Vase Test~\cite{defokue2026thevasetest17223} illustrates how a scoring
rule can reward behavior that conflicts with the intended outcome.
These findings highlight the need to distinguish
improvements in task execution from improvements driven by adaptation
to particular evaluation criteria, especially when the harness uses
evaluation feedback to refine its capabilities or runtime mechanisms.

The choice of evaluation starting conditions is particularly important
for assessing recovery mechanisms. RoboRecover~\cite{li2026roborecover} demonstrates that
performance under nominal initial conditions does not reliably predict
recovery performance from intermediate physical states resulting from
execution deviations. Comparisons of recovery
mechanisms should therefore control or stratify evaluation cases
according to the task stage, deviation type, and physical state from
which recovery begins. Taken together, these challenges point to the
need for standardized evaluation protocols that combine component-level
assessment with controlled closed-loop evaluation, explicitly
characterize information access and execution conditions, and distinguish
genuine improvements in task execution from adaptation to specific
evaluation settings. Establishing such protocols is essential for
determining not only whether a runtime component improves overall
performance, but also why it does so and under what conditions its
contribution remains effective.

\subsection{Physical deployment and long-term operation}

\leadtext{Consequences of inaccurate simulation.}
Differences between simulated and real-world dynamics can undermine reliable deployment on
physical robots.
Physical
phenomena such as contact friction, slip, fluid and granular flow,
and deformable-object compliance remain difficult to model accurately.
These discrepancies affect not only the feasibility of generated
trajectories but also the validity of skill preconditions and the
reliability of outcome verifiers trained or calibrated in simulation.
For embodied agent harnesses, they further complicate failure diagnosis
and recovery decision-making. Visual observations alone may be
insufficient to distinguish a stable grasp from incipient slip or to
detect subtle changes in contact forces, making it difficult to
determine why execution has deviated and which corrective actions
remain physically feasible.

Existing approaches address these limitations through dynamics alignment
and the integration of physical feedback into execution. RialTo~\cite{torne2024rialto} constructs
digital twins from limited real-world data and uses them to improve
manipulation policies in simulation before deployment on physical
hardware. Similarly, ASAP~\cite{he2025asap} leverages real-robot
trajectories to learn corrections for discrepancies between simulated
and physical humanoid dynamics. Complementing these
approaches, runtime feedback mechanisms enable robots to respond
directly to physical conditions that are difficult to model in advance.
Reactive Diffusion Policy~\cite{xue2025rdp} incorporates high-frequency tactile feedback
to adjust contact-rich motion, while Contact Harness~\cite{shan2026contactharness}
combines multimodal contact assessment with force feedback to support
compliant control. Despite these advances,
extending such mechanisms to unfamiliar materials, liquids, and complex
multi-contact interactions without extensive task-specific calibration
remains an open challenge.

\leadtext{State drift and gradual degradation.}
Beyond discrepancies in physical dynamics, sustained deployment requires
the harness to maintain consistency between its recorded task state
and the evolving physical environment. Execution failures may alter
object configurations, robot states, or feasible motion paths, while
temporary device outages and human interventions may render previously
acquired observations obsolete. As discussed in Sections~4.1 and~4.4,
resuming execution under these conditions requires determining which
previously verified task conditions remain valid, rechecking those
affected by the interruption, and establishing whether subsequent
invocations can proceed safely. Over longer periods of deployment,
additional operational factors, including calibration drift, recurring
communication delays, and equipment degradation, may introduce
persistent or cumulative errors in perception and execution.
DROID~\cite{khazatsky2024droid} demonstrates the feasibility of cross-site robotic data
collection across diverse environments using a reproducible hardware
setup, while ROS~2~\cite{macenski2022ros2} provides middleware
infrastructure for integrating distributed robotic
components. However, infrastructure compatibility
and reproducibility alone do not establish long-term operational
reliability. An important open question is how embodied harnesses
can detect gradual degradation, assess its consequences for existing
capabilities, and adapt runtime behavior accordingly.

Existing studies demonstrate progress toward physical deployment at
several levels of system integration and operational scale. OK-Robot~\cite{liu2024okrobot}
combines object localization and navigation with grasping to perform
open-vocabulary pick-and-drop tasks in real homes,
while EVA-Client~\cite{yang2026evaclient} provides unified infrastructure for data collection,
inference, and deployment across heterogeneous robot and policy
backends. Reins~\cite{ye2026reins16632} demonstrates zero-shot
long-horizon manipulation on a physical dual-arm
robot. Complementing direct physical deployment,
hardware-in-the-loop evaluation provides a means of isolating the
effects of computational constraints. VLA-HIL~\cite{wu2026vlahil13613} executes policy inference
on physical embedded hardware while simulating robot dynamics to assess
how resource constraints affect inference latency, energy consumption,
and closed-loop task performance.
At fleet scale, AutoRT~\cite{ahn2024autort} combines autonomous execution and teleoperation
for robotic data collection across office buildings,
while Herzog et al.~\cite{herzog2023rls} report a multi-building robotic waste-sorting
study spanning two years of experimentation.
Although these studies demonstrate progress in physical integration,
resource-aware evaluation, and deployment at scale, successful
deployment does not necessarily establish the ability to sustain
autonomous operation with limited human intervention and maintenance.

\leadtext{Measuring sustained autonomy.}
Task-level metrics alone miss what happens between attempts.
Relevant measures include the fraction of prespecified interruption cases
in which the robot autonomously resumes execution and completes the task
within the stated recovery budget, the frequency of manual resets per
robot-hour, and the proportion of scheduled operating time lost to
execution interruptions. Reporting these measures alongside task
success rates provides a more comprehensive assessment of operational
reliability, recovery capability, and dependence on human support.
Ultimately, a central challenge for physical deployment is determining
how reliably and for how long an embodied system can sustain useful
operation as its hardware, sensing conditions, and physical environment
evolve.

\subsection{Cross-model and cross-embodiment interfaces}

Standardized invocation interfaces facilitate the integration of
heterogeneous models, policies, and robot embodiments. At the device
level, RIO~\cite{ortegakral2026rio} provides reusable real-time I/O infrastructure across
different robot configurations.
At the policy level, InteractVLA~\cite{zhao2026interactvla} establishes a bidirectional geometric
interface through which an agent can specify spatial targets and
inspect the policy's proposed motion.
Kinex~\cite{kinex2026} adopts a layered approach, integrating modular ROS~2 interfaces
at the device level, asynchronous Python-based coordination at the
execution level, and reusable procedures at the skill
level.
Robota-RSI~\cite{liu2026robotarsi} further demonstrates the direct reuse of a consolidated
harness across the evaluated foundation models. Its transfer to
LIBERO-Long preserves the underlying strategy and native tools while
introducing a platform-specific adapter and profile and adjusting
shared tool settings.
These developments illustrate the potential for reusing runtime
mechanisms across models and embodiments, while also highlighting
the need for platform-specific adaptation~\cite{li2026opensauce}.

\leadtext{When are capabilities interchangeable?}
Two capabilities exposing the
same invocation interface may differ in their observation requirements,
applicability conditions, and resulting physical states, making direct
substitution unreliable without considering the current execution context.
RoboHarness~\cite{huang2026roboharness} uses policy cards to characterize capabilities, interface
requirements, and applicability constraints, while its Memory Bridge
mitigates distribution mismatches during transitions between
heterogeneous policies.
BATON~\cite{xu2026baton} further illustrates the importance of the physical state
resulting from preceding actions by checking the entry conditions
of subsequent subtasks and restoring them when
necessary.
Existing capability interfaces capture complementary aspects of
these execution semantics. SkiROS2~\cite{mayr2023skiros2} specifies preconditions, hold
conditions, and postconditions, whereas
VLAs-as-Tools~\cite{lei2026vlastools} provides intermediate progress feedback, enabling
the calling agent to respond to events during
execution and adjust subsequent decisions based on the available feedback.
Together, these approaches suggest that cross-model and
cross-embodiment interoperability requires not only standardized
invocation formats but also explicit descriptions of capability
applicability, execution behavior, and outcome semantics.

\leadtext{What can be standardized across robots?}
Capability interfaces should specify the required observations, the conditions that must hold
before and during execution, the intended physical effects, and the evidence needed to verify
them.
Such interfaces should also characterize the execution
status and residual physical state following cancellation or failure.
For example, a grasping capability may expose a shared postcondition
that the target object is securely held, while the evidence required
to verify this condition depends on the robot's gripper configuration,
sensing capabilities, and available viewpoints.
Similarly, a standardized cancellation interface may indicate that
an invocation has terminated, but whether control can be safely
transferred depends on the resulting physical state of the robot
and whether the object remains securely held.
A central open question is therefore which execution conditions and
outcome semantics can be standardized independently of the underlying
platform, and which must be established through calibration or
empirical validation on the target robot.
Addressing this question is essential for enabling the reuse of
task-level reasoning and runtime orchestration across heterogeneous
models and embodiments without obscuring the physical evidence
required for reliable execution, outcome verification, and safe
capability handoffs.

\subsection{Long-term memory and continual learning}

As execution experience accumulates, an embodied system must determine
which experiences are worth retaining, under what conditions they can
be reused, and when they should be revised or discarded~\cite{zhao2026selfshot,thinker2026rsi}. The utility
of accumulated experience depends not only on the information retained
but also on its relevance to subsequent
tasks~\cite{wang2026memoreval,liu2023libero}.
However, a successful execution outcome does not necessarily reveal
which intervention contributed to success or whether its effectiveness
generalizes beyond the original execution context. Generalizing from
individual trials may therefore introduce unreliable heuristics that
propagate through subsequent memory retrieval and reuse.
Furthermore, as hardware configurations, sensing conditions, and
skill implementations evolve, previously effective experience may
become outdated or no longer applicable.
Maintaining reliable long-term memory thus requires mechanisms for
continually reassessing the validity and applicability of accumulated
experience under changing execution
conditions~\cite{lesort2020continual,tziafas2024lrll}.

\leadtext{Update scope should match the supporting evidence.}
OnEvoMemory~\cite{chen2026onevomemory} updates memory online during
execution, enabling pretrained policies to benefit from newly acquired
experience.
SnowBall~\cite{lou2026snowball} distills previous executions into conditional cases with
supporting evidence and retrieves relevant cases to guide a frozen
vision-language model.
SHAPER~\cite{wang2026shaper}, in contrast, modifies reusable skills
and their supporting code without updating model parameters.
These approaches differ in the scope of their effects on subsequent
execution: memory retrieval influences decisions primarily in contexts
where relevant experience is retrieved, whereas modifications to
reusable skills or runtime logic may affect a broader range of tasks.
A central challenge in continual learning is therefore to align the
scope of each update with the conditions under which its supporting
experience has been shown to remain valid, avoiding changes whose
effects extend beyond the available evidence.

\leadtext{When are model updates worthwhile?}
Retrieving a relevant case can help a robot check a precondition
it previously overlooked~\cite{lou2026snowball}. Persistent motion
failures despite correct recognition of that precondition may
warrant a policy update. For
long-horizon tasks, fine-tuning a VLM or VLA through reinforcement
learning can require many interactions before the robot receives
feedback on task completion. Each decision may also require encoding
multiple camera views and processing a long multimodal history,
further increasing the computational cost of learning from interaction.
Comparing a policy update with a memory or skill revision therefore
requires measuring both the number of interactions and the computation
needed to reach a given level of performance on held-out tasks.

Even with GPU-parallel simulation and rendering~\cite{tao2025maniskill3},
the rates at which workers simulate physics, render observations,
and stream trajectories can differ from the rate at which the learner
consumes them. When a synchronous collector waits for every episode
in a batch, a few long episodes can delay the next learner update
and leave other workers idle after they finish their rollouts.
Decoupling rollout collection from learning reduces this wait but can
introduce policy lag when workers collect trajectories using older
policy versions~\cite{espeholt2018impala}, increasing the discrepancy
between the policies used for data collection and subsequent learning.
This discrepancy can affect the relevance of collected experience
to the current policy as training progresses.
LWD illustrates this issue in a physical fleet, where robots receive
updated policies asynchronously (Section~5.3)~\cite{wang2026lwd}.
A central challenge is to balance sample efficiency and throughput
while limiting policy lag across successive rounds of data collection
and learning.

\leadtext{Validating updates over time.}
Fewer retries or higher completion rates in familiar settings do not
establish whether a memory, skill, or policy update generalizes.
Held-out tasks and environments test transfer, while regression
tests on previously supported tasks reveal unintended performance losses.

To assess transfer, EmbRSI-Bench~\cite{ma2026embrsibench} compares inherited and reset agent
states. To assess retention, it retests old skills at early and late checkpoints.
SCALPEL~\cite{ren2026scalpel} checks a code patch on the triggering failure and a risk-selected
subset of previously successful cases.
Other studies validate policy and harness updates through physical trials~\cite{xiao2026enpire} and evidence-based
acceptance criteria~\cite{wang2026regenharness}.
Evaluations of continual improvement mechanisms should also account
for the physical and operational costs of adaptation, including robot
operating time, environment resets, human assistance, and performance
regression on earlier tasks~\cite{he2026recursive06775}.
For sustained deployment, these validation procedures should be
complemented by mechanisms that ensure update traceability, associate
each modification with its supporting execution evidence, and enable
rollback to a previously validated configuration if performance
deteriorates after the update is deployed~\cite{qin2026embodiedgovbench}.

For verifier updates, false acceptance and false rejection rates
should be reported separately by test condition. Fewer retries
can mask an increase in false acceptances.

These five challenges raise a fundamental research question:
\textbf{how can an embodied system establish and maintain the validity
of its capabilities, decision-making assumptions, and accumulated
experience as physical and operational conditions evolve?}
Within individual tasks, this question concerns the conditions under
which actions can be initiated, handed off, interrupted, or safely
resumed while maintaining coherent task progression under changing
physical conditions. Across tasks and over extended periods of
deployment, it encompasses capability adaptation, experience reuse,
and the validation of system updates without compromising previously
established capabilities, operational reliability, or safety guarantees
throughout the system's lifetime.
Addressing this question requires explicit representations of capability
applicability and execution conditions, runtime mechanisms for
reassessing their validity as new physical evidence becomes available,
and evaluation protocols that make their effectiveness observable,
verifiable, and comparable across systems.

\clearpage

\section{CONCLUSION}
Foundation models have expanded the perceptual, reasoning,
and motor capabilities of robotic systems. Translating these capabilities
into dependable physical execution requires addressing
continuous dynamics, partial observability, embodiment heterogeneity,
and irreversible consequences.
This work establishes the embodied agent harness as an architectural
research object alongside foundation models and formalizes its role
in coordinating task-level reasoning in System~2, callable capabilities
in System~1, and local real-time control in System~0.
Through context construction, capability dispatch, and state update,
the harness establishes a closed loop between decisions
and physical execution. Within this framework, we identify
three fundamental gaps in coordination across the three system
tiers: action grounding, continuous interaction, and experience
transformation.

The action grounding gap concerns the translation of model decisions
into physically executable actions. Our six-level action abstraction
hierarchy characterizes how execution responsibilities are distributed
between models and runtime systems.
Observation and execution contracts connect
model outputs with current physical conditions, embodiment-specific
capabilities, and backend constraints.
The continuous interaction gap concerns coherent task progression
under evolving physical conditions. Runtime state
management, multi-timescale scheduling, execution monitoring, outcome
verification, and failure recovery support this process.
The harness must distinguish reported execution progress
from verified physical task progress and determine whether the
conditions for subsequent actions remain valid.
The experience transformation gap extends this closed loop across
episodes through three pathways: external memory and
retrieval, harness adaptation, and training data flywheels.
Their effectiveness depends on identifying reusable execution evidence,
establishing its applicability under new conditions, and selecting
appropriate forms of adaptation without compromising established
capabilities.

Our evaluation framework and benchmark audit reveal an
imbalance between deployment requirements and evaluation
practices. Of the 26 entries in Table~\ref{tab:eval-audit}, 23 directly measure
task completion and four directly measure sustained execution or
recovery. Three report success after a disruption. The fourth counts
consecutive subtasks completed before failure.
A comprehensive evaluation should assess sustained execution
and recovery, experience utilization, execution efficiency, and safety
and controllability alongside task completion.
Persistent limitations in execution timing fidelity, recovery evaluation,
metric coverage, and three-tier component attribution highlight the
need for independently verified physical outcomes and controlled
comparisons under matched model, embodiment, observation, and
computational conditions.

We identify five research challenges:
safety and controllability, fair evaluation, sustained physical
deployment, cross-model and cross-embodiment interoperability, and
long-term memory and continual learning.
Addressing these challenges requires translating semantic safety
requirements into actionable physical constraints, establishing explicit
capability contracts and intervention boundaries, and maintaining
operational reliability under changing deployment conditions.
Continual adaptation requires balancing the benefits and costs
of memory, skill, harness, and model updates through traceable
execution evidence, held-out evaluation, regression testing, and
rollback to validated configurations.

As foundation models improve, model and harness responsibilities
will evolve, potentially reducing reliance on handcrafted abstractions
and orchestration procedures. Nevertheless, establishing the validity
of proposed actions, capability handoffs, and accumulated experience
under current physical conditions remains a system-level requirement.
Advancing generalist robots from resettable laboratory trials to
dependable daily operation therefore depends on model--harness
co-evolution, in which advances in model capabilities are accompanied
by improvements in physical grounding, runtime coordination, safety
assurance, and evidence-grounded continual adaptation.
By connecting these requirements within a unified architectural and
evaluation framework, this review provides a foundation for developing
embodied systems capable of reliable, adaptable, and sustained
interaction with the physical world.

\clearpage
\bibliographystyle{unsrtnat}
\bibliography{arxiv/manuscript-references}
\end{document}